%% file: main.tex
\documentclass[10pt,twocolumn,letterpaper]{article}
\usepackage{mixtillation}

\input{preamble}

\definecolor{linkteal}{HTML}{1F6E8C}
\definecolor{linkrose}{HTML}{B86E78}
\usepackage[pagebackref,breaklinks,colorlinks,allcolors=linkteal,linkcolor=linkrose]{hyperref}

\title{\method: Few-Step Pixel Generation from Many Teachers in Any Space}

\author{
Aditya Anantaraman$^{1,2,*,\dagger}$ \qquad
Nizar Benbouchta$^{1,*}$ \qquad
Yuanzhi Zhu$^{1,*}$ \qquad
Xi Wang$^{1}$ \\[0.5em]
{\small $^{1}$LIX, \'Ecole Polytechnique, CNRS, IPP \quad
$^{2}$UC Berkeley \quad
$^{*}$Equal contribution} \\
{\small $^{\dagger}$Work done while visiting LIX, \'Ecole
Polytechnique} \\
{\small Project page: \href{https://www.lix.polytechnique.fr/vista/projects/2026_mixtillation/}{\textcolor{blue}{https://www.lix.polytechnique.fr/vista/projects/2026\_mixtillation/}}}
}

\begin{document}
\maketitle
\input{fig/teaser}
\input{sec/0_abstract}
\input{sec/1_intro}
\input{sec/2_related}
\input{sec/3_method}
\input{sec/4_experiments}
\input{sec/5_conclusion}

{
    \footnotesize
    \bibliographystyle{ieeenat_fullname}
    \bibliography{main}
}

\input{sec/X_suppl}

\end{document}

%% file: preamble.tex
\usepackage{microtype}
\usepackage{cuted}
\usepackage{currfile}
\usepackage{multirow}
\usepackage{bm}
\usepackage{pifont}
\usepackage{textcomp}

\newcommand{\method}{Mixtillation\xspace}

\usepackage{amsthm}
\usepackage{array}
\usepackage{tikz}
\usetikzlibrary{positioning,arrows.meta,calc,shapes.misc,backgrounds,fit,patterns}
\usepackage{fontawesome5}
\usepackage{pgfplots}
\pgfplotsset{compat=1.18}
\usepgfplotslibrary{groupplots}
\usepackage{algorithm}
\usepackage{algorithmic}
\usepackage{placeins}

\newtheorem{proposition}{Proposition}

\newcommand{\E}{\mathbb{E}}
\newcommand{\KL}{\mathrm{KL}}
\newcommand{\Cov}{\mathrm{Cov}}
\providecommand{\T}{}\renewcommand{\T}{^{\!\top}}
\newcommand{\dd}{\mathrm{d}}
\newcommand{\fake}{{f}}
\newcommand{\grad}{\nabla}
\newcommand{\R}{\mathcal{R}}

\newcommand{\prior}{\mathrm{P}}
\newcommand{\sd}{SD3.5-M\xspace}
\newcommand{\iris}{Iris-3B\xspace}
\newcommand{\minit}{MiniT2I\xspace}
\newcommand{\geneval}{GenEval\xspace}

\definecolor{cprior}{RGB}{37,99,235}
\definecolor{cjudge}{RGB}{194,65,12}
\definecolor{cmini}{RGB}{22,101,52}
\definecolor{cgrey}{RGB}{107,114,128}
\definecolor{cmixed}{RGB}{185,28,28}
\definecolor{cup}{RGB}{21,128,61}
\definecolor{cdn}{RGB}{200,30,30}
\newcommand{\dup}[1]{\textsubscript{\kern.3pt\textcolor{cup}{+#1}}}
\newcommand{\ddn}[1]{\textsubscript{\kern.3pt\textcolor{cdn}{\textendash#1}}}
\newcommand{\dzero}{\textsubscript{\kern.3pt\textcolor{cgrey}{$\pm$0}}}

\definecolor{codeblue}{rgb}{0.25,0.5,0.5}
\newcommand{\pcfont}{\fontsize{7.2pt}{8.6pt}\ttfamily\selectfont\setlength{\parindent}{0pt}\frenchspacing\renewcommand{\_}{{\fontencoding{T1}\selectfont\char95}}}
\newcommand{\pl}[1]{\makebox[\linewidth][l]{\hspace*{2pt}\strut#1}\par}
\newcommand{\pband}[2]{{\setlength{\fboxsep}{0pt}\colorbox{#1}{\makebox[\linewidth][l]{\hspace*{2pt}\strut#2}}}\par}
\newcommand{\pcm}[1]{\textcolor{codeblue}{\#\ #1}}
\newcommand{\pin}{\ \ \ \ }

\usepackage{colortbl}
\newcommand{\rP}{\textcolor{cprior}{\ding{110}}}
\newcommand{\rJ}{\textcolor{cjudge}{\ding{108}}}
\newcommand{\rA}{\textcolor{gray!45}{--}}
\newcommand{\roleg}[1]{\if#1P\rP\else\if#1J\rJ\else\rA\fi\fi}
\def\rolesi#1#2#3{\roleg#1\hspace{3pt}\roleg#2\hspace{3pt}\roleg#3}
\newcommand{\roles}[1]{\mbox{\scriptsize\rolesi#1}}
\newcommand{\topA}[1]{\cellcolor{cgrey!35}\textbf{#1}}
\newcommand{\topB}[1]{\cellcolor{cgrey!20}#1}
\newcommand{\topC}[1]{\cellcolor{cgrey!10}#1}

\newcommand{\takeaway}[1]{\par\smallskip\noindent\colorbox{cprior!7}{\parbox{\dimexpr\linewidth-2\fboxsep\relax}{\small\textbf{\textcolor{cprior}{Takeaway.}} #1}}\par\smallskip}

%% file: fig/teaser.tex
\begin{strip}
\vspace*{-40pt}
\centering
\begin{tikzpicture}[x=1bp, y=-1bp]
\node[anchor=north west, inner sep=0pt, outer sep=0pt] at (0,0) {\includegraphics[width=495bp]{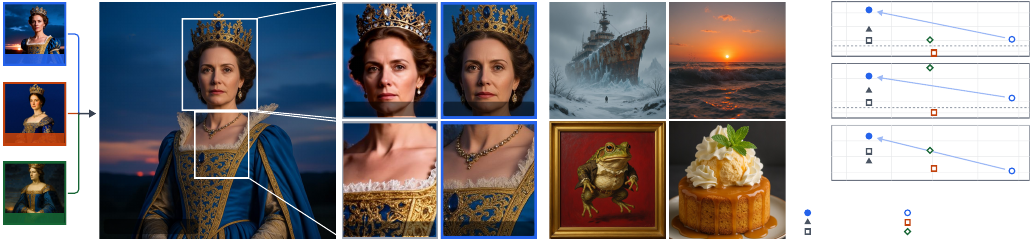}};
\begin{scope}[every node/.style={inner sep=0pt, outer sep=0pt}]
\input{fig/teaser_labels}
\end{scope}
\end{tikzpicture}
\captionsetup{hypcap=false}
\captionof{figure}{\textbf{One four-step pixel generator distilled from a diverse set of teachers.} A pixel generator (\iris{}) acts as a prior, and two judges, a latent generator (\sd{}) and a $512^2$ pixel generator (\minit{}-B), add additional detail and prompt following capability. Our student renders $1024^2$ images in 0.55\,s, better than its 100-step prior (see crops) at $45\times$ lower latency (see plots). More in Figs.~\ref{fig:vsteacher} and~\ref{fig:ratio}.}
\captionsetup{hypcap=true}
\label{fig:\currfilebase}%
\end{strip}

%% file: fig/teaser_labels.tex
\node[anchor=base,font=\fontsize{3.8}{4.56}\selectfont] at (17.43,35.88) {\textcolor[RGB]{37,99,235}{\itshape prior}\textcolor[RGB]{55,65,81}{\ \textperiodcentered{} Iris-3B}};
\node[anchor=base,font=\fontsize{3.8}{4.56}\selectfont] at (17.92,74.08) {\textcolor[RGB]{194,65,12}{\itshape judge}\textcolor[RGB]{55,65,81}{\ \textperiodcentered{} SD3.5-M}};
\node[anchor=base,font=\fontsize{3.8}{4.56}\selectfont] at (17.9,112.27) {\textcolor[RGB]{22,101,52}{\itshape judge}\textcolor[RGB]{55,65,81}{\ \textperiodcentered{} MiniT2I-B}};
\node[anchor=base,font=\fontsize{3.8}{4.56}\selectfont] at (18.2,29.6) {\textcolor[RGB]{255,255,255}{\itshape distribution}};
\node[anchor=base,font=\fontsize{3.8}{4.56}\selectfont] at (18.19,67.8) {\textcolor[RGB]{255,255,255}{\itshape detail, quality}};
\node[anchor=base,font=\fontsize{3.8}{4.56}\selectfont] at (18.42,106) {\textcolor[RGB]{255,255,255}{\itshape prompt following}};
\node[anchor=base west,font=\fontsize{4.62}{5.55}\selectfont] at (52.41,110.26) {\textcolor[RGB]{255,255,255}{ours \textperiodcentered{} 4 steps \textperiodcentered{} 0.55 s}};
\node[anchor=base east,font=\fontsize{3.8}{4.56}\selectfont] at (398.37,20.79) {\textcolor[RGB]{55,65,81}{10.5}};
\node[anchor=base east,font=\fontsize{3.8}{4.56}\selectfont] at (398.37,14.19) {\textcolor[RGB]{55,65,81}{11.0}};
\node[anchor=base east,font=\fontsize{3.8}{4.56}\selectfont] at (398.37,7.59) {\textcolor[RGB]{55,65,81}{11.5}};
\node[anchor=center,rotate=90,font=\fontsize{3.8}{4.56}\selectfont] at (387.9,13.89) {\textcolor[RGB]{55,65,81}{\bfseries HPSv3 $\rightarrow$}};
\node[anchor=base east,font=\fontsize{3.8}{4.56}\selectfont] at (412.66,5.77) {\textcolor[RGB]{37,99,235}{\bfseries 11.61}};
\node[anchor=base east,font=\fontsize{3.8}{4.56}\selectfont] at (412.42,15.65) {\textcolor[RGB]{75,85,99}{10.89}};
\node[anchor=base west,font=\fontsize{3.8}{4.56}\selectfont] at (421.37,20.79) {\textcolor[RGB]{75,85,99}{10.50}};
\node[anchor=base,font=\fontsize{3.8}{4.56}\selectfont] at (487.08,16.16) {\textcolor[RGB]{37,99,235}{10.54}};
\node[anchor=base west,font=\fontsize{3.8}{4.56}\selectfont] at (450.86,20.53) {\textcolor[RGB]{22,101,52}{10.52}};
\node[anchor=base west,font=\fontsize{3.8}{4.56}\selectfont] at (450.97,26.76) {\textcolor[RGB]{194,65,12}{8.85}};
\node[anchor=base,font=\fontsize{3.8}{4.56}\selectfont] at (458.0,12.23) {\textcolor[RGB]{37,99,235}{\bfseries 45\texttimes{} faster}};
\node[anchor=base east,font=\fontsize{3.8}{4.56}\selectfont] at (398.53,49.99) {\textcolor[RGB]{55,65,81}{.80}};
\node[anchor=base east,font=\fontsize{3.8}{4.56}\selectfont] at (398.53,38.99) {\textcolor[RGB]{55,65,81}{.85}};
\node[anchor=center,rotate=90,font=\fontsize{3.8}{4.56}\selectfont] at (387.9,43.52) {\textcolor[RGB]{55,65,81}{\bfseries GenEval $\rightarrow$}};
\node[anchor=base east,font=\fontsize{3.8}{4.56}\selectfont] at (412.92,37.52) {\textcolor[RGB]{37,99,235}{\bfseries .855}};
\node[anchor=base east,font=\fontsize{3.8}{4.56}\selectfont] at (413.16,44.93) {\textcolor[RGB]{75,85,99}{.823}};
\node[anchor=base west,font=\fontsize{3.8}{4.56}\selectfont] at (421.27,50.65) {\textcolor[RGB]{75,85,99}{.797}};
\node[anchor=base,font=\fontsize{3.8}{4.56}\selectfont] at (486.78,44.35) {\textcolor[RGB]{37,99,235}{.807}};
\node[anchor=base west,font=\fontsize{3.8}{4.56}\selectfont] at (450.6,33.92) {\textcolor[RGB]{22,101,52}{.873}};
\node[anchor=base west,font=\fontsize{3.8}{4.56}\selectfont] at (450.97,55.32) {\textcolor[RGB]{194,65,12}{.662}};
\node[anchor=base east,font=\fontsize{3.8}{4.56}\selectfont] at (398.29,84.19) {\textcolor[RGB]{55,65,81}{71}};
\node[anchor=base east,font=\fontsize{3.8}{4.56}\selectfont] at (398.29,76.6) {\textcolor[RGB]{55,65,81}{73}};
\node[anchor=base east,font=\fontsize{3.8}{4.56}\selectfont] at (398.29,69) {\textcolor[RGB]{55,65,81}{75}};
\node[anchor=base east,font=\fontsize{3.8}{4.56}\selectfont] at (398.29,61.4) {\textcolor[RGB]{55,65,81}{77}};
\node[anchor=center,rotate=90,font=\fontsize{3.8}{4.56}\selectfont] at (387.9,73.92) {\textcolor[RGB]{55,65,81}{\bfseries MUSIQ $\rightarrow$}};
\node[anchor=base east,font=\fontsize{3.8}{4.56}\selectfont] at (412.92,66.34) {\textcolor[RGB]{37,99,235}{\bfseries 75.6}};
\node[anchor=base east,font=\fontsize{3.8}{4.56}\selectfont] at (412.68,78.88) {\textcolor[RGB]{75,85,99}{72.4}};
\node[anchor=base east,font=\fontsize{3.8}{4.56}\selectfont] at (413.16,73.94) {\textcolor[RGB]{75,85,99}{73.7}};
\node[anchor=base,font=\fontsize{3.8}{4.56}\selectfont] at (486.78,79.33) {\textcolor[RGB]{37,99,235}{71.2}};
\node[anchor=base,font=\fontsize{3.8}{4.56}\selectfont] at (447.47,69.46) {\textcolor[RGB]{22,101,52}{73.8}};
\node[anchor=base west,font=\fontsize{3.8}{4.56}\selectfont] at (452.3,82.53) {\textcolor[RGB]{194,65,12}{71.5}};
\node[anchor=base,font=\fontsize{3.8}{4.56}\selectfont] at (427.8,90.5) {\textcolor[RGB]{55,65,81}{1}};
\node[anchor=base,font=\fontsize{3.8}{4.56}\selectfont] at (469.46,90.5) {\textcolor[RGB]{55,65,81}{10}};
\node[anchor=base,font=\fontsize{3.8}{4.56}\selectfont] at (418.14,90.5) {\textcolor[RGB]{37,99,235}{\bfseries 0.55 s}};
\node[anchor=base east,font=\fontsize{3.8}{4.56}\selectfont] at (494.29,94.14) {\textcolor[RGB]{55,65,81}{\itshape s / image, one H100 (log)}};
\node[anchor=base west,font=\fontsize{3.8}{4.56}\selectfont] at (386.16,98.64) {\textcolor[RGB]{107,114,128}{\itshape 4 steps, 0.55 s}};
\node[anchor=base west,font=\fontsize{3.8}{4.56}\selectfont] at (434.13,98.64) {\textcolor[RGB]{107,114,128}{\itshape 100 / 28 steps}};
\node[anchor=base west,font=\fontsize{3.8}{4.56}\selectfont] at (390.72,103.15) {\textcolor[RGB]{37,99,235}{\bfseries ours}};
\node[anchor=base west,font=\fontsize{3.8}{4.56}\selectfont] at (390.72,107.66) {\textcolor[RGB]{55,65,81}{Iris-3B-Turbo}};
\node[anchor=base west,font=\fontsize{3.8}{4.56}\selectfont] at (390.72,112.18) {\textcolor[RGB]{55,65,81}{DMD, prior only}};
\node[anchor=base west,font=\fontsize{3.8}{4.56}\selectfont] at (438.68,103.15) {\textcolor[RGB]{55,65,81}{Iris-3B}};
\node[anchor=base east,font=\fontsize{3.8}{4.56}\selectfont] at (494.88,103.15) {\textcolor[RGB]{55,65,81}{24.8 s}};
\node[anchor=base west,font=\fontsize{3.8}{4.56}\selectfont] at (438.68,107.66) {\textcolor[RGB]{55,65,81}{SD3.5-M}};
\node[anchor=base east,font=\fontsize{3.8}{4.56}\selectfont] at (494.88,107.66) {\textcolor[RGB]{55,65,81}{3.10 s}};
\node[anchor=base west,font=\fontsize{3.8}{4.56}\selectfont] at (438.68,112.18) {\textcolor[RGB]{55,65,81}{MiniT2I-B, 512\textsuperscript{2}}};
\node[anchor=base east,font=\fontsize{3.8}{4.56}\selectfont] at (494.88,112.18) {\textcolor[RGB]{55,65,81}{2.79 s}};
\node[anchor=base east,font=\fontsize{3.8}{4.56}\selectfont] at (398.37,25.82) {\textcolor[RGB]{55,65,81}{9.0}};
\node[anchor=base east,font=\fontsize{3.8}{4.56}\selectfont] at (398.37,55.45) {\textcolor[RGB]{55,65,81}{.66}};
\node[anchor=base,font=\fontsize{4.6}{5.52}\selectfont] at (187.16,53.8) {\textcolor[RGB]{255,255,255}{Iris-3B, 100 steps}};
\node[anchor=base,font=\fontsize{4.6}{5.52}\selectfont] at (234.66,53.8) {\textcolor[RGB]{255,255,255}{\bfseries ours, 4 steps}};
\node[anchor=base,font=\fontsize{4.6}{5.52}\selectfont] at (187.16,111.28) {\textcolor[RGB]{255,255,255}{Iris-3B, 100 steps}};
\node[anchor=base,font=\fontsize{4.6}{5.52}\selectfont] at (234.66,111.28) {\textcolor[RGB]{255,255,255}{\bfseries ours, 4 steps}};

%% file: sec/0_abstract.tex
\begin{abstract}
Few-step image generators are distilled from a single teacher. Combining complementary teachers is desirable, but they often differ in architecture, resolution, and even generation space, latent or pixels. We view distillation from heterogeneous teachers as reward tilting: one teacher, the prior, defines the distribution the student learns, and every other teacher, as a judge, tilts it towards its preferences. We argue that this split is natural because distributions may conflict across teachers, whereas rewards simply add. Our method, \method, distills multiple heterogeneous teachers into one pixel student without needing a learned mapping between spaces or extra trained networks for additional judges. Over all 26 role assignments of three teachers, we find that one prior suffices. With a 3B pixel model as the prior, and a latent model and a $512^2$ pixel model as judges, we obtain a state-of-the-art few-step pixel generator that surpasses its 100-step prior in preference score, image quality, and prompt following.
\end{abstract}

%% file: sec/1_intro.tex
\section{Introduction}
\label{sec:intro}

Distillation turns a multi-step diffusion model into a few-step generator~\cite{salimans2022progressive,song2023consistency,yin2024dmd,yin2024dmd2,sauer2024fast,zhu2025dimo}. Typically, we distill only one teacher into a student model, but open text-to-image models are often complementary: one may follow prompts closely, while another renders detailed images. A student that learns from several at once could combine their strengths, but unfortunately, these models may differ in architecture, resolution and even space, latent~\cite{sd35,zimage2025} or pixel~\cite{iris3b,minit2i}, complicating the distillation procedure.

Existing approaches for distilling multiple teachers give the student one output head per teacher~\cite{ranzinger2024radio}, condition on a label that selects between experts~\cite{song2025dmm}, or assume teachers are nearly identical, as when merging fine-tuned weights~\cite{ilharco2023editing,dravid2024interpreting}. However, when combining \emph{heterogeneous} teachers, these approaches do not apply: teachers share no common generation space, so a latent student would have to decode and re-encode its samples for every teacher or learn a mapping for every pair of spaces~\cite{nguyen2026csd}. Moreover, even in a shared space, the teachers' distributions may disagree, so it is unclear which one a single student should match.

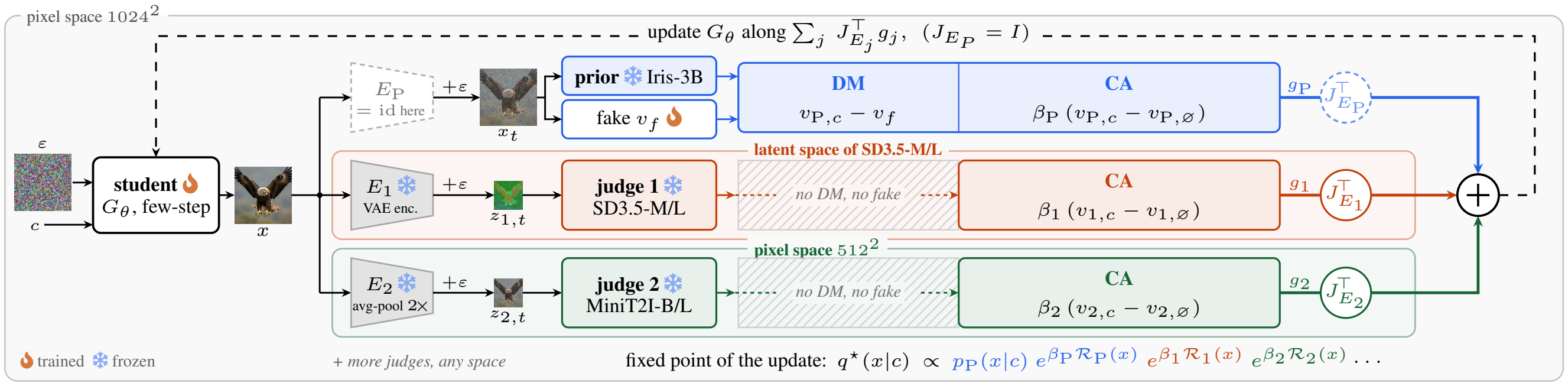
\begin{figure*}[t]
\centering

\resizebox{\textwidth}{!}{\input{fig/fig_lanes}}
\caption{\textbf{One prior, many judges.} One lane per space. Every teacher sees the student's pixel-space image $x$ through its frozen encoder $E_j$, noised in its own space. The prior adds distribution matching (DM) and CFG-augmentation (CA) and needs a fake network. Each judge adds only CA. Each push returns to the pixels through $J_{E_j}^\top$, back-propagation through the frozen encoder. Dashed: the identity, for a pixel prior at the student's resolution.}
\label{fig:overview}
\end{figure*}

In this paper, we view distillation from heterogeneous teachers as reward tilting: one teacher defines the distribution the student learns, and every other teacher tilts it towards what it prefers. For a single teacher, the guided loss of DMD~\cite{yin2024dmd2} splits into a distribution-matching (DM) term, which pulls the student towards the teacher's images, and a CFG-augmentation (CA) term, which rewards images that match the prompt~\cite{decoupleddmd2025,ho2022cfg}. We extend this split to heterogeneous teachers, where DM terms may conflict while CA terms can add up as rewards. \method therefore takes the DM term from a single teacher, the \emph{prior}, and only the CA term from every other teacher, the \emph{judges}, which require nothing beyond inference (Fig.~\ref{fig:overview}).

It remains to choose the space in which the student generates, so that every teacher can judge its images. Prior heterogeneous distillation work keeps a latent student and trains bridges to teachers' spaces~\cite{nguyen2026csd}. We show that no learned mapping is needed when the student generates pixels, the only space from which every teacher is one fixed, differentiable map away: a resize for a pixel teacher at a different resolution, or the frozen VAE encoder for a latent one. To our knowledge, \method is the first to distill a pixel generator from teachers in other spaces; pixel generators have so far been distilled only from teachers in their own space~\cite{yin2024dmd,song2023consistency}.

Our experiments support both choices. Across all assignments of three teachers, one prior suffices, a second one brings no gain while increasing training cost, and each judge adds what the prior lacks, even when it is itself a \emph{weaker generator} (Sec.~\ref{sec:exp_grid}). With the pixel model \iris{} as the prior and the latent generator SD3.5 and the smaller, lower-resolution \minit{} as judges, our few-step student surpasses both its 100-step prior and the official few-step \iris{}-Turbo in preference score, image quality and prompt following (Fig.~\ref{fig:teaser}, Table~\ref{tab:main}). These gains trace back to the judges' capabilities: image quality comes from SD3.5, and prompt following from the smaller \minit{}.

In summary, our main contributions are:
\begin{itemize}
  \item We cast distillation from heterogeneous teachers as reward tilting, and show that across teachers the distribution-matching terms may conflict, while the guidance terms add as rewards (Sec.~\ref{sec:many}).
  \item We propose \method, which takes the distribution from one teacher and only the judgment of every other teacher, and distills them into a single pixel student, with no learned bridge between spaces and no extra network to train per teacher (Sec.~\ref{sec:recipe}).
  \item We obtain a state-of-the-art few-step pixel generator, which surpasses its 100-step teacher and official few-step release, and rivals the best few-step latent models (Sec.~\ref{sec:experiments}).
\end{itemize}

%% file: fig/fig_lanes.tex
\definecolor{cflame}{RGB}{214,120,60}%
\providecommand{\fire}{{\color{cflame}\faFire}}%
\providecommand{\frz}{{\color{cprior!55}\faSnowflake[regular]}}%
\begin{tikzpicture}[x=1bp, y=-1bp, every node/.style={inner sep=0pt, outer sep=0pt},
  f/.style={font=\fontsize{6.4}{7.4}\selectfont},
  s/.style={font=\fontsize{5.4}{6.2}\selectfont},
  ar/.style={-{Stealth[length=3bp,width=2.6bp]}, line width=0.55bp},
  push/.style={-{Stealth[length=3.4bp,width=3bp]}, line width=0.9bp}]
\def\W{495}\def\H{116}
\def\cA{26}\def\cB{57}\def\cC{88}
\def\xE{110}\def\xEr{136}
\def\xT{151}\def\th{18}
\def\px{18}\def\hz{9}
\def\xP{177}\def\xPr{226}
\def\xD{233}\def\xDr{303}
\def\xC{303}\def\xCr{405}
\def\xJ{426}
\def\xS{468}
\draw[rounded corners=4bp, fill=gray!5, draw=gray!45, line width=0.5bp] (0,0) rectangle (\W,\H);
\def\edgelab#1#2#3#4#5{\path (#1) node[s, anchor=west, inner xsep=2bp, inner ysep=1.2bp] (el) {\phantom{#5}}; \fill[#2] (el.north west) rectangle (el.east); \fill[#3] (el.west) rectangle (el.south east); \node[s, anchor=west, inner xsep=2bp, text=#4] at (#1) {#5};}
\edgelab{5,0}{white}{gray!5}{black!70}{pixel space $1024^2$}
\foreach \c/\col in {\cB/cjudge, \cC/cmini}
  \draw[rounded corners=3bp, fill=\col!5, draw=\col!45, line width=0.5bp] (104,\c-14) rectangle (448,\c+14);
\edgelab{236,\cB-14}{gray!5}{cjudge!5}{cjudge}{\textbf{latent space of SD3.5-M/L}}
\edgelab{236,\cC-14}{gray!5}{cmini!5}{cmini}{\textbf{pixel space $512^2$}}
\node[anchor=north west] at (3,\cB-13) {\includegraphics[width=\px bp,height=\px bp]{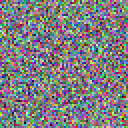}};
\node[s, anchor=base] at (12,\cB-15) {$\varepsilon$};
\node[s, anchor=base] at (9.5,\cB+11) {$c$};
\draw[ar] (21.5,\cB-4) -- (28,\cB-4);
\draw[ar] (12.5,\cB+9.4) -- (28,\cB+9.4);
\draw[rounded corners=2.5bp, fill=white, draw=black, line width=0.7bp] (28,\cB-12) rectangle (68,\cB+12);
\node[f, align=center] at (48,\cB) {\textbf{student} \fire\\[-0.5pt]$G_\theta$, few-step};
\node[anchor=west] (x) at (73,\cB) {\includegraphics[width=\px bp,height=\px bp]{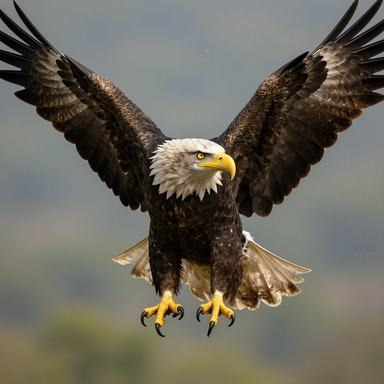}};
\node[f, anchor=base] at (82,\cB+13) {$x$};
\draw[ar] (68,\cB) -- (73,\cB);
\draw[line width=0.55bp] (91,\cB) -- (100,\cB);
\fill (100,\cB) circle (0.9bp);
\draw[line width=0.55bp] (100,\cA) -- (100,\cC);
\foreach \c in {\cA,\cB,\cC} \draw[ar] (100,\c) -- (\xE,\c);
\draw[fill=white, draw=gray!60, line width=0.55bp, dash pattern=on 1.6bp off 1.2bp] (\xE,\cA-11) -- (\xEr,\cA-6.5) -- (\xEr,\cA+6.5) -- (\xE,\cA+11) -- cycle;
\node[f, anchor=base, text=black!55] at (122.5,\cA-0.8) {$E_\prior$};
\node[font=\fontsize{4.6}{5}\selectfont, anchor=base, text=black!55] at (122.5,\cA+5.6) {$=\mathrm{id}$ here};
\foreach \c/\n/\t in {\cB/1/VAE enc., \cC/2/avg-pool $2\!{\times}$\!} {
  \draw[fill=gray!22, draw=gray!70, line width=0.5bp] (\xE,\c-11) -- (\xEr,\c-6.5) -- (\xEr,\c+6.5) -- (\xE,\c+11) -- cycle;
  \node[f, anchor=base] at (122.5,\c-0.8) {$E_\n$\,\frz};
  \node[font=\fontsize{4.6}{5}\selectfont, anchor=base] at (122.5,\c+5.6) {\t};
}
\draw[ar] (\xEr,\cA) -- (\xT,\cA);
\foreach \c in {\cB,\cC} \draw[ar] (\xEr,\c) -- (\xT+4.5,\c);
\foreach \c in {\cA,\cB,\cC} \node[s, anchor=base] at (143,\c-2) {$+\varepsilon$};
\node[anchor=center] at (\xT+9,\cA) {\includegraphics[width=\px bp,height=\px bp]{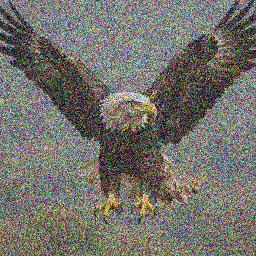}};
\node[s, anchor=base] at (\xT+9,\cA+12.3) {$x_t$};
\foreach \c/\im/\lab in {\cB/z1t/{z_{1,t}}, \cC/z2t/{z_{2,t}}} {
  \node[anchor=center] at (\xT+9,\c) {\includegraphics[width=\hz bp,height=\hz bp]{fig/lanes/\im.jpg}};
  \node[s, anchor=base] at (\xT+9,\c+7.8) {$\lab$};
}
\foreach \c in {\cB,\cC} \draw[ar] (\xT+13.5,\c) -- (\xP,\c);
\draw[rounded corners=2bp, fill=cprior!10, draw=cprior, line width=0.6bp] (\xP,\cA-13) rectangle (\xPr,\cA-0.8);
\node[f] at (201.5,\cA-6.7) {\textbf{prior} \frz\ \iris};
\draw[rounded corners=2bp, fill=white, draw=cprior, line width=0.6bp] (\xP,\cA+0.8) rectangle (\xPr,\cA+13);
\node[f] at (201.5,\cA+6.9) {fake $v_\fake$ \fire};
\draw[line width=0.55bp] (\xT+\th,\cA) -- (\xT+\th+2.6,\cA);
\draw[ar] (\xT+\th+2.6,\cA) -- (\xT+\th+2.6,\cA-6.7) -- (\xP,\cA-6.7);
\draw[ar] (\xT+\th+2.6,\cA) -- (\xT+\th+2.6,\cA+6.9) -- (\xP,\cA+6.9);
\foreach \c/\col/\n/\name in {\cB/cjudge/1/{SD3.5-M/L}, \cC/cmini/2/{\minit{}-B/L}} {
  \draw[rounded corners=2bp, fill=\col!10, draw=\col, line width=0.6bp] (\xP,\c-11) rectangle (\xPr,\c+11);
  \node[f, align=center] at (201.5,\c) {\textbf{judge \n} \frz\\[-0.5pt]\name};
}
\draw[rounded corners=2bp, fill=cprior!10, draw=cprior, line width=0.6bp] (\xD,\cA-11) rectangle (\xCr,\cA+11);
\draw[cprior, line width=0.4bp] (\xC,\cA-11) -- (\xC,\cA+11);
\node[f, anchor=base] at (268,\cA-2.5) {\textbf{\textcolor{cprior}{DM}}};
\node[f, anchor=base] at (268,\cA+6.5) {$v_{\prior,c}-v_\fake$};
\node[f, anchor=base] at (354,\cA-2.5) {\textbf{\textcolor{cprior}{CA}}};
\node[f, anchor=base] at (354,\cA+6.5) {$\beta_\prior\,(v_{\prior,c}-v_{\prior,\varnothing})$};
\draw[ar, cprior] (\xPr,\cA-6.7) -- (\xD,\cA-6.7);
\draw[ar, cprior] (\xPr,\cA+6.9) -- (\xD,\cA+6.9);
\foreach \c/\col/\n in {\cB/cjudge/1, \cC/cmini/2} {
  \draw[pattern=north east lines, pattern color=gray!35, draw=gray!40, line width=0.4bp] (\xD,\c-11) rectangle (\xDr,\c+11);
  \node[s, fill=\col!5, inner sep=1pt, text=black!55] at (268,\c) {\itshape no DM, no fake};
  \draw[rounded corners=2bp, fill=\col!10, draw=\col, line width=0.6bp] (\xC,\c-11) rectangle (\xCr,\c+11);
  \node[f, anchor=base] at (354,\c-2.5) {\textbf{\textcolor{\col}{CA}}};
  \node[f, anchor=base] at (354,\c+6.5) {$\beta_\n\,(v_{\n,c}-v_{\n,\varnothing})$};
  \draw[ar, \col] (\xPr,\c) -- (\xD-1,\c);
  \draw[\col, line width=0.55bp, dash pattern=on 1.2bp off 1.2bp] (\xD-1,\c) -- (\xD+12,\c);
  \draw[\col, line width=0.55bp, dash pattern=on 1.2bp off 1.2bp, -{Stealth[length=3bp,width=2.6bp]}] (\xDr-12,\c) -- (\xC,\c);
}
\draw[cprior, line width=0.9bp] (\xCr,\cA) -- node[s, above=1.2bp, text=cprior] {$g_\prior$} (\xJ-8,\cA);
\draw[cprior!70, fill=white, line width=0.6bp, dash pattern=on 1.6bp off 1.2bp] (\xJ,\cA) circle (8bp);
\node[f, text=cprior!70] at (\xJ,\cA) {$J^{\!\top}_{E_\prior}$};
\draw[push, cprior] (\xJ+8,\cA) -- (\xS,\cA) -- (\xS,\cB-6.6);
\foreach \c/\col/\n in {\cB/cjudge/1, \cC/cmini/2} {
  \draw[\col, line width=0.9bp] (\xCr,\c) -- node[s, above=1.2bp, text=\col] {$g_\n$} (\xJ-8,\c);
  \draw[\col, fill=white, line width=0.6bp] (\xJ,\c) circle (8bp);
  \node[f, text=\col] at (\xJ,\c) {$J^{\!\top}_{E_\n}$};
}
\draw[push, cjudge] (\xJ+8,\cB) -- node[s, above=1.2bp, text=cjudge] {} (\xS-6.6,\cB);
\draw[push, cmini] (\xJ+8,\cC) -- node[s, above=1.2bp, text=cmini] {} (\xS,\cC) -- (\xS,\cB+6.6);
\draw[fill=white, line width=0.7bp] (\xS,\cB) circle (6.6bp);
\draw[line width=0.7bp] (\xS-3.6,\cB) -- (\xS+3.6,\cB) (\xS,\cB-3.6) -- (\xS,\cB+3.6);
\draw[ar, dashed, line width=0.6bp] (\xS+6.6,\cB) -- (486,\cB) -- (486,6.5) -- (48,6.5) -- (48,\cB-12);
\node[f, fill=gray!5, inner xsep=2bp] at (265,6.5) {update $G_\theta$ along $\textstyle\sum_{j}\,J_{E_j}^{\top}g_j, \enspace (J_{E_P} = I)$};
\node[f, anchor=base] at (318,\H-4.6) {fixed point of the update:\ \ $q^\star(x|c)\ \propto\ \textcolor{cprior}{p_\prior(x|c)}\;\textcolor{cprior}{e^{\beta_\prior\R_\prior(x)}}\;\textcolor{cjudge}{e^{\beta_1\R_1(x)}}\;\textcolor{cmini}{e^{\beta_2\R_2(x)}}\cdots$};
\node[s, anchor=base west, text=black!60] at (5,\H-4.6) {\fire\ trained \ \frz\ frozen};
\node[s, anchor=base west, text=black!60] at (104,\H-4.6) {\itshape + more judges, any space};
\end{tikzpicture}%

%% file: sec/2_related.tex
\section{Related Work}
\label{sec:related}

\paragraph{Diffusion Distillation.}
Recent works have attempted to accelerate diffusion sampling by distilling large teacher diffusion models into more efficient student models.
Early approaches aimed to approximate the teacher's sampling trajectory in fewer sampling steps by directly predicting its endpoint or progressively reducing the number of steps \cite{lu2021knowledge, salimans2022progressive, meng2023distillation}.
Consistency-based methods train students so their outputs are consistent along the entire PF-ODE trajectory \cite{song2023consistency, song2024improved, heek2024multistep, kim2024consistency, zheng2024trajectory}.
Some approaches use adversarial objectives to distill few-step generators \cite{sauer2023adversarial,sauer2024fast,lin2024sdxl}.
Distribution Matching Distillation (DMD) and DMD2 instead optimize a score-based distribution-level objective, approximating the gradient of a reverse KL divergence between student and teacher distributions
\cite{yin2024dmd, yin2024dmd2}.
Subsequent work has explored generalized distributional matching formulations \cite{xu2025one,zhu2025one}, distillation with teacher models supervising part of the generator output \cite{cui2026self,zhan2026duomatching}, and distillation across representation spaces and resolutions \cite{nguyen2026csd}.

\paragraph{Multi-Teacher Distillation and Model Merging.}
Knowledge distillation can draw on several teachers, from an ensemble distilled into one model~\cite{hinton2015distilling} to the averaged soft targets of several networks~\cite{you2017learning}. Heterogeneous teachers are usually kept apart in the student, with one output head per teacher,
as when CLIP, DINOv2 and SAM are distilled into one vision backbone~\cite{ranzinger2024radio}, or teacher outputs are aligned before they are fused, as for language models with different vocabularies~\cite{wan2024fusellm}.
For diffusion models, DMM~\cite{song2025dmm} distills several models fine-tuned from a common base into a single student, where a style label selects which teacher it imitates.
Model merging combines models in weight space instead, through averaging~\cite{wortsman2022soups}, task arithmetic~\cite{ilharco2023editing} or interference-aware merging~\cite{yadav2023ties}. For diffusion models, the space of LoRA~\cite{hu2021lora} weights supports interpolation and editing~\cite{dravid2024interpreting}, and LoRAs can be merged to combine a subject with a style~\cite{shah2024ziplora}. Merging approaches require a shared architecture and initialization, leaving a gap for heterogeneous distillation.

\paragraph{Guidance As Reward.}
Classifier-free guidance (CFG) improves conditional generation by controlling the difference between conditional and unconditional predictions \cite{ho2022cfg}. Prior work has examined the role of guidance in diffusion,
including different kinds of guidance constructions~\cite{karras2024autoguidance,ahn2024self,chung2025cfg,wang2024analysis,kynkaanniemi2024applying},
distilling guided teacher distributions into efficient students \cite{meng2023distillation}, and interpreting the guidance term as an implicit classifier~\cite{yu2024text}.
In particular, Decoupled DMD~\cite{decoupleddmd2025} separates the guided DMD update into distribution-matching and CFG-augmentation terms, and finds that the CFG-augmentation term drives the few-step conversion, while the distribution-matching term acts as a regularizer that stabilizes training and suppresses artifacts.
Similar to prior works~\cite{bansal2024universal,luo2025diff,luo2025reward}, we read CFG augmentation as a prompt-alignment reward judged by the corresponding guidance model, and the DM term as a KL divergence to the teacher's distribution.

\paragraph{Pixel-Space Generation.}
Early text-to-image diffusion models worked in pixel space through cascades of super-resolution stages~\cite{ho2022cascaded,saharia2022imagen}, before latent diffusion became the dominant paradigm. End-to-end pixel diffusion has since closed much of the gap: with adjusted noise schedules and architectures~\cite{hoogeboom2023simple,crowson2024hdit,chen2025pixelflow}, with a pixel-level head on top of a patch-level transformer~\cite{wang2026pixnerd,ma2025deco,yu2025pixeldit}, or with a plain transformer that predicts the clean image~\cite{li2025jit}. Text-to-image pixel models now approach latent ones~\cite{yu2025pixeldit,ma2025deco,iris3b,minit2i}. A pixel generator needs no decoder, and so it avoids potential reconstruction error or decoder mismatch during distillation or fine-tuning. Few-step pixel generators are trained from scratch~\cite{lu2026pmf} or distilled from a single pixel teacher~\cite{song2023consistency,yin2024dmd}, and pixel diffusion has also replaced the VAE decoder of a latent model~\cite{pid2026}. To our knowledge, distilling latent- and pixel-space teachers jointly into one few-step student has not been explored.

%% file: sec/3_method.tex
\section{Method}\label{sec:method}

We distill a few-step generator from several multi-step teachers, which may differ in architecture, resolution, training data and even space: some generate VAE latents, others pixels. A guided distillation loss transfers both a teacher's output distribution and its judgment of prompt alignment (Sec.~\ref{sec:one_teacher}). Across teachers, the distributions can conflict, whereas the judgments add cleanly (Sec.~\ref{sec:many}). One distribution therefore suffices: our recipe takes it from one teacher and only the judgment of every other, and distills them into a pixel student, which every teacher judges through its own encoder (Sec.~\ref{sec:recipe}).

\subsection{Preliminaries}\label{sec:prelim}

Diffusion{~\cite{ho2020denoising,song2021score}} and flow models{~\cite{lipman2023flow,liu2023flow,albergo2023building}} generate samples by gradually transforming noise into clean images.
We describe them using a linear interpolation between a clean sample $z$
and Gaussian noise $\varepsilon$:
$z_t=tz+(1-t)\varepsilon$, $\varepsilon\sim\mathcal N(0,I)$, where $t \in [0, 1]$ controls the noise level. The model predicts the conditional velocity field
$v_c:=v(z_t,t,c)\approx\E[z-\varepsilon\,|\,z_t,c]$ when queried with prompt $c$, and unconditional velocity $v_\varnothing:=v(z_t,t,\varnothing)$ with the null prompt. Samples are generated by integrating the learned velocity field from $t = 0$ to $t = 1$ in $T$ steps \cite{song2021denoising}. We denote the clean data distribution by $p(z | c)$ and the noisy marginal at time $t$ by $p_t(z_t |c)$.

To improve alignment with a prompt, classifier-free guidance (CFG) \cite{ho2022cfg} combines the model's conditional velocity $v_c$ with its unconditional prediction $v_\varnothing$, giving guided update velocity $v_w = v_\varnothing + w(v_c - v_\varnothing)$, where $w$ is the guidance scale. Increasing $w$ strengthens prompt alignment by amplifying the guidance direction.

Tweedie's formula \cite{efron2011tweedie}
turns a difference between velocity fields into a difference between scores,
\begin{equation}
v_a-v_b=\tfrac{1-t}{t}\,(s_a-s_b),\qquad s=\grad_{z_t}\log p_t .
\label{eq:tweedie}
\end{equation}
Applying Bayes' Rule then shows that the direction $(v_c - v_\varnothing)$ added by CFG is proportional to the gradient of the model's log-likelihood of the prompt:
\begin{equation}
v_c-v_\varnothing=\tfrac{(1-t)}{t}\,\grad_{z_t}\log p_t(c\,|\,z_t).
\label{eq:reward}
\end{equation}
We denote this
log-likelihood by $\R_t(z_t)$, interpreting it as a reward corresponding to the sample's prompt alignment.

\subsection{Single-teacher distillation}\label{sec:one_teacher}
Generating samples by integrating a velocity field typically requires many inference steps. Distribution matching distillation (DMD) \cite{yin2024dmd, yin2024dmd2} instead trains a student generator $G_\theta$ to produce samples from output distribution $q_\theta(z | c)$ in only a few steps.
DMD does so by moving the student along the velocity gap $g = (v_w - v_\fake)/\kappa$, where $v_w$ is the teacher's guided velocity prediction on a re-noised student sample, $v_\fake$ is predicted by an online \textit{fake} network which tracks the student, and $\kappa$ is a detached per-sample normalizer. Adding and subtracting the conditional velocity $v_c$ from the velocity gap splits it into two terms \cite{decoupleddmd2025}:
\begin{equation}
\begin{aligned}
v_w-v_\fake&=\underbrace{(v_c-v_\fake)}_{\text{DM}}+\underbrace{\beta\,(v_c-v_\varnothing)}_{\text{CA}}\\
&=\tfrac{(1-t)}{t}\Big[(s_c-s_\fake)+\beta\,\grad\R_t\Big],\qquad \beta=w-1 .
\end{aligned}
\label{eq:split}
\end{equation}

The first term, distribution matching (DM), compares the student's approximated score with the teacher's conditional distribution. The second, CFG augmentation (CA), represents the teacher's prompt guidance direction. Using this perspective, with an optimal fake network and normalizer $\kappa$ held fixed, the DMD update is gradient descent on~\cite{luo2023diff,yin2024dmd}
\begin{equation}
F(q_{\theta})=\E_t\,\omega(t)\Big[\KL\big(q_{\theta,t}\,\|\,p_t(\cdot|c)\big)-\beta\,\E_{q_{\theta,t}}\big[\R_t\big]\Big],
\label{eq:F}
\end{equation}
where $\omega$ is DMD's noise weighting (Supp.~A).
Thus, the DM term acts as a KL divergence between the student and teacher's distributions, while the CA term acts as a reward with strength $\beta$. Importantly, only the DM term requires training an additional fake network.

\subsection{Many teachers: priors multiply, rewards add}\label{sec:many}
\begin{figure}[t]
\centering
\includegraphics[width=\linewidth]{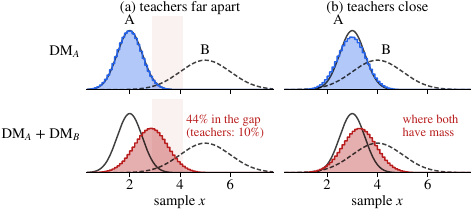}
\caption{\textbf{Two DM terms average their teachers.}
We distill a scalar diffusion generator from teachers A and B (outlines). With A's DM only (blue), it reproduces A. With both DM terms (red), it lands at their \textit{geometric mean}: (a) for teachers far apart, in the gap between them; (b) for close teachers, where both have mass.
}
\label{fig:toydm}
\end{figure}

A natural approach to distilling from several teachers is to sum their DMD updates. We first consider $K$ teachers in a shared space.
We give the DM term of teacher $i$ weight $a_i\ge0$
and the CA term of teacher $j$ a weight $\beta_j$.
\looseness=-1 The combined objective at a fixed noise level $t$ is ($\omega(t)$ is omitted for simplicity):
\begin{equation}
F_K(q_\theta)_t:=\textstyle\sum_i a_i\,\KL(q_{\theta,t}\|p_{i,t})-\sum_j\beta_j\,\E_{q_{\theta,t}}[\R_j].
\label{eq:multi}
\end{equation}
Writing $\alpha=\sum_ia_i$, its optimal target distribution (proof in Supp.~A) is
\begin{equation}
\begin{aligned}
q^\star&\propto\underbrace{\textstyle\prod_i p_i^{\,a_i/\alpha}}_{\text{DM terms}}\;\underbrace{\textstyle\exp\big(\frac1\alpha\sum_j\beta_j\R_j\big)}_{\text{CA terms}}.
\end{aligned}
\label{eq:multi_target}
\end{equation}

The two kinds of terms combine in different ways. The DM terms multiply: each pulls the student's score towards its teacher's, so together they pull it towards a weighted average of the teachers' scores, the score of their \emph{geometric mean}, a product of experts~\cite{hinton2002training}, rather than a mixture. A geometric mean is high only where every teacher is.

Distilling from far-apart teachers therefore sends the student between them, to samples that neither teacher would assign high probability to. The scalar toy model of Fig.~\ref{fig:toydm} illustrates this (Supp.~C): with two DM terms, the student settles in the gap between the teachers (\cref{fig:toydm} (a)), and only for teachers close together does it land where both have mass (\cref{fig:toydm} (b)). Summing DM terms is thus harmless only when the teachers are nearly identical. Earlier multi-teacher methods sidestep the conflict by distilling fine-tunes of one base model and keeping them separate, with a label that tells the student which teacher to follow~\cite{song2025dmm}.

\looseness=-1 The CA terms, in contrast, add. They sum to a single reward, $\sum_j\beta_j\R_j$, which re-weights the prior towards high-reward samples, similar to how guidance directions are summed in compositional sampling~\cite{liu2022compositional,du2023reduce} (Supp.~E). Since a CA term carries only the judgment $p_j(c|\cdot)$, a teacher whose distribution is unwanted can still contribute to distillation. One DM term therefore suffices, and it is the cheapest choice, since every additional DM term needs its own fake network. We take it from a single teacher, the \emph{prior}, and use every other teacher only through its CA term, as a \emph{judge}.

\subsection{One prior, many judges}\label{sec:recipe}

With a single DM term, taken from the prior $\prior$ ($\alpha{=}1$), the target of Eq.~\eqref{eq:multi_target} at each noise level becomes the prior tilted by the summed rewards,
\begin{equation}
q^\star\propto p_\prior\,\exp\big(\textstyle\sum_j\beta_j\R_j\big),
\label{eq:recipe}
\end{equation}
where $p_\prior$ is the conditional distribution of the prior model and $j$ runs over the judges including
the prior's own CA term. The prior decides what the student can produce, and the judges re-weight it towards what they prefer. Fig.~\ref{fig:overview} shows the training setup that implements Eq.~\eqref{eq:recipe} (pseudocode in Supp.~B). The student generates a sample, which every teacher sees re-noised. The prior returns its full guided velocity gap $g_\prior\propto v_{\prior,c}-v_\fake+\beta_\prior (v_{\prior,c}-v_{\prior,\varnothing})$ using the fake network, and each judge returns only the velocity gap of its CA term, $g_j\propto\beta_j(v_{j,c}-v_{j,\varnothing})$ for $j\neq P$. The gaps are
summed into one update of the student, and the fake network is then fitted to the student's new samples.

Because \emph{judges need no fake network, adding teachers is cheap}: a judge costs two forward passes of a frozen network, and, for a latent judge, an extra backward pass through its encoder. The fake network, the expensive part of DMD, is trained once, whatever the number of teachers. Distilling one student per teacher and merging them instead costs 1.8 times one joint run with three teachers (Sec.~\ref{sec:exp_merge}).

\paragraph{A pixel student.} So far, we assumed that the teachers share one space. Heterogeneous teachers do not, and no fixed map leads from one teacher's latent space to another's~\cite{nguyen2026csd}. From pixels, however, every teacher is one fixed, differentiable step $E_j$
away: a resize followed by a frozen VAE encoder for a latent teacher, and just a resize for a pixel model. Our student therefore generates pixels. Each teacher encodes the student's image before evaluating its velocity gap, which returns to the pixels by back-propagation through the frozen encoder. This is equivalent to multiplying the velocity gap $g_j$ by the transposed Jacobian $J_{E_j}\T$ of the teacher's encoder, which gives its push $J_{E_j}\T g_j$, as
in Fig.~\ref{fig:overview}. From now on, we write pixel-space samples as $x$ and latent samples as $z$.

A judge only rates the image, so it can rate it in any space, and the ratings of all judges still add. The prior, however,  must pass on distribution-level information, which is constrained by the expressiveness of the latent space. Thus, for our final model, we use the pixel base model as the prior
(dashed in Fig.~\ref{fig:overview}), and Eq.~\eqref{eq:recipe} takes its final form,
\begin{equation}
q^\star(x)\;\propto\;p_\prior(x)\,\exp\Big(\textstyle\sum_j\beta_j\,\R_j\big(E_j(x)\big)\Big).
\label{eq:final}
\end{equation}

\paragraph{Choosing the roles.}
\emph{The prior} should be the teacher whose distribution the student is meant to reproduce (Sec.~\ref{sec:exp_grid}). \emph{The judges} are best chosen for their prompt following or fine detail rather than their style because a judge mainly transfers its reward preferences (Sec.~\ref{sec:exp_transfer}).
The strength of each judge can be controlled by the norm of its push relative to the prior's $r_j=\|J_{E_j}\T g_j\|/\|J_{E_\prior}\T g_\prior\|$ (Supp.~B). We set the scaling using the post-encoder norms because the encoders can perform their own uncontrollable scaling. Fixing an $r_j$ is equivalent to choosing an appropriate $\beta_j$ in Eq.~\eqref{eq:final}.

%% file: sec/4_experiments.tex
\section{Experiments and Results}\label{sec:experiments}

\subsection{Setup}\label{sec:exp_setup}

\noindent\textbf{Students and teachers.} We study the effects of different prior and judge assignments on two $512^2$ pixel students, \minit{}-L/16 (0.9B) and \minit{}-B/16 (258M). We then distill our main model from \iris{}~\cite{iris3b}, a 3B pixel generator at $1024^2$, and evaluate how re-allocating the strength of judges affects the student. Each student starts from its own base model and generates in four steps unless noted. The teachers are \sd{}~\cite{sd35} (latent, $1024^2$), \iris{} (pixel, $1024^2$) and \minit{}-B and -L (pixel, $512^2$). Guidance scales and extended setup details are in Supp.~B.

\noindent\textbf{Metrics.} On DrawBench{~\cite{saharia2022imagen}}, we measure preference with HPSv3{~\cite{ma2025hpsv3}} and ImageReward{~\cite{xu2023imagereward}} (IR) and image quality with MUSIQ{~\cite{ke2021musiq}}; on \geneval{}~\cite{ghosh2023geneval}, prompt following.

\noindent\textbf{Training.} Every run trains for 6k generator steps at batch size 4, in about 13\,hours on H100 GPUs. Extended hyperparameter details are in Supp.~B.

\subsection{How many priors?}\label{sec:exp_grid}

\begin{table}[t]
\centering
\caption{\textbf{One DM term suffices.} All role assignments of three teachers (S = \sd{}, I = \iris{}, M = \minit{}) for both students, grouped by the number of DM terms and then by which teacher is the prior. \rP{}~prior (DM + CA), \rJ{}~judge (CA only), \rA{}~absent. Top: the 100-step bases. All students are 4-step models.
}
\label{tab:gridL}
\begingroup\scriptsize\renewcommand{\arraystretch}{1.07}
\setlength{\tabcolsep}{3.2pt}
\begin{tabular}{@{}c@{\hspace{3pt}}c@{\hspace{3pt}}c@{\hspace{6pt}}*{3}{w{c}{9.4mm}}@{\hspace{6pt}{\color{gray!50}\vrule}\hspace{6pt}}*{3}{w{c}{9.4mm}}@{}}
\toprule
\multicolumn{3}{c}{Student} & \multicolumn{3}{c}{\minit{}-L/16} & \multicolumn{3}{c}{\minit{}-B/16}\\
\cmidrule(lr){4-6}\cmidrule(lr){7-9}
& & & HPSv3$\uparrow$ & IR$\uparrow$ & MUSIQ$\uparrow$ & HPSv3$\uparrow$ & IR$\uparrow$ & MUSIQ$\uparrow$\\
\midrule
\multicolumn{3}{l}{base} & 11.11 & 1.13 & 74.3 & 10.52 & 1.04 & 73.8\\
\midrule
S & I & M & \multicolumn{6}{l}{\textcolor{cgrey}{\textbf{no DM term}}}\\
\rJ & \rA & \rA & 12.55 & \topA{1.23} & \topA{76.0} & 10.54 & 0.99 & 74.6\\
\rA & \rJ & \rA & \phantom{0}2.13 & $-$0.34 & 57.7 & \phantom{0}8.59 & 0.90 & 67.3\\
\rA & \rA & \rJ & $-$0.24 & 0.50 & 44.1 & 11.14 & 1.02 & 73.2\\
\rJ & \rJ & \rA & 11.30 & 1.06 & 75.3 & \phantom{0}9.78 & 0.96 & 73.7\\
\rJ & \rA & \rJ & 11.24 & 1.14 & 73.0 & \topC{11.60} & \topB{1.04} & \topA{75.3}\\
\rA & \rJ & \rJ & \phantom{0}5.20 & 0.78 & 57.1 & 10.99 & 1.01 & 73.0\\
\rJ & \rJ & \rJ & 10.69 & 1.06 & 71.3 & 10.85 & 0.99 & 74.9\\
\midrule
& & & \multicolumn{6}{l}{\textcolor{cprior}{\textbf{one DM term (ours)}}}\\
\rP & \rA & \rA & 12.24 & 1.06 & 73.1 & \phantom{0}9.47 & 0.88 & 71.3\\
\rP & \rJ & \rA & 12.42 & 1.02 & 73.1 & 10.42 & 0.97 & 74.5\\
\rP & \rA & \rJ & \topA{12.84} & \topB{1.17} & 72.4 & \topA{11.88} & \topA{1.06} & 74.9\\
\rP & \rJ & \rJ & 12.05 & 1.11 & 70.2 & 11.16 & 0.99 & \topB{75.2}\\
\rA & \rP & \rA & 11.11 & 1.00 & 72.2 & \phantom{0}4.90 & 0.59 & 69.4\\
\rJ & \rP & \rA & 11.72 & 1.05 & \topB{75.5} & \phantom{0}6.22 & 0.66 & 72.8\\
\rA & \rP & \rJ & \phantom{0}8.98 & 1.02 & 63.6 & 11.31 & 1.01 & 74.5\\
\rJ & \rP & \rJ & 12.61 & 1.10 & \topC{75.4} & \phantom{0}8.87 & 0.82 & 74.3\\
\rA & \rA & \rP & 11.74 & 1.12 & 72.6 & 10.72 & 1.00 & 74.5\\
\rJ & \rA & \rP & 11.82 & 1.13 & 73.9 & 11.17 & 1.01 & \topB{75.2}\\
\rA & \rJ & \rP & 11.48 & 1.09 & 72.6 & 10.70 & 0.97 & 74.6\\
\rJ & \rJ & \rP & 12.08 & 1.16 & 75.0 & 10.58 & 0.97 & 75.0\\
\midrule
& & & \multicolumn{6}{l}{\textcolor{cmixed}{\textbf{two DM terms}}}\\
\rP & \rP & \rA & 11.47 & 0.99 & 74.3 & \phantom{0}5.30 & 0.61 & 73.2\\
\rP & \rP & \rJ & \topB{12.80} & 1.09 & 75.1 & \phantom{0}8.07 & 0.77 & 73.7\\
\rP & \rA & \rP & 12.62 & 1.13 & 73.4 & \topB{11.65} & \topC{1.03} & 74.8\\
\rP & \rJ & \rP & \topC{12.79} & \topB{1.17} & 74.7 & 11.09 & 0.99 & \topB{75.2}\\
\rA & \rP & \rP & 11.67 & 1.11 & 73.2 & 10.73 & 0.97 & 74.6\\
\rJ & \rP & \rP & 11.72 & 1.07 & 75.3 & \phantom{0}8.60 & 0.81 & 74.1\\
\midrule
& & & \multicolumn{6}{l}{\textcolor{cmixed}{\textbf{three DM terms}}}\\
\rP & \rP & \rP & 11.64 & 1.03 & 74.7 & \phantom{0}8.29 & 0.79 & 74.0\\
\bottomrule
\end{tabular}\endgroup

\par\vspace{12pt}
\resizebox{\linewidth}{!}{\input{fig/fig_roles}}

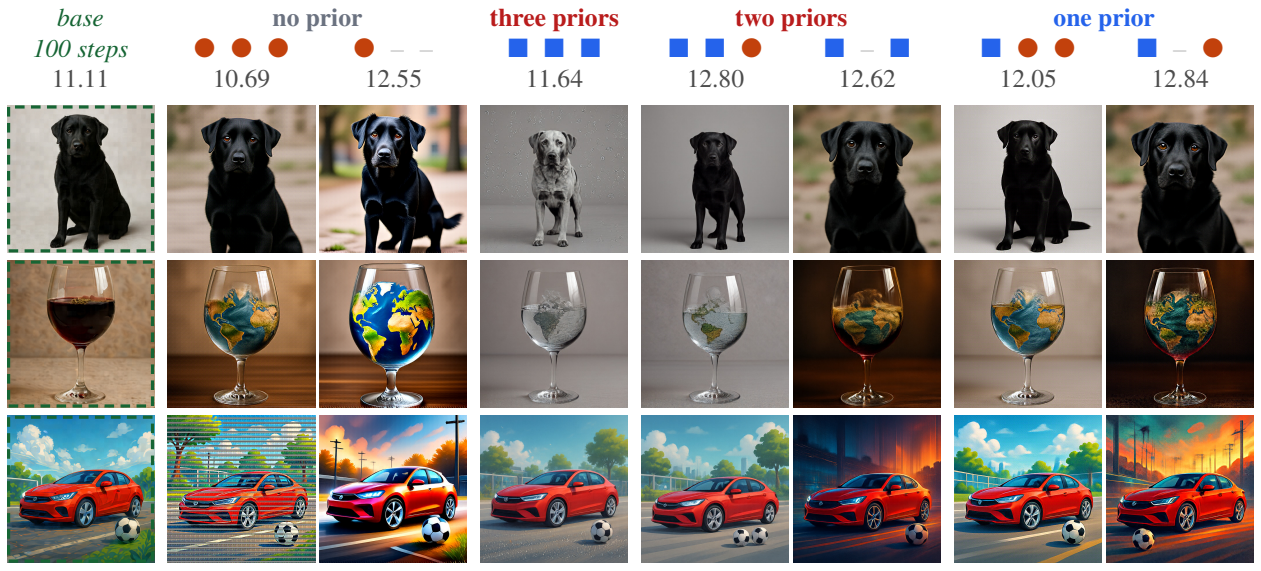
\captionof{figure}{\textbf{How too few and too many priors fail.} \minit{}-L/16 students of Table~\ref{tab:gridL} (one seed), with their roles (S, I, M) and HPSv3. Judges alone can break the student (scan lines) or over-saturate it. More priors can turn samples speckled and grey or add stray content, mostly when \iris{} is a prior.}
\label{fig:roles}
\vspace{-8pt}%
\end{table}

Sec.~\ref{sec:many} suggests that one DM term suffices. We test this exhaustively: each teacher can be absent, a judge (CA only) or a prior (DM and CA), and we train all 26 resulting assignments of three teachers on both $512^2$ students (Table~\ref{tab:gridL}).

\paragraph{One prior suffices.}
On both students, the best run is the same, and it has a single prior: \sd{} as the prior and \minit{} as the judge (\roles{PAJ}), above its 100-step base in HPSv3 and IR at $24\times$ lower latency. No run with two or three priors improves on it.

\paragraph{More priors cost more and bring no gain.} Every additional DM term needs its own fake network, so training becomes more expensive. However, the student does not improve: the best run with two priors only matches the best single prior on L (HPSv3 12.80 against 12.84) and stays below it on B (11.65 against 11.88). A third prior makes things worse (\roles{PPP}: 11.64 on L, 8.29 on B), and the samples turn speckled and grey (Fig.~\ref{fig:roles}). Extra priors are therefore not worth the additional cost.

\paragraph{The same teacher can hurt as a prior and help as a judge.} With \sd{} as the prior, adding \iris{} as a second prior turns some of the student's samples grey (lowering HPSv3 to 5.30 on B). Adding it as a judge instead improves the student (HPSv3 to 10.42, against 9.47 for \sd{} alone). The overly greyed-out samples of Fig.~\ref{fig:roles} likewise come with \iris{} as a prior (\roles{PPP}, \roles{PPJ}), but not as a judge (\roles{PJJ}). A prior imposes its distribution on the student, whereas a judge only tilts the student's own.

\paragraph{Without a prior, the student drifts.} Using judges alone amounts to fine-tuning the student on their rewards, which may be stable but is prone to collapse through reward hacking~\cite{clark2024draft,eyring2024reno}. The L student collapses whenever \sd{} is not among its judges, and with all three judges, it draws scan lines (Fig.~\ref{fig:roles}). With \sd{} as the only judge, the student reaches the best IR and MUSIQ of the table, but the lack of anchoring over-saturates its colors (Fig.~\ref{fig:roles}): while the score rises, the image degrades.

\takeaway{In our setting, one prior is the cheapest and most effective choice; other teachers should be judges.}

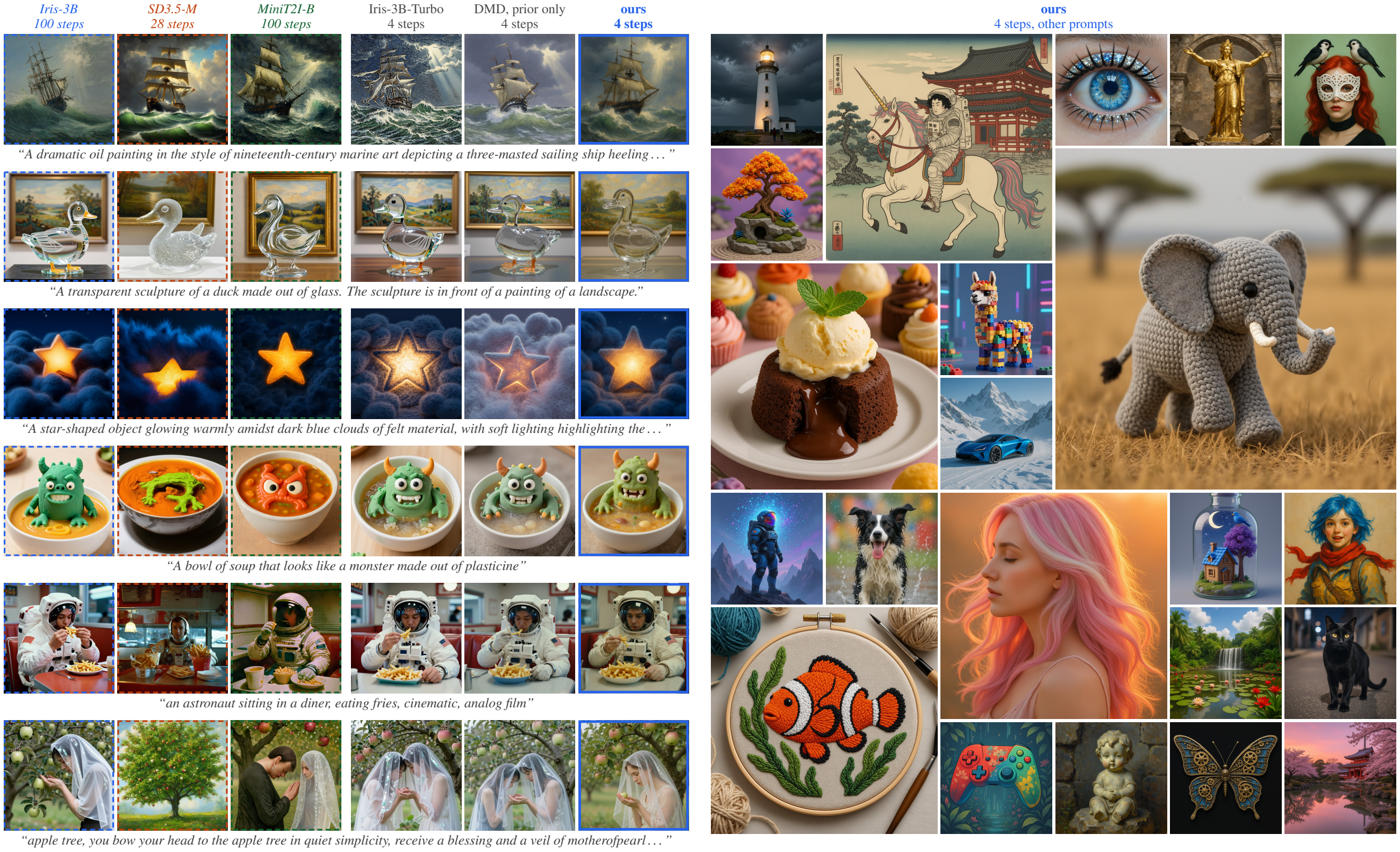
\begin{figure*}[t]
\centering
\resizebox{\linewidth}{!}{\input{fig/fig_compare}}
\caption{\textbf{Our 4-step model against the teachers and 4-step baselines.}
Left: one prompt and seed per row (prompts truncated): the three teachers on their own (dashed), \iris{}-Turbo, the student distilled from the prior alone with DMD, and ours (1\,:\,1.5\,:\,1.5). \iris{}-Turbo over-sharpens texture and plain DMD washes out color. With the judges, the student keeps the prior's layout with cleaner texture and richer color. Right: ours on other prompts. More rows in Supp.~F.}
\label{fig:qual}
\end{figure*}

\subsection{What the judges add}\label{sec:exp_main}\label{sec:exp_transfer}\label{sec:exp_style}

\begin{table}[t]
\centering
\caption{\textbf{A few-step pixel student that combines its teachers.} \iris{} students at $1024^2$. DMD distills \iris{} alone at guidance $w$. Ours keeps \iris{} as the prior and adds \sd{} and \minit{}-B as judges, at push ratio prior\,:\,\sd{}\,:\,\minit{}-B; the last group swaps in SD3.5-L or \minit{}-L. Subscripts: difference from the \iris{} teacher (grey). Bold: best student, underlined: second best.
}
\label{tab:main}
\fontsize{6.6pt}{9.3pt}\selectfont\setlength{\tabcolsep}{1.5pt}
\begin{tabular}{@{}l c c c r@{}l r@{}l r@{}l r@{}l@{\hspace{3pt}}}
\toprule
 & space & steps & s/img$\downarrow$ & \multicolumn{2}{c}{\makebox[26.4pt]{HPSv3$\uparrow$}} & \multicolumn{2}{c}{\makebox[26.4pt]{IR$\uparrow$}} & \multicolumn{2}{c}{\makebox[26.4pt]{MUSIQ$\uparrow$}} & \multicolumn{2}{c}{\makebox[26.4pt]{\geneval{}$\uparrow$}}\\
\midrule
\multicolumn{12}{@{}l}{\emph{multi-step models}}\\
\rowcolor{cgrey!15}[0pt][3pt]\iris{} & pixel & 100 & 24.8 & 10.54 &   & 1.097 &   & 71.2 &   & .807 &  \\
\sd{} & latent & 28 & 3.10 & 8.85 &   & 0.841 &   & 71.5 &   & .662 &  \\
SD3.5-L & latent & 28 & 6.61 & 9.69 &   & 1.001 &   & 72.3 &   & .713 &  \\
\minit{}-B, $512^2$ & pixel & 100 & 2.79 & 10.52 &   & 1.040 &   & 73.8 &   & .873 &  \\
\minit{}-L, $512^2$ & pixel & 100 & 3.80 & 11.11 &   & 1.126 &   & 74.3 &   & .878 &  \\
Z-Image~\cite{zimage2025} & latent & 50 & 16.6 & 9.76 &   & 0.886 &   & 72.5 &   & .748 &  \\
\midrule
\multicolumn{12}{@{}l}{\emph{few-step models}}\\
\iris{}-Turbo~\cite{tdm} & pixel & 4 & 0.55 & 10.89 & \dup{.35} & 1.189 & \dup{.092} & 72.4 & \dup{1.2} & .823 & \dup{.016}\\
FLUX.2-klein-4B~\cite{flux2klein} & latent & 4 & 0.54 & 10.65 &   & 1.046 &   & 71.4 &   & .823 &  \\
Z-Image-Turbo~\cite{zimage2025} & latent & 8 & 1.44 & 11.21 &   & 0.965 &   & 73.6 &   & .751 &  \\
Z-Image-Turbo~\cite{zimage2025} & latent & 4 & 0.78 & 11.78 &   & 0.973 &   & 72.5 &   & .764 &  \\
SANA-Sprint 1.6B~\cite{chen2025sanasprint} & latent & 4 & 0.16 & 10.35 &   & 1.013 &   & 72.5 &   & .736 &  \\
DMD2-SDXL~\cite{yin2024dmd2} & latent & 4 & 0.25 & 9.67 &   & 0.843 &   & 69.3 &   & .587 &  \\
SDXL-Lightning~\cite{lin2024sdxl} & latent & 4 & 0.26 & 9.17 &   & 0.624 &   & 72.6 &   & .543 &  \\
\midrule
\multicolumn{12}{@{}l}{\emph{DMD~\cite{yin2024dmd}, \iris{} as the only teacher}}\\
DMD, $w{=}3$ & pixel & 4 & 0.55 & 10.50 & \ddn{.04} & 1.128 & \dup{.031} & 73.7 & \dup{2.5} & .797 & \ddn{.010}\\
DMD, $w{=}3$ & pixel & 2 & 0.29 & 10.40 & \ddn{.14} & 1.112 & \dup{.015} & 70.9 & \ddn{.3} & .792 & \ddn{.015}\\
DMD, $w{=}3$ & pixel & 1 & 0.16 & 7.64 & \ddn{2.90} & 0.921 & \ddn{.176} & 53.0 & \ddn{18.2} & .689 & \ddn{.118}\\
DMD, $w{=}4.5$ & pixel & 4 & 0.55 & 11.19 & \dup{.65} & 1.137 & \dup{.040} & 74.2 & \dup{3.0} & .777 & \ddn{.030}\\
DMD, $w{=}7$ & pixel & 4 & 0.55 & 11.29 & \dup{.75} & 1.183 & \dup{.086} & 75.4 & \dup{4.2} & .774 & \ddn{.033}\\
DMD, $w{=}9$ & pixel & 4 & 0.55 & 11.03 & \dup{.49} & 1.212 & \dup{.115} & 73.6 & \dup{2.4} & .804 & \ddn{.003}\\
\midrule
\multicolumn{12}{@{}l}{\emph{ours: steps}}\\
1\,:\,1.5\,:\,1.5 & pixel & 4 & 0.55 & 11.61 & \dup{1.07} & 1.291 & \dup{.194} & 75.6 & \dup{4.4} & .855 & \dup{.048}\\
1\,:\,1.5\,:\,1.5 & pixel & 2 & 0.29 & \underline{11.67} & \dup{1.13} & \underline{1.318} & \dup{.221} & 75.1 & \dup{3.9} & .854 & \dup{.047}\\
1\,:\,1.5\,:\,1.5 & pixel & 1 & 0.16 & 9.58 & \ddn{.96} & 1.227 & \dup{.130} & 67.6 & \ddn{3.6} & .780 & \ddn{.027}\\
\midrule
\multicolumn{12}{@{}l}{\emph{ours: push ratio}}\\
1\,:\,3.0\,:\,0.0 & pixel & 4 & 0.55 & 11.41 & \dup{.87} & 1.205 & \dup{.108} & 75.9 & \dup{4.7} & .798 & \ddn{.009}\\
1\,:\,2.0\,:\,1.0 & pixel & 4 & 0.55 & 11.55 & \dup{1.01} & 1.261 & \dup{.164} & \textbf{76.1} & \dup{4.9} & .837 & \dup{.030}\\
1\,:\,1.5\,:\,1.5 & pixel & 4 & 0.55 & 11.61 & \dup{1.07} & 1.291 & \dup{.194} & 75.6 & \dup{4.4} & .855 & \dup{.048}\\
1\,:\,1.0\,:\,2.0 & pixel & 4 & 0.55 & \textbf{11.77} & \dup{1.23} & \textbf{1.329} & \dup{.232} & 75.4 & \dup{4.2} & .843 & \dup{.036}\\
1\,:\,0.0\,:\,3.0 & pixel & 4 & 0.55 & 11.47 & \dup{.93} & 1.298 & \dup{.201} & 74.2 & \dup{3.0} & .841 & \dup{.034}\\
\midrule
\multicolumn{12}{@{}l}{\emph{ours: judges, at 1\,:\,1.5\,:\,1.5}}\\
\sd{} + \minit{}-B & pixel & 4 & 0.55 & 11.61 & \dup{1.07} & 1.291 & \dup{.194} & 75.6 & \dup{4.4} & .855 & \dup{.048}\\
\sd{} + \minit{}-L & pixel & 4 & 0.55 & 11.34 & \dup{.80} & 1.264 & \dup{.167} & \underline{76.0} & \dup{4.8} & \textbf{.867} & \dup{.060}\\
SD3.5-L + \minit{}-B & pixel & 4 & 0.55 & 11.55 & \dup{1.01} & \underline{1.318} & \dup{.221} & 75.1 & \dup{3.9} & \underline{.857} & \dup{.050}\\
SD3.5-L + \minit{}-L & pixel & 4 & 0.55 & 11.14 & \dup{.60} & 1.300 & \dup{.203} & 75.7 & \dup{4.5} & .856 & \dup{.049}\\
\bottomrule
\end{tabular}
\end{table}

With one prior fixed, we now measure what the judges' unique contributions are. We distill \iris{} with itself as the prior and \sd{} and \minit{}-B as judges, producing a competitive few-step pixel generator. We then compare with DMD from the prior alone, across guidance scales, step counts, push ratios, and judge combinations (Table~\ref{tab:main}).

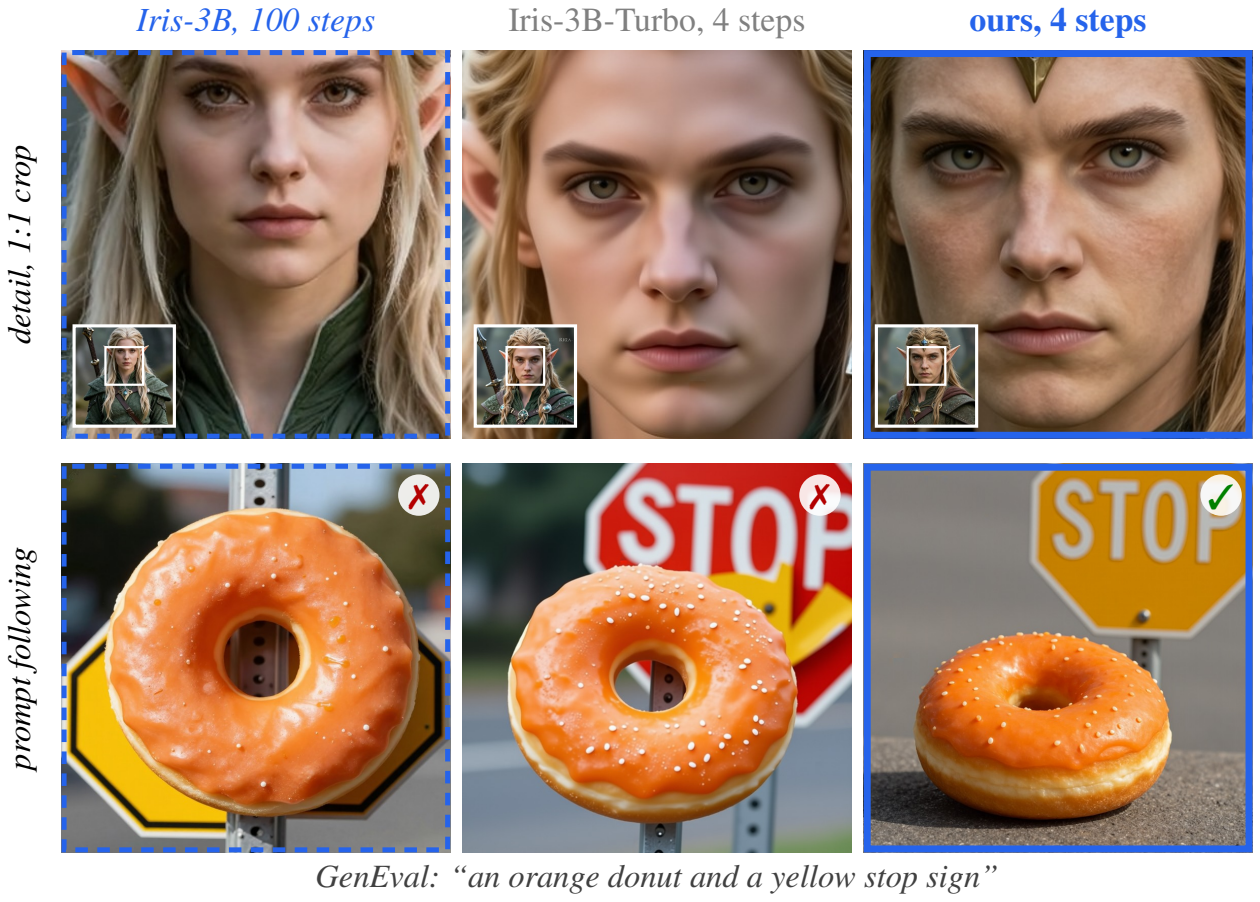
\begin{figure}[t]
\centering
\resizebox{\linewidth}{!}{\input{fig/fig_vsteacher}}
\caption{\textbf{Better than the prior and \iris{}-Turbo on the same prompt and seed.} Top: 1:1 crops of the $1024^2$ images with full image inset. Bottom: a \geneval{} prompt. The official scorer only marks our image as correct.}
\label{fig:vsteacher}
\end{figure}

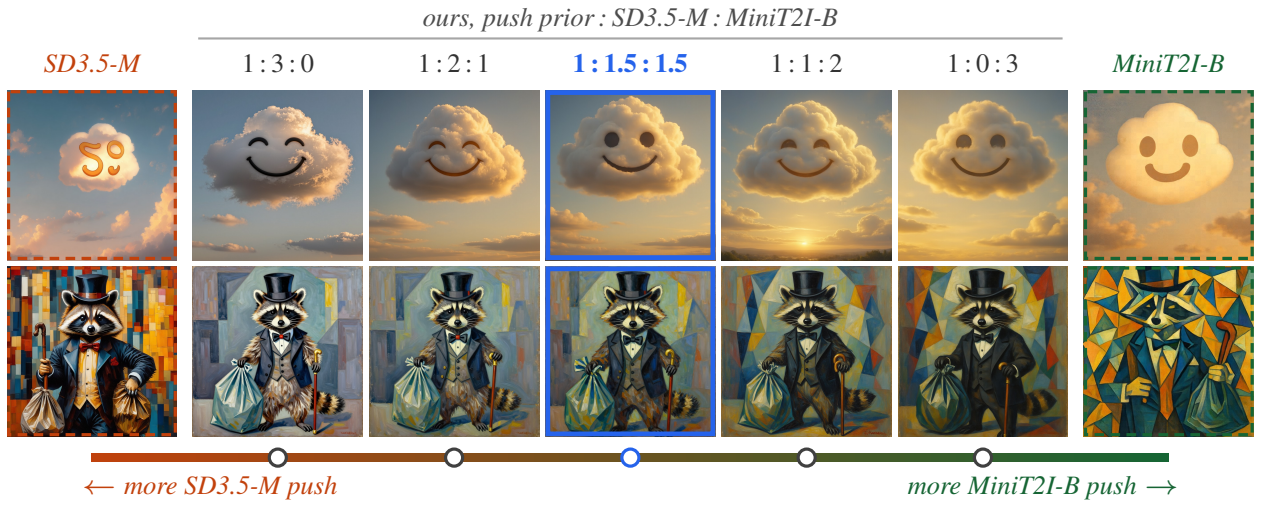
\begin{figure}[t]
\centering
\resizebox{\linewidth}{!}{\input{fig/fig_ratio_col}}
\caption{\textbf{The push ratio picks whose look the student takes.} One prompt and seed per row: the student at five push ratios, from all weight on \sd{} (1\,:\,3\,:\,0) to all on \minit{}-B (1\,:\,0\,:\,3), between the teachers themselves (dashed). More \minit{}-B push moves the student towards the warmer, more saturated look of \minit{}-B. More in Supp.~F.}
\label{fig:ratio}
\end{figure}

\paragraph{The student combines its teachers' strengths.} Distilled from the prior alone (DMD), the four-step student is even with its 100-step prior in preference scores. With both judges (1\,:\,1.5\,:\,1.5), it surpasses the prior on all four metrics (\eg \geneval{} .855 against .807) at $45\times$ lower latency (Figs.~\ref{fig:qual} and~\ref{fig:vsteacher}). It also scores above every teacher in HPSv3, IR and MUSIQ, and comes close to the prompt following of its $512^2$ judge \minit{}-B (.873) at $1024^2$, while no single teacher offers this combination. It leads every few-step model in the table, pixel or latent, in IR, MUSIQ and \geneval{}: only Z-Image-Turbo, a 6B-parameter latent model, has a higher HPSv3 at four steps.

\paragraph{The gain is not due to stronger guidance.} A judge acts through a guidance direction, so improvement could be stronger conditional guidance in disguise. However, at every guidance scale from $w{=}3$ to 9, the prior alone stays below a student trained with judges in preference and prompt following, and its \geneval{} does not rise at all (.77--.80, against .855 with judges; more details in Supp.~D).

\paragraph{A judge contributes what its reward prefers.}\looseness=-1  Table~\ref{tab:main} re-allocates a fixed total push between the two judges by tweaking the $r_j$ ratios (Sec.~\ref{sec:recipe}, Supp.~B).
\sd{} alone (1\,:\,3\,:\,0) as a judge, although a weaker generator than \iris{}%
, still lifts preference and quality over the prior alone (HPSv3 11.41 against 10.50), but leaves prompt following at the level of DMD (\geneval{} .798 against .797), since that is not one of SD3.5's strengths. Any share for \minit{}-B or \minit{}-L, strong prompt followers, lifts \geneval{} to .84--.86 or .867, respectively. For \minit{}-L, the largest gains are in position and counting, \minit{}-L's best categories (Supp.~D). The push ratio also sets which teacher's look the student tends towards, selecting among the prior's modes (Fig.~\ref{fig:ratio}).

\begin{figure}[t]
\centering
\includegraphics[width=\linewidth]{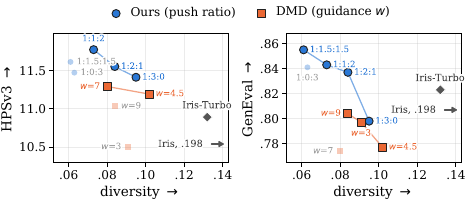}
\caption{\textbf{Diversity against quality.} Four-step \iris{} students of Table~\ref{tab:main}. Diversity is scored as mean pairwise cosine distance between the DINOv2~\cite{oquab2024dinov2} features of a \geneval{} prompt's four images. DMD trades variety for quality through its guidance $w$, ours through the weighting prior\,:\,\sd{}\,:\,\minit{}-B. Each recipe's Pareto front outlined. Our front lies above DMD's.}
\label{fig:divq}
\end{figure}

\paragraph{Tilting trades variety for few-step quality.} The judges tilt the prior towards what their rewards prefer (Eq.~\eqref{eq:multi_target}), so the student's variety falls by design. Distillation alone already reduces it (within-prompt DINOv2~\cite{oquab2024dinov2} diversity of .198 for the 100-step teacher, .091 for DMD, .132 for \iris{}-Turbo), and the judges lower it to .061 at 1\,:\,1.5\,:\,1.5. Raising DMD's guidance also trades variety for quality, but at a worse rate (Fig.~\ref{fig:divq}). However, at the same diversity as DMD with $w{=}9$ (.084), our approach at 1\,:\,2\,:\,1 is better on all four metrics (\geneval{} .837 against .804, HPSv3 11.55 against 11.03).
In exchange for diversity, our student is stronger in fewer sampling steps. Dropping from four steps to two loses little (\geneval{} .855 to .854, HPSv3 11.61 to 11.67), and at one step, the student keeps \geneval{} .780 and an IR above the 100-step teacher's, where one-step DMD instead falls to \geneval{} .689 and IR 0.921.

\takeaway{A judge need not be a better generator: it brings along its specific strengths and reward signal.}

\subsection{Joint distillation or merging?}\label{sec:exp_merge}

\begin{figure}[t]
\centering
\includegraphics[width=\linewidth]{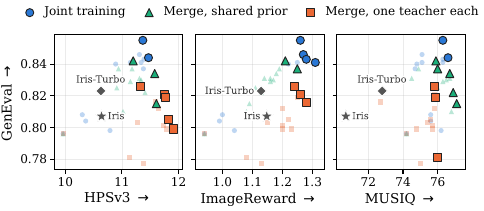}
\caption{\textbf{Joint training reaches what merging cannot.} Each point is a four-step \iris{} student. Each recipe's Pareto front is outlined. Merged students either share the prior and take one CA term each, or take one teacher's DM + CA in full.}%
\label{fig:merge}
\end{figure}

Since each judge acts on the student as a reward, one may ask whether the judges need to be part of the distillation at all, or whether a distilled prior could take each judge's reward separately, with the resulting LoRAs merged afterwards~\cite{dravid2024interpreting}. We train three \iris{} students that share the prior's DM term and each take one CA term (\iris{}'s, \sd{}'s or \minit{}-B's), and, as a control, three that each take one teacher in full and so share no prior. We merge their LoRAs as a weighted sum of their weight updates, without low-rank approximation (Supp.~B). We test ten different weight allocations and compare with joint training at twelve push ratios (Fig.~\ref{fig:merge}).

\paragraph{Joint training holds the front.} Where prompt following is highest, no merge reaches joint training, whose best run (\geneval{} .855) beats the best merge (.842) in HPSv3, IR, and MUSIQ. In IR, every merge is beaten by a joint run. Merges which perform better in HPSv3 and MUSIQ do so by giving up prompt following (\geneval{} .80--.83). Students that share no prior merge worse (\geneval{} at most .826), so a shared prior is what makes students mergeable, as the conflict between DM terms predicts (Sec.~\ref{sec:many}). Separate training is also computationally expensive since every student needs its own fake network, so training 3 students costs 1.8 times as much time as one joint run.

\takeaway{Joint distillation beats separately distilling students, and for a lower cost.}

%% file: fig/fig_roles.tex
\begin{tikzpicture}[x=1bp, y=-1bp, every node/.style={inner sep=0pt, outer sep=0pt}]
\def\T{27.6}
\def\hd#1#2{\node[anchor=base, font=\fontsize{4.8}{5.4}\selectfont, text=#1] at #2}
\hd{cmini}{(13.8, 5.2)} {\itshape base};
\hd{cgrey}{(58.25, 5.2)} {\bfseries no prior};
\hd{cmixed}{(102.7, 5.2)} {\bfseries three priors};
\hd{cmixed}{(147.15, 5.2)} {\bfseries two priors};
\hd{cprior}{(205.85, 5.2)} {\bfseries one prior};
\hd{cmini}{(13.8, 11.0)} {\itshape 100 steps};
\foreach \x/\r in {44.0/JJJ, 72.5/JAA, 102.7/PPP, 132.9/PPJ, 161.4/PAP, 191.6/PJJ, 220.1/PAJ}
  \node[anchor=base, font=\fontsize{5}{5.6}\selectfont] at (\x, 11.0) {\expandafter\rolesi\r};
\foreach \x/\v in {13.8/11.11, 44.0/10.69, 72.5/12.55, 102.7/11.64, 132.9/12.80, 161.4/12.62, 191.6/12.05, 220.1/12.84}
  \hd{black!70}{(\x, 16.6)} {\v};
\foreach \r/\p in {0/blackdog, 1/glass, 2/car} {
  \pgfmathsetmacro{\y}{20+\r*(\T+1.5)}
  \foreach \dx/\k in {0/base, 30.2/ccc, 58.7/coo, 88.9/ddd, 119.1/ddc, 147.6/dod, 177.8/dcc, 206.3/doc} {
    \node[anchor=north west] at (\dx,\y) {\includegraphics[width=\T bp, height=\T bp]{fig/roles/\p_\k.jpg}};
  }
  \draw[cmini, line width=0.6bp, dash pattern=on 1.8bp off 1.2bp] (0.3,\y+0.3) rectangle (\T-0.3,\y+\T-0.3);
}
\path (0, 20+3*\T+2*1.5+3) -- (1, 20+3*\T+2*1.5+3);
\end{tikzpicture}

%% file: fig/fig_compare.tex
\begin{tikzpicture}[x=1bp, y=-1bp, every node/.style={inner sep=0pt, outer sep=0pt}]
\def\T{39.2}
\def\cmphead#1#2#3#4#5{%
  \node[anchor=base, font=\fontsize{4.8}{5.4}\selectfont#5, text=#4] at (#1+19.6, 5.6) {#2};
  \node[anchor=base, font=\fontsize{4.8}{5.4}\selectfont#5, text=#4] at (#1+19.6, 10.8) {#3};}
\cmphead{0}{\iris{}}{100 steps}{cprior}{\itshape}
\cmphead{40.4}{\sd{}}{28 steps}{cjudge}{\itshape}
\cmphead{80.8}{\minit{}-B}{100 steps}{cmini}{\itshape}
\cmphead{123.5}{\iris{}-Turbo}{4 steps}{black!70}{}
\cmphead{163.9}{DMD, prior only}{4 steps}{black!70}{}
\cmphead{204.3}{ours}{4 steps}{cprior}{\bfseries}
\foreach \r/\id/\prompt in {
  0/pjit018s2/{A dramatic oil painting in the style of nineteenth-century marine art depicting a three-masted sailing ship heeling\,\ldots},
  1/show2081s1/{A transparent sculpture of a duck made out of glass. The sculpture is in front of a painting of a landscape.},
  2/show2074s0/{A star-shaped object glowing warmly amidst dark blue clouds of felt material, with soft lighting highlighting the\,\ldots},
  3/show2009s1/{A bowl of soup that looks like a monster made out of plasticine},
  4/show2101s0/{an astronaut sitting in a diner, eating fries, cinematic, analog film},
  5/show116s2/{apple tree, you bow your head to the apple tree in quiet simplicity, receive a blessing and a veil of motherofpearl\,\ldots}} {
  \pgfmathsetmacro{\y}{13+\r*48.8}
  \foreach \dx/\k in {0/iris, 40.4/sd, 80.8/mini, 123.5/turbo, 163.9/dmd, 204.3/ours}
    \node[anchor=north west] at (\dx,\y) {\includegraphics[width=\T bp, height=\T bp]{fig/compare/\id_\k.jpg}};
  \foreach \dx/\c in {0/cprior, 40.4/cjudge, 80.8/cmini}
    \draw[\c, line width=0.6bp, dash pattern=on 1.8bp off 1.2bp] (\dx+0.3,\y+0.3) rectangle (\dx+\T-0.3,\y+\T-0.3);
  \draw[cprior, line width=0.9bp] (204.75,\y+0.45) rectangle (204.3+\T-0.45,\y+\T-0.45);
  \node[anchor=base, font=\fontsize{4.9}{5.6}\selectfont\itshape, text=black!75] at (121.75, \y+\T+4.9) {``\prompt''};
}
\node[anchor=base, font=\fontsize{4.8}{5.4}\selectfont\bfseries, text=cprior] at (373.25, 5.6) {ours};
\node[anchor=base, font=\fontsize{4.8}{5.4}\selectfont, text=cprior] at (373.25, 10.8) {4 steps, other prompts};
\def\U{39.58}
\foreach \c/\r/\n/\id in {3/1/3/show2133s0, 1/0/2/show2082s0, 0/2/2/mja1332s0, 2/4/2/mja1736s0, 0/5/2/show2065s0,
    0/0/1/mja2347s0, 3/0/1/mja0071s0, 4/0/1/mja1976s0, 5/0/1/mja3034s0, 0/1/1/mja2900s0, 2/2/1/show2004s2, 2/3/1/mj033s1,
    0/4/1/mja0322s0, 1/4/1/mja0625s0, 4/4/1/mja0614s0, 5/4/1/mj029s1, 4/5/1/mja1465s0, 5/5/1/mja0680s0,
    2/6/1/mja1176s0, 3/6/1/mja1646s0, 4/6/1/mja2565s0, 5/6/1/mja0632s0} {
  \pgfmathsetmacro{\gx}{251.51+\c*(\U+1.2)}
  \pgfmathsetmacro{\gy}{13+\r*(\U+1.2)}
  \pgfmathsetmacro{\gs}{\n*\U+(\n-1)*1.2}
  \node[anchor=north west] at (\gx,\gy) {\includegraphics[width=\gs bp, height=\gs bp]{fig/gallery/\id.jpg}};
}
\end{tikzpicture}

%% file: fig/fig_vsteacher.tex
\begin{tikzpicture}[x=1bp, y=-1bp, every node/.style={inner sep=0pt, outer sep=0pt}]
\def\T{62}
\pgfmathsetmacro{\xA}{16}\pgfmathsetmacro{\xB}{16+62+2}\pgfmathsetmacro{\xC}{16+2*(62+2)}
\node[anchor=base, font=\fontsize{5.4}{6.4}\selectfont\itshape, text=cprior] at (\xA+31, 6) {\iris{}, 100 steps};
\node[anchor=base, font=\fontsize{5.4}{6.4}\selectfont, text=gray] at (\xB+31, 6) {\iris{}-Turbo, 4 steps};
\node[anchor=base, font=\fontsize{5.4}{6.4}\selectfont\bfseries, text=cprior] at (\xC+31, 6) {ours, 4 steps};
\newcommand{\vstile}[4]{%
  \node[anchor=north west] at (#1,#2) {\includegraphics[width=\T bp, height=\T bp]{#3}};
  \ifx A#4\draw[cprior, line width=0.8bp, dash pattern=on 2bp off 1.5bp] (#1+0.4,#2+0.4) rectangle (#1+\T-0.4,#2+\T-0.4);\fi
  \ifx C#4\draw[cprior, line width=1.1bp] (#1+0.55,#2+0.55) rectangle (#1+\T-0.55,#2+\T-0.55);\fi}
\newcommand{\vsinset}[5]{%
  \node[anchor=north west] at (#1+2,#2+\T-18) {\includegraphics[width=16bp, height=16bp]{#3}};
  \draw[white, line width=0.5bp] (#1+2,#2+\T-18) rectangle (#1+18,#2+\T-2);
  \draw[white, line width=0.35bp] (#1+2+16*#4,#2+\T-18+16*#5) rectangle (#1+2+16*#4+6,#2+\T-18+16*#5+6);}
\newcommand{\vsbadge}[3]{%
  \fill[white, opacity=0.9] (#1+\T-5,#2+5) circle (3.3bp);
  \ifx Y#3\node[text=green!50!black, font=\fontsize{5.6}{6}\selectfont] at (#1+\T-5,#2+5.2) {\ding{51}};
  \else\node[text=red!70!black, font=\fontsize{5.6}{6}\selectfont] at (#1+\T-5,#2+5.2) {\ding{55}};\fi}
\foreach \r/\name/\bx/\by in {0/elf/.3125/.2119} {
  \pgfmathsetmacro{\y}{9+\r*(\T+2)}
  \vstile{\xA}{\y}{fig/qual/\name_iris.jpg}{A}\vsinset{\xA}{\y}{fig/qual/\name_iris_full.jpg}{\bx}{\by}
  \vstile{\xB}{\y}{fig/qual/\name_turbo.jpg}{B}\vsinset{\xB}{\y}{fig/qual/\name_turbo_full.jpg}{\bx}{\by}
  \vstile{\xC}{\y}{fig/qual/\name_ours.jpg}{C}\vsinset{\xC}{\y}{fig/qual/\name_ours_full.jpg}{\bx}{\by}
}
\node[rotate=90, anchor=base, font=\fontsize{5.2}{6}\selectfont\itshape] at (11, 9+\T/2) {detail, 1:1 crop};
\foreach \r/\name/\prompt in {0/ge526/{an orange donut and a yellow stop sign}} {
  \pgfmathsetmacro{\y}{9+(\T+2)+2+\r*(\T+9)}
  \vstile{\xA}{\y}{fig/qual/\name_iris.jpg}{A}\vsbadge{\xA}{\y}{N}
  \vstile{\xB}{\y}{fig/qual/\name_turbo.jpg}{B}\vsbadge{\xB}{\y}{N}
  \vstile{\xC}{\y}{fig/qual/\name_ours.jpg}{C}\vsbadge{\xC}{\y}{Y}
  \node[anchor=base, font=\fontsize{5.2}{6}\selectfont\itshape, text=black!75] at (\xB+31, \y+\T+5.6) {\geneval{}: ``\prompt''};
}
\node[rotate=90, anchor=base, font=\fontsize{5.2}{6}\selectfont\itshape] at (11, {9+(\T+2)+2+\T/2}) {prompt following};
\end{tikzpicture}

%% file: fig/fig_ratio_col.tex
\begin{tikzpicture}[x=1bp, y=-1bp, every node/.style={inner sep=0pt, outer sep=0pt}]
\def\T{31.9}\def\h{15.95}
\def\cA{0}\def\cC{34.9}\def\cD{68.0}\def\cE{101.1}\def\cF{134.2}\def\cG{167.3}\def\cH{202.2}
\def\yT{16.6}
\node[anchor=base, font=\fontsize{5}{6}\selectfont\itshape, text=black!70] at (117.05, 4.6) {ours, push prior\,:\,\sd{}\,:\,\minit{}-B};
\draw[black!35, line width=0.4bp] (\cC+1, 6.9) -- (\cG+\T-1, 6.9);
\foreach \x/\lab/\col/\sty in {\cA/{\sd{}}/cjudge/\itshape, \cC/{1\,:\,3\,:\,0}/black!80/{}, \cD/{1\,:\,2\,:\,1}/black!80/{}, \cE/{1\,:\,1.5\,:\,1.5}/cprior/\bfseries, \cF/{1\,:\,1\,:\,2}/black!80/{}, \cG/{1\,:\,0\,:\,3}/black!80/{}, \cH/{\minit{}-B}/cmini/\itshape}
  \node[anchor=base, font=\fontsize{5}{6}\selectfont\sty, text=\col] at (\x+\h, 13.2) {\lab};
\foreach \r/\id in {0/m144s2, 1/m064s2} {
  \pgfmathsetmacro{\y}{\yT+\r*(\T+1.2)}
  \foreach \x/\k in {\cA/sd, \cC/r130, \cD/r121, \cE/r1515, \cF/r112, \cG/r103, \cH/mini}
    \node[anchor=north west] at (\x,\y) {\includegraphics[width=\T bp, height=\T bp]{fig/ratio/\id_\k.jpg}};
  \draw[cjudge, line width=0.6bp, dash pattern=on 1.8bp off 1.2bp] (\cA+0.3,\y+0.3) rectangle (\cA+\T-0.3,\y+\T-0.3);
  \draw[cmini, line width=0.6bp, dash pattern=on 1.8bp off 1.2bp] (\cH+0.3,\y+0.3) rectangle (\cH+\T-0.3,\y+\T-0.3);
  \draw[cprior, line width=0.9bp] (\cE+0.45,\y+0.45) rectangle (\cE+\T-0.45,\y+\T-0.45);
}
\pgfmathsetmacro{\yb}{\yT+2*\T+1.2+3.2}
\shade[left color=cjudge, middle color=black!12, right color=cmini] (\cA+\h,\yb) rectangle (\cH+\h,\yb+1.6);
\foreach \x/\c in {\cC/black!75, \cD/black!75, \cE/cprior, \cF/black!75, \cG/black!75}
  \filldraw[fill=white, draw=\c, line width=0.6bp] (\x+\h,\yb+0.8) circle (1.6bp);
\node[anchor=base west, font=\fontsize{5}{6}\selectfont\itshape, text=cjudge] at (\cA+\h-2, \yb+7.6) {$\leftarrow$ more \sd{} push};
\node[anchor=base east, font=\fontsize{5}{6}\selectfont\itshape, text=cmini] at (\cH+\h+2, \yb+7.6) {more \minit{}-B push $\rightarrow$};
\end{tikzpicture}

%% file: sec/5_conclusion.tex
\section{Conclusion}
\label{sec:conclusion}

When distilling from heterogeneous teachers, distribution-matching terms can conflict, whereas CFG augmentation terms simply add as rewards. One prior therefore suffices, and \method takes only the judgment of every other teacher to train a few-step pixel student. The resulting model is a state-of-the-art few-step pixel generator: it surpasses its 100-step prior and public few-step models, and new open models can join as judges without training additional networks. We hope \method opens doors for future work exploring the distillation of new combinations of varied image generators into lightweight few-step models.

\paragraph{Limitations.}
Finding the optimal push ratios between the CA terms of each teacher still requires some tuning for an optimal student. Also, since each judge brings its own look, such as the warmer tones of \minit{}-B (Fig.~\ref{fig:ratio}), scaling its push strength to increase qualities like prompt following is not an isolated effect. More generally, the judges tilt the prior towards what their rewards prefer, which lowers the student's sample diversity (Sec.~\ref{sec:exp_main}). Finally, a judge needs to support conditional and unconditional generation, which guidance-distilled teachers do not readily provide.

%% file: sec/X_suppl.tex
\clearpage
\setcounter{page}{1}
\maketitlesupplementary
\appendix
\renewcommand{\topfraction}{.85}\renewcommand{\dbltopfraction}{.85}\renewcommand{\bottomfraction}{.6}\renewcommand{\textfraction}{.1}
\renewcommand{\floatpagefraction}{.6}\renewcommand{\dblfloatpagefraction}{.6}\setcounter{topnumber}{3}\setcounter{dbltopnumber}{2}\setcounter{totalnumber}{5}

This supplement is organized as follows.
\begin{itemize}
\item Supp.~\ref{supp:proofs}, Derivations: guidance as reward, the guided DMD objective, teachers in different spaces, and what a judge transfers.
\item Supp.~\ref{supp:setup}, Extended experiment setup: training, evaluation, the encoder through which a teacher sees the student, and how the judges' pushes are set.
\item Supp.~\ref{supp:toy}, Toy example: the setting of Fig.~\ref{fig:toydm}, and how DM and CA terms combine.
\item Supp.~\ref{supp:results}, Extended results: Table~\ref{tab:main} in full, the role grid, what a judge transfers, judges against reward models, and a teacher in another latent space.
\item Supp.~\ref{supp:discussion}, Extended discussion: products of experts, why a pixel student, encoder or decoder, the prior's resolution.
\item Supp.~\ref{supp:qual}, Additional visualization: more samples for Figs.~\ref{fig:qual} and~\ref{fig:ratio}, and 126 more prompts.
\end{itemize}

\section{Derivations}\label{supp:proofs}

\paragraph{Notation.} For referring to latents in the diffusion sampling process, we use the notation of Sec.~\ref{sec:prelim}: $z_t=tz+(1-t)\varepsilon$. $0 < t < 1$, $t=1$ denotes the clean image, $\varepsilon\sim\mathcal N(0,I)$, the velocity is $v\approx\E[z-\varepsilon\,|\,z_t]$, and $s_t(z_t) = \nabla_{z_t}\log{p_t(z_t)}$. The DMD objective moves the student along the velocity gap $g=(v_w-v_\fake)/\kappa$.%

\subsection{Prompt reward from velocity differences}
Tweedie's formula \cite{efron2011tweedie} gives $\mathbb{E}[\varepsilon \mid z_t] = -(1-t)s_t(z_t).$ Then,
\begin{align*}
v(z_t) &= \E[z-\varepsilon \mid z_t]  \\
&= \frac{z_t}{t} - \frac{1-t}{t}\E[\varepsilon\mid z_t] - \E[\varepsilon\mid z_t] \\
&= \frac{z_t}{t} - (-(1-t)s_t(z_t))(\frac{1-t}{t} + 1) \\
&= \frac{z_t}{t} + \frac{1-t}{t}s_t(z_t)
\end{align*}
For the difference of two velocities $v_a$ and $v_b$ evaluated at the same $t$ and $z_t$, the first term cancels, giving Eq. \ref{eq:tweedie}.

\subsection{CFG direction as gradient of reward}
Classifier-free guidance \cite{ho2022cfg} adds the update direction $v_c - v_\varnothing$, with $c$ denoting the prompt. By Bayes' Rule,
\[
\log{p_t(z_t\mid c)} - \log{p_t(z_t)} = \log{p_t(c \mid z_t)} - \log{p(c)}
\]
So
\begin{align*}
s_c - s_\varnothing &= \nabla_{z_t}\log{p_t(z_t\mid c)} - \nabla_{z_t}\log{p_t(z_t)}\\
&= \nabla_{z_t}(\log{p_t(c \mid z_t)} + \log{p_t(z_t)}) - \nabla_{z_t}\log{p_t(z_t)}\\
&= \nabla_{z_t}\log{p_t(c \mid z_t)},
\end{align*}
which gives Eq. \ref{eq:reward}.

\subsection{DMD update objective} We denote the student generator with $G_\theta$ and student predictions $x = G_\theta(\xi, c)$ for a given prompt $c$ and input noise $\xi$. The re-noised student sample is then $x_t=tx+(1-t)\varepsilon$. For any smooth function $f$,
\begin{equation}
\grad_\theta\,\E_{\xi,\varepsilon}\big[f(x_t)\big]=\E\big[J_\theta\T\,t\,\grad f(x_t)\big],\qquad J_\theta=\partial G_\theta/\partial\theta .
\label{eq:chain}
\end{equation}
Write $q_{\theta,t}$ for the density of $x_t$, and fix the prompt $c$ and noise level $t$. The KL term in Eq.~\eqref{eq:F} is
\[
\KL\big(q_{\theta,t}\,\|\,p_t(\cdot\mid c)\big)
=
\E_{\xi,\varepsilon}\big[
    \log q_{\theta,t}(x_t)-\log p_t(x_t\mid c)
\big].
\]
Differentiating the KL with respect to $\theta$ gives
\begin{align*}
&\grad_\theta \KL\big(q_{\theta,t}\,\|\,p_t(\cdot\mid c)\big) \\ &= \grad_\theta \E_{\xi,\varepsilon}\big[\log q_{\theta,t}(x_t)-\log p_t(x_t\mid c)\big]
\\ &= \E_{\xi,\varepsilon}\big[tJ_\theta\T(s_q(x_t)-s_c(x_t))\big]
+ \E_{u\sim q_{\theta,t}}\big[ \grad_\theta\log q_{\theta,t}(u)\big],
\end{align*}
where $s_q(u)=\grad_u\log q_{\theta,t}(u)$ and
$s_c(u)=\grad_u\log p_t(u\mid c)$. The first term uses
$\partial x_t/\partial\theta=tJ_\theta$. In the second term, the derivative holds $u$ fixed, so
\[
\E_{u\sim q_{\theta,t}}\big[\grad_\theta\log q_{\theta,t}(u)\big]
= \int \grad_\theta q_{\theta,t}(u)\,du
= \grad_\theta 1 = 0.
\]
Thus, we obtain the DMD identity~\cite{yin2024dmd}
\begin{equation}
\grad_\theta\KL\big(q_{\theta,t}\,\|\,p_t(\cdot\mid c)\big)
=
\E_{\xi,\varepsilon}
\big[J_\theta\T\,t\,(s_q(x_t)-s_c(x_t))\big].
\label{eq:dmdid}
\end{equation}

\begin{proposition}\label{prop:tilt}
If the fake network is optimal and the normalizer $\kappa(t)$ is fixed and sample-independent, the expected guided DMD update is gradient descent on $F$ of Eq.~\eqref{eq:F}, with $\omega(t)=(1-t)/(t^2\kappa(t))$.
\end{proposition}

\paragraph{Proof.}
Let $\ell_t(\theta)$ be the loss at fixed $t$ in Eq.~\eqref{eq:F},
\[
\ell_t(\theta)
=
\KL\big(q_{\theta,t}\,\|\,p_t(\cdot\mid c)\big)
-\beta\,\E_{\xi,\varepsilon}[\R_t(x_t)].
\]
Using Eq.~\eqref{eq:dmdid} for the KL term and Eq.~\eqref{eq:chain} for the reward term gives
\[
-\grad_\theta\ell_t
=\E_{\xi,\varepsilon}\big[tJ_\theta\T(s_c-s_q+\beta\grad\R_t)(x_t)\big].
\]
By Eq.~\eqref{eq:split}, the score expression in parentheses equals $\frac{t}{1-t}(v_w-v_q)$, where $v_q$ is the student velocity. Since the fake network is optimal, $v_\fake=v_q$. The expected DMD update direction at fixed $t$ is therefore
\[
\E_{\xi,\varepsilon}\left[J_\theta\T\frac{(v_w-v_\fake)(x_t)}{\kappa(t)}\right]
=-\frac{1-t}{t^2\kappa(t)}\,\grad_\theta\ell_t.
\]
Averaging over $t$ gives $-\grad_\theta \E_t[\omega(t)\ell_t(\theta)]=-\grad_\theta F$. \qed

\subsection{Combining teachers in a shared space}
Fix $t$ and write $q=q_{\theta,t}$. Let $p_{i,t}$ be the
conditional density of teacher $i$, and let $\R_{j,t}$ be the prompt reward of teacher $j$. The derivation above identifies the conditional teacher--student velocity gap with descent on $\KL(q\|p_{i,t})$, and the conditional--unconditional velocity gap with ascent on $\E_q[\R_{j,t}]$. Both directions have the same factor $(1-t)/t^2$ at fixed $t$. Thus, a weighted sum of the unnormalized gaps gives, up to that common factor, the descent direction for the objective in Eq.~\eqref{eq:multi},
\[
F_K(q)
=
\sum_i a_i\,\KL(q\|p_{i,t})
-\sum_j\beta_j\,\E_q[\R_{j,t}].
\]

\subsection{Proof of Eq.~\texorpdfstring{\eqref{eq:multi_target}}{(6)}}
Fix $t$ and write $q=q_{\theta,t}$ and $p_i=p_{i,t}$.
Let $\alpha=\sum_i a_i>0$ and let $q^\star$ be the normalized density in Eq.~\eqref{eq:multi_target}, with normalizing constant $Z$. Taking logs gives
\[
\alpha\log q^\star
=\sum_i a_i\log p_i+\sum_j\beta_j\R_j-\alpha\log Z.
\]
Expanding the KL terms in Eq.~\eqref{eq:multi} and substituting this identity gives
\begin{align*}
F_K(q)
&=\E_q\left[\alpha\log q-\sum_i a_i\log p_i
                    -\sum_j\beta_j\R_j\right]\\
&=\E_q\left[\alpha\log q-(\alpha\log{q^*} + \alpha\log{Z})\right]\\
&=\alpha\,\KL(q\|q^\star)-\alpha\log Z.
\end{align*}
Since $Z$ is independent of $q$ and the KL is minimized at $q=q^\star$, Eq.~\eqref{eq:multi_target} gives the optimal density at fixed $t$.

\subsection{Teachers in different spaces}\label{supp:spaces}
Teacher $j$ evaluates the student image $x=G_\theta(\xi,c)$ in its own space. It first computes $E_j(x)$, where $E_j$ is its encoder, and then adds noise to obtain $z_{j,t}=tE_j(x)+(1-t)\varepsilon_j$, where $\varepsilon_j$ is standard Gaussian noise in that space. If $g_j$ is the velocity update direction at $z_{j,t}$, its contribution to the student update is
\begin{equation}
\theta\leftarrow
\theta+\eta\,\E\big[J_\theta\T J_{E_j}(x)\T g_j\big],
\label{eq:update}
\end{equation}
where $J_{E_j}(x)$ is the Jacobian of the encoder.

For the CA term, the chain rule gives the gradient of the teacher's reward with respect to the student image:
\[\grad_x \R_{j,t}(z_{j,t}) =
t\,J_{E_j}(x)\T\grad_{z_{j,t}}\R_{j,t}(z_{j,t}).\]
Each reward gradient is therefore a direction in pixel space, so these directions can be summed even when the teachers use different encoders.

For the prior's DM term, let $q_\theta$ be the distribution of clean student images. The encoded images have distribution $E_\#q_\theta$, and the KL term compares its noisy marginal to the prior's noisy density. Under the assumptions of Proposition ~\ref{prop:tilt}, the prior's DM update follows the negative gradient of this KL term with $E\circ G_\theta$ as the generator.

\subsection{What a judge transfers}\label{supp:transfer}
At a fixed noise level, let $q_\beta=p\,e^{\beta\R}/Z(\beta)$ be the density obtained by tilting the prior $p$ by the judge's reward $\R$, where $Z(\beta)=\int p\,e^{\beta\R}$. Differentiating $\E_{q_\beta}[f]=Z(\beta)^{-1}\int f\,p\,e^{\beta\R}$ with respect to $\beta$ gives
\begin{equation}
\frac{\dd}{\dd\beta}\E_{q_\beta}[f]
=
\E_{q_\beta}[f\R]
-\E_{q_\beta}[f]\,\E_{q_\beta}[\R] = \Cov_{q_\beta}(f,\R).
\label{eq:linresp}
\end{equation}
A small increase in judge weight raises the expected value of $f$ when $f$ covaries positively with the reward and lowers it when the covariance is negative.
Supp.~\ref{supp:transfer_exp} examines this relationship
empirically.

A judge can also change which layouts are most common.
Suppose the prior's support is partitioned into layout modes $M_m$ with probabilities $\pi_m$, and the reward is constant within each mode, with value $\R_m$. The tilted probability of mode $M_m$ is \[q_\beta(M_m) = \frac{\pi_m e^{\beta\R_m}} {\sum_{m'}\pi_{m'}e^{\beta\R_{m'}}}.\] The tilt multiplies the odds of layout $m$ relative to layout $m'$ by $e^{\beta(\R_m-\R_{m'})}$. A layout that is rare under the prior can therefore become more common than another layout if its reward advantage is large enough. Since the reward is constant within each mode, the conditional distribution within each layout stays the same.

\section{Extended experiment setup}\label{supp:setup}

\subsection{Training}\label{supp:impl}

\begin{algorithm}[t]
\caption{\textbf{Our recipe: one prior, many judges}, in PyTorch-like pseudocode. Blue: the prior; orange: a judge.}
\label{alg:recipe}
\pcfont
\pl{\pcm{G: student; P: prior, F: its fake network}}
\pl{\pcm{T(z,t,c,w): CFG velocity; T(z,t,c): conditional}}
\pl{\pcm{w\_P, w: CFG scales of P and of T (beta = w - 1)}}
\pl{\pcm{velocities as in Sec.~\ref{sec:prelim}: E[x - eps | x\_t]}}
\pl{\pcm{sample\_t(T): from T's noise density (Table~\ref{tab:teachers})}}
\pl{\pcm{add\_noise(z, t): t*z + (1-t)*eps, for all teachers}}
\pl{\pcm{vjp(E, x, g): J\_E(x).T @ g, one backprop through E}}
\pl{\pcm{kappa\_P, kappa\_T: DMD2's per-sample normalizers.}}
\pl{k = randint(K)\ \ \pcm{DMD2: only step k keeps its gradient}}
\pl{xi = rollout(G, c, k)\ \ \pcm{steps < k from pure noise}}
\pl{x = G(xi, c, k)\ \ \pcm{step k: clean prediction from xi}}
\vspace{3pt}
\pl{\pcm{prior: DM + CA, in pixels (E = identity)}}
\pl{t = sample\_t(P); x\_t = add\_noise(x, t)}
\pband{cprior!14}{u = g\_P = (P(x\_t, t, c, w\_P) - F(x\_t, t, c)) / kappa\_P}
\vspace{3pt}
\pl{\pcm{judges: CA only}}
\pl{for T, E, w, r in judges:\ \ \pcm{r: push ratio}}
\pl{\pin z = E(x)\ \ \pcm{resize, then VAE if latent}}
\pl{\pin t = sample\_t(T); z\_t = add\_noise(z, t)}
\pband{cjudge!14}{\pin g\_j = (T(z\_t, t, c, w) - T(z\_t, t, c)) / kappa\_T}
\pl{\pin p\_j = vjp(E, x, g\_j)\ \ \pcm{its push, in pixels}}
\pl{\pin u = u + r * norm(g\_P) / norm(p\_j) * p\_j}
\vspace{3pt}
\pl{x.backward(-u); opt\_G.step()\ \ \pcm{move x along u}}
\pl{\pcm{fake network: flow matching on x}}
\pl{fm(F, x.detach(), c).backward(); opt\_F.step()}
\end{algorithm}

Alg.~\ref{alg:recipe} gives one training step of the student and its fake network in PyTorch-like pseudocode.

\begin{table}[t]
\centering
\caption{\textbf{Students.} The fake network is a rank-32 LoRA on the prior. The \iris{} student's LoRA has $\alpha=128$, and its four steps start at $t=0, .08, .20, .43$. One step takes about 7.6\,s.}
\label{tab:hyper}
\footnotesize\setlength{\tabcolsep}{4pt}
\begin{tabular}{@{}lccc@{}}
\toprule
 & \minit{}-B/16 & \minit{}-L/16 & \iris{}\\
\midrule
parameters & 258M & 0.9B & 3B\\
trained & all & LoRA 192 & LoRA 64\\
resolution & $512^2$ & $512^2$ & $1024^2$\\
sampling steps & 4 & 4 & 4\\
learning rate & $2{\cdot}10^{-6}$ & $5{\cdot}10^{-5}$ & $2{\cdot}10^{-5}$\\
fake learning rate & $10^{-4}$ & $10^{-4}$ & $10^{-4}$\\
batch size & 4 & 4 & 4\\
training steps & 6k & 6k & 6k\\
EMA & .999 & .999 & .999\\
gradient clip & 10 & 10 & 10\\
H100 GPUs & 1 & 1 & 1 or 2\\
\bottomrule
\end{tabular}
\end{table}

\begin{table*}[t]
\centering
\caption{\textbf{Teachers}: what each sees of the student's image, and its guidance $w$. Every teacher draws noise levels $t\in[.02,.98]$ from its own density and runs its encoder in fp32. In the $512^2$ grid, \iris{}'s push is rescaled to \sd{}'s when both are present. For the \iris{} student, each judge's push is a ratio to the prior's (Supp.~\ref{supp:push}).}
\label{tab:teachers}
\footnotesize\setlength{\tabcolsep}{6pt}
\begin{tabular}{@{}llcccccc@{}}
\toprule
 & & \multicolumn{2}{c}{$512^2$ students (grid)} & \multicolumn{2}{c}{$1024^2$ \iris{} student} & \\
\cmidrule(lr){3-4}\cmidrule(lr){5-6}
teacher & space, resolution & input & $w$ & input & $w$ & noise density\\
\midrule
\sd{} & latent, $1024^2$ & encoded at $512^2$ & 4.5 & encoded at $1024^2$ & 4.5 & logit-normal, shift 3\\
\iris{} & pixel, $1024^2$ & upsampled to $1024^2$ (bicubic) & 5 & the prior & 3 & logit-normal, shift 4\\
\minit{}-B / -L & pixel, $512^2$ & the student's own base & 5 / 6 & averaged $2{\times}2$ to $512^2$ & 5 & logit-normal in its own $\tilde t$\\
\bottomrule
\end{tabular}
\end{table*}

\paragraph{Noise matching across teachers.} \minit{} uses its own time $\tilde t$ ($\tilde t=1$ clean) with a noise standard deviation of 2; $\tilde t$ is matched to the student's time $t$ at equal signal-to-noise ratio, $t=\tilde t/(2-\tilde t)$, so the common range $t\in[.02,.98]$ is $\tilde t\in[.039,.99]$. \iris{} and \sd{} use the flow parametrization with shifted densities (shift 4 and 3). Every teacher is used through the velocity of the student's interpolant at the matched $t$ (for a clean-image prediction $D$, $v=(D-z_t)/(1-t)$).

\paragraph{Merging LoRAs.} Student $j$ changes a weight by $\Delta W_j=\tfrac{\alpha_j}{r_j}B_jA_j$. For the merges of Sec.~\ref{sec:exp_merge}, we stack the $A_j$ row-wise and the $B_j$, each scaled by $w_j\alpha_j/r_j$, column-wise. The result is one LoRA of rank $\sum_jr_j$ whose update is $\sum_jw_j\Delta W_j$, without low-rank approximation.

\subsection{Evaluation}\label{supp:eval}
\paragraph{DrawBench.} Images are scored at native resolution by HPSv3, ImageReward and MUSIQ, on all 200 prompts with 4 seeds for the $512^2$ grid of Table~\ref{tab:gridL} and the \iris{} students and baselines of Tables~\ref{tab:main} and~\ref{tab:main_full}, and on a subset with 8 seeds for the merges of Sec.~\ref{sec:exp_merge}.

\paragraph{\geneval{}.} 553 prompts, 4 seeds, official repository scorer (Mask2Former detector, CLIP ViT-L/14 for colors). We run it offline and the published scores of \iris{} .798 / \iris{}-Turbo .820 are reproduced as .807 / .823.

\paragraph{Diversity.} DINOv2 ViT-L/14~\cite{oquab2024dinov2} class token of each \geneval{} image, mean pairwise cosine distance between the 4 seeds of a prompt, averaged over the 553 prompts.

\subsection{Seeing the student through a teacher's encoder}\label{supp:handoff}

A judge scores the student's image only after its own encoder has mapped it into the teacher's space, and its push returns through the same encoder.

\paragraph{Scale and precision.} $J_{E_j}\T$ rescales a push by a factor we do not choose ($\approx\!10\times$ for the \sd{} encoder at unit $\beta$), which is why the recipe sets each judge's strength as a ratio after the encoder (Sec.~\ref{sec:recipe}, Supp.~\ref{supp:push}). Guidance pushes are also small, a few percent of the magnitude of $x$, and bf16 rounding in the encoder is a sizeable fraction of them, so the encoder runs in fp32.

\paragraph{The decoder route.} Carrying the push back through the decoder instead is tested in Supp.~\ref{supp:encdec}.

\subsection{Setting the judges' push}\label{supp:push}

Each term is normalized by its own $\kappa$ in its own space. In DMD2's $x_0$-space form this is $w_t=(1-t)\kappa=\operatorname{mean}|z-D^{w}|$ with $D=z_t+(1-t)v$ (\sd{}: .31; \iris{}: .45). The nominal strengths are then the $\beta_j=w_j-1$: 2 for the \iris{} prior, 3.5 for the \sd{} judge, and 4 for the \minit{}-B judge. The pushes that reach the student's pixels are different. With \sd{} as the only judge at unit weight, its push is 11 times the prior's (median gradient norms over 6k steps of $1.8\cdot10^{-3}$ vs. $1.6\cdot10^{-4}$), a factor that comes from the \sd{} encoder's Jacobian. Unit weights, with the \minit{} judge tied to half of \sd{}'s push, therefore give the ratio 1\,:\,11\,:\,5.5.

We instead set each judge's push $r_j$ as a ratio relative to the prior's strength, measured after the encoder (Alg.~\ref{alg:recipe}, norms over the batch). The realized push then follows the set ratio: the training-log medians give a \minit{}-B push of .50 and 4.0 times the prior's for the ratios 2\,:\,1\,:\,1 and 1\,:\,8\,:\,4.

\section{Toy example}\label{supp:toy}

\begin{figure*}[htbp]
\centering
\includegraphics[width=\textwidth]{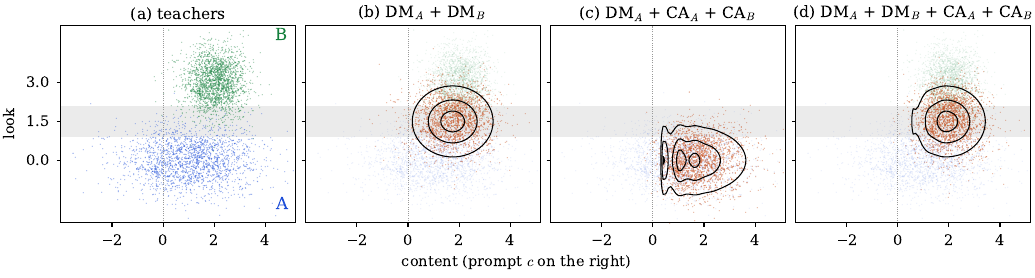}
\caption{\textbf{Content and look under DM and CA.} Panel (a) shows samples for prompt $c$ from teachers A (blue) and B (green). Panels (b)--(d) show student samples (orange) over samples from the DM teachers. Panel (c) shows the proposed objective: A supplies DM and CA, and B supplies CA. Black contours show the numerical target $q^\star$. The shaded band marks intermediate looks ($0.9<x_2<2.1$). The dotted line marks $x_1=0$. Table~\ref{tab:dmca2d} reports the fraction of samples to its left.}
\label{fig:dmca}
\end{figure*}

\subsection{Distilling two Gaussian teachers}\label{supp:toy_mix}

When two teachers generate samples in different regions, where does a student trained on both DM terms place its samples? Figure~\ref{fig:toydm} compares two pairs of scalar teachers. In panel (a), their distributions are well separated: $\mathcal N(2,0.5^2)$ and $\mathcal N(5,1^2)$. In panel (b), they overlap: $\mathcal N(3,0.5^2)$ and $\mathcal N(4,1^2)$. For each pair, we train one student with A's DM term and another with equal weights on both DM terms.

\paragraph{Training and evaluation.} We corrupt a clean sample $x_0$ as $y=\cos\vartheta\,x_0+\sin\vartheta\,\epsilon$, with $\epsilon\sim\mathcal N(0,1)$. Each model uses a $3\to32\to32\to1$ SiLU MLP $f$ with inputs $(y/3,\sin\vartheta,\cos\vartheta)$. Its clean prediction is $D=\cos\vartheta\,y+\sin^2\vartheta\,f$, and its velocity prediction is $-\sin\vartheta\,f$. Thus, we can average the teachers' velocities by averaging their network outputs, which we denote with $\bar f_{\rm teachers}$.

We fit the base model to $\mathcal N(0,1)$ and each teacher to its target Gaussian using velocity matching (5000 steps, batch size 512, EMA decay $0.995$). We then freeze these models. The student generates a sample in 16 Heun steps from $\vartheta=\pi/2$ to $0$, and we differentiate through all 16 steps. The online fake starts from the base model, takes 200 warm-up updates, and then takes five velocity-matching updates on fresh student samples per student update. For each generated sample $x$, we draw $\vartheta$ uniformly from $\{0.25,0.6,1.0,1.35\}$ and evaluate the online fake and teachers on the same noisy sample. We use their weighted prediction difference as the gradient with respect to $x$ and backpropagate it through the student. We train the joint student for 3600 updates and evaluate each student on 10{,}000 standard-normal quantiles across three seeds.

\paragraph{Prediction and results.} Averaging two teacher scores gives the score of their normalized geometric mean. Adding noise maps a teacher $\mathcal N(\mu_i,\tau_i^2)$ to $\mathcal N(\mu_i\cos\vartheta,\tau_i^2\cos^2\vartheta+\sin^2\vartheta)$, and the geometric mean of two Gaussians is centered at their precision-weighted mean. For the teachers of panel (a), whose variances differ, this center, divided by $\cos\vartheta$, moves from 2.60 for clean samples to 3.47 at $\vartheta=1.35$, so no single clean distribution matches the geometric mean at every noise level.

The student reaches the region between the two teachers within 600 updates. Its samples are initially spread across this region (standard deviation $1.07$ at step 600), then concentrate in the gap, within that range (final mean $2.84$, standard deviation $0.67$). For the overlapping teachers in panel (b), the student's samples instead concentrate where both teachers assign appreciable density (mean $3.28$, standard deviation $0.67$). As a control, the student trained on A alone closely matches A in both settings ($W_1=0.016$ and $0.05$).%

\subsection{What a judge transfers in two dimensions}\label{supp:dmca}

We then investigate whether adding a teacher B as a judge can improve how closely a student follows the prompt while preserving teacher A's look. To isolate these effects, we give each sample two coordinates. The horizontal coordinate $x_1$, represents content, or prompt alignment, while the vertical coordinate $x_2$ represents look or style.

\paragraph{Teacher distributions.} For the target prompt $c$, A draws content from $\mathcal N(1,1.3^2)$ and B from $\mathcal N(2,0.6^2)$. For the alternative prompt $c'$, both draw content from $\mathcal N(-2,0.6^2)$. Thus, B separates the two prompts more clearly than A. Each teacher draws look independently of content and uses the same look distribution for either prompt: $\mathcal N(0,0.7^2)$ for A and $\mathcal N(3,0.7^2)$ for B (Fig.~\ref{fig:dmca}a).

Within each teacher, look carries no information about the prompt once content is known: $p_j(c\mid x_1,x_2)=p_j(c\mid x_1)$ for $j\in\{A,B\}$. Both prompt rewards therefore reweight samples by content alone (Supp.~\ref{supp:transfer}). With A as the prior, this predicts that applying both teachers' rewards will preserve A's look.

\paragraph{Training.} We use the same 16-step student sampler as in the scalar experiment. The student and online fake use width-64 MLPs, and the conditional teachers use width-128 MLPs with label dropout probability $0.2$. We train for 4000 student updates per seed with three seeds. In runs with two DM terms, each receives weight $1/2$. For the proposed objective, A supplies both its DM and CA terms, and B supplies its CA term. We give all three terms unit weight. We also test both CA terms at unit weight with the two DM teachers. To compare the trained student with the distribution predicted by its objective, we minimize the same objective directly over the probability masses on a grid of 121 content values and 101 look values. The black contours in Fig.~\ref{fig:dmca} show the resulting distribution \(q^\star\).
\begin{table}[t]
\centering\scriptsize\setlength{\tabcolsep}{2.5pt}
\caption{\textbf{Gaussian toy for prompt $c$.} We report mean $x_2$, the fraction in the intermediate look band ($0.9<x_2<2.1$), mean $x_1$, and the fraction with negative $x_1$. Student statistics pool three seeds. Using two DM terms leads to students which produce intermediate looks.}
\label{tab:dmca2d}
\begin{tabular}{lcccc}
\toprule
 & mean $x_2$ & in band & mean $x_1$ & $P(x_1<0)$\\
\midrule
teacher A & 0.00 & .10 & 1.00 & .23\\
teacher B & 3.00 & .10 & 2.00 & .00\\
DM$_A$ & $-$0.01 & .10 & 0.99 & .23 \\
DM$_A$ + DM$_B$ & 1.50 & .58 & 1.73 & .02 \\
DM$_A$ + CA$_A$ + CA$_B$ & 0.00 & .10 & 1.77 & .00 \\
DM$_A$ + DM$_B$ + CA$_A$ + CA$_B$ & 1.51 & .58 & 2.00 & .00 \\
\bottomrule
\end{tabular}
\end{table}

\paragraph{Results.} Using both teachers for DM produces an intermediate look (Fig.~\ref{fig:dmca}b). The student's mean $x_2$ is $1.50$, halfway between A's mean of $0$ and B's mean of $3$. The shaded band between the two means contains $58\%$ of student samples but only $10\%$ of samples from each teacher (Table~\ref{tab:dmca2d}).

With A as the sole DM teacher, adding both teachers' CA terms moves mean $x_1$ from $0.99$ to $1.77$, close to the numerical target of $1.79$ (Fig.~\ref{fig:dmca}c). Mean $x_2$ stays near A's mean of zero. Under this objective, $10.3\%$ of samples fall in the intermediate look band and $0.13\%$ have $x_1<0$.

Panels (c) and (d) show why we use one DM teacher when the goal is to improve prompt following while preserving A's look. Both students receive the same two prompt rewards. With A as the sole prior, the student can shift content toward the target prompt while retaining A's look. Giving B equal DM weight also asks the student to match B's look, so the mean $x_2$ shifts from $0.00$ to $1.51$, halfway to B's mean of $3$. Since B scores the prompt using content alone, its CA term supplies the prompt information we want. Its DM term introduces a competing target for look or style and leads to samples neither teacher would generally produce. This motivates why we want to keep only one DM term in our distillation recipe.

\section{Extended results}\label{supp:results}

\subsection{Full results}\label{supp:full}
Table~\ref{tab:main_full} repeats Table~\ref{tab:main} with \geneval{} broken down by category, counting, colors, position and attribute binding, and with each system's within-prompt diversity, plotted against quality in Fig.~\ref{fig:divq}. By category, a higher guidance scale does not let the prior alone catch up with the judges: from $w{=}3$ to 9, DMD stays at or below .638 in counting and .718 in attribute binding, against .759 and .803 with the judges.

\begin{table*}[t]
\centering
\caption{\textbf{Table~\ref{tab:main} in full}, with \geneval{} by category. Settings as in Table~\ref{tab:main}: \iris{} students at $1024^2$. DMD distills \iris{} alone at guidance $w$, while ours keeps \iris{} at $w{=}3$ as the prior and adds \sd{} and \minit{}-B as judges (or the judges listed in the row name). The ratios describe the push strength ratio as prior\,:\,\sd{}\,:\,\minit{}-B. Models are evaluated on all 200 DrawBench prompts, 4 seeds. Latency is on one H100. div.: within-prompt diversity on \geneval{} (Supp.~\ref{supp:eval}). Bold: best student.}
\label{tab:main_full}
\footnotesize\setlength{\tabcolsep}{4pt}
\begin{tabular}{l c c c cccc cccc c}
\toprule
& & & & & & & & \multicolumn{4}{c}{\geneval{} categories} &\\
\cmidrule(lr){9-12}
 & space & steps & s/img$\downarrow$ & HPSv3$\uparrow$ & IR$\uparrow$ & MUSIQ$\uparrow$ & \geneval{}$\uparrow$ & count$\uparrow$ & colors$\uparrow$ & position$\uparrow$ & attribute$\uparrow$ & div.$\uparrow$\\
\midrule
\multicolumn{13}{l}{\emph{teachers}}\\
\iris{} & pixel & 100 & 24.8 & 10.54 & 1.097 & 71.2 & .807 & .662 & .918 & .613 & .710 & .198\\
\sd{} & latent & 28 & 3.10 & 8.85 & 0.841 & 71.5 & .662 & .559 & .830 & .217 & .537 & .359\\
SD3.5-L & latent & 28 & 6.61 & 9.69 & 1.001 & 72.3 & .713 & .675 & .848 & .253 & .595 & --\\
\minit{}-B, $512^2$ & pixel & 100 & 2.79 & 10.52 & 1.040 & 73.8 & .873 & .756 & .920 & .802 & .810 & .107\\
\minit{}-L, $512^2$ & pixel & 100 & 3.80 & 11.11 & 1.126 & 74.3 & .878 & .803 & .939 & .825 & .755 & .095\\
Z-Image~\cite{zimage2025} & latent & 50 & 16.6 & 9.76 & 0.886 & 72.5 & .748 & .756 & .875 & .425 & .535 & .327\\
\midrule
\multicolumn{13}{l}{\emph{few-step models}}\\
\iris{}-Turbo~\cite{tdm} & pixel & 4 & 0.55 & 10.89 & 1.189 & 72.4 & .823 & .719 & .936 & .647 & .677 & .132\\
FLUX.2-klein-4B~\cite{flux2klein} & latent & 4 & 0.54 & 10.65 & 1.046 & 71.4 & .823 & .847 & .875 & .630 & .645 & .219\\
Z-Image-Turbo~\cite{zimage2025} & latent & 8 & 1.44 & 11.21 & 0.965 & 73.6 & .751 & .725 & .843 & .448 & .580 & .167\\
Z-Image-Turbo~\cite{zimage2025} & latent & 4 & 0.78 & 11.78 & 0.973 & 72.5 & .764 & .756 & .864 & .475 & .585 & .158\\
SANA-Sprint 1.6B~\cite{chen2025sanasprint} & latent & 4 & 0.16 & 10.35 & 1.013 & 72.5 & .736 & .569 & .907 & .508 & .523 & .218\\
DMD2-SDXL~\cite{yin2024dmd2} & latent & 4 & 0.25 & 9.67 & 0.843 & 69.3 & .587 & .500 & .888 & .115 & .255 & .281\\
SDXL-Lightning~\cite{lin2024sdxl} & latent & 4 & 0.26 & 9.17 & 0.624 & 72.6 & .543 & .434 & .859 & .110 & .173 & .352\\
\midrule
\multicolumn{13}{l}{\emph{DMD~\cite{yin2024dmd}, \iris{} as the only teacher}}\\
DMD, $w{=}3$ & pixel & 4 & 0.55 & 10.50 & 1.128 & 73.7 & .797 & .638 & .872 & .613 & .688 & .091\\
DMD, $w{=}3$ & pixel & 2 & 0.29 & 10.40 & 1.112 & 70.9 & .792 & .506 & .848 & .728 & .705 & .104\\
DMD, $w{=}3$ & pixel & 1 & 0.16 & 7.64 & 0.921 & 53.0 & .689 & .491 & .787 & .543 & .495 & .144\\
DMD, $w{=}4.5$ & pixel & 4 & 0.55 & 11.19 & 1.137 & 74.2 & .777 & .494 & .827 & .700 & .680 & .102\\
DMD, $w{=}7$ & pixel & 4 & 0.55 & 11.29 & 1.183 & 75.4 & .774 & .572 & .843 & .578 & .683 & .080\\
DMD, $w{=}9$ & pixel & 4 & 0.55 & 11.03 & 1.212 & 73.6 & .804 & .588 & .883 & .660 & .718 & .084\\
\midrule
\multicolumn{13}{l}{\emph{ours: steps}}\\
1\,:\,1.5\,:\,1.5 & pixel & 4 & 0.55 & 11.61 & 1.291 & 75.6 & .855 & .759 & .920 & .678 & .803 & .061\\
1\,:\,1.5\,:\,1.5 & pixel & 2 & 0.29 & 11.67 & 1.318 & 75.1 & .854 & .725 & .936 & .725 & .778 & .057\\
1\,:\,1.5\,:\,1.5 & pixel & 1 & 0.16 & 9.58 & 1.227 & 67.6 & .780 & .738 & .854 & .555 & .658 & .072\\
\midrule
\multicolumn{13}{l}{\emph{ours: push ratio}}\\
1\,:\,3\,:\,0 & pixel & 4 & 0.55 & 11.41 & 1.205 & 75.9 & .798 & .663 & .856 & .630 & .670 & .095\\
1\,:\,2\,:\,1 & pixel & 4 & 0.55 & 11.55 & 1.261 & \textbf{76.1} & .837 & .719 & .902 & .733 & .705 & .084\\
1\,:\,1.5\,:\,1.5 & pixel & 4 & 0.55 & 11.61 & 1.291 & 75.6 & .855 & .759 & .920 & .678 & .803 & .061\\
1\,:\,1\,:\,2 & pixel & 4 & 0.55 & \textbf{11.77} & \textbf{1.329} & 75.4 & .843 & .703 & .910 & .688 & .803 & .073\\
1\,:\,0\,:\,3 & pixel & 4 & 0.55 & 11.47 & 1.298 & 74.2 & .841 & .666 & .926 & .690 & .795 & .063\\
\midrule
\multicolumn{13}{l}{\emph{ours: judges, at 1\,:\,1.5\,:\,1.5}}\\
\sd{} + \minit{}-B & pixel & 4 & 0.55 & 11.61 & 1.291 & 75.6 & .855 & .759 & .920 & .678 & .803 & .061\\
\sd{} + \minit{}-L & pixel & 4 & 0.55 & 11.34 & 1.264 & 76.0 & \textbf{.867} & \textbf{.784} & \textbf{.944} & .730 & \textbf{.815} & .065\\
SD3.5-L + \minit{}-B & pixel & 4 & 0.55 & 11.55 & 1.318 & 75.1 & .857 & .709 & .899 & \textbf{.738} & .810 & .069\\
SD3.5-L + \minit{}-L & pixel & 4 & 0.55 & 11.14 & 1.300 & 75.7 & .856 & .766 & .934 & .708 & .795 & .069\\
\bottomrule
\end{tabular}
\end{table*}

\subsection{The role grid}\label{supp:grid}

The grid of Table~\ref{tab:gridL} varies the roles of three teachers for both $512^2$ students. One further result on it follows.

\paragraph{Without a prior.} With no DM term, nothing ties the student to a distribution, and whether it holds depends on the student. On B, all seven judge-only setups still generate meaningful images at 6k steps (HPSv3 8.6--11.6). However, on L, the three setups without the \sd{} judge collapse by 6k steps (\minit{} judge only $-0.24$; \iris{} judge only 2.13; both 5.20), while the four with it do not (the best, \sd{} as the only judge, reaches 12.55). The larger student leaves its initialization sooner.

\subsection{What a judge transfers}\label{supp:transfer_exp}

\begin{table}[!tb]
\centering
\caption{\textbf{What a judge transfers.} \geneval{} by category over the push ratios. \iris{} students at $1024^2$, four generation steps, 6k training steps. Ratios are push strengths of prior\,:\,\sd{}\,:\,\minit{}, rows ordered by the \minit{} push. 1\,:\,11\,:\,0 and 1\,:\,11\,:\,5.5 come from unit weights (Supp.~\ref{supp:push}).}
\label{tab:transfer}
\scriptsize\setlength{\tabcolsep}{3pt}
\begin{tabular}{lccccc}
\toprule
 & all & count & colors & position & attribute\\
\midrule
\multicolumn{6}{l}{\emph{teachers}}\\
\iris{} & .807 & .662 & .918 & .613 & .710\\
\sd{} & .662 & .559 & .830 & .217 & .537\\
\minit{}-B & .873 & .756 & .920 & .802 & .810\\
\minit{}-L & .878 & .803 & .939 & .825 & .755\\
\midrule
\multicolumn{6}{l}{\emph{students}}\\
DMD, $w{=}3$ (prior only) & .797 & .638 & .872 & .613 & .688\\
1\,:\,3\,:\,0 & .798 & .663 & .856 & .630 & .670\\
1\,:\,11\,:\,0 & .816 & .697 & .856 & .685 & .695\\
2\,:\,1\,:\,1 & .843 & .731 & .888 & .738 & .730\\
1\,:\,2\,:\,1 & .837 & .719 & .902 & .733 & .705\\
1\,:\,1.5\,:\,1.5 & .855 & .759 & .920 & .678 & .803\\
1\,:\,1\,:\,2 & .843 & .703 & .910 & .688 & .803\\
1\,:\,4\,:\,2 & .825 & .678 & .910 & .655 & .748\\
1\,:\,0\,:\,3 & .841 & .666 & .926 & .690 & .795\\
1\,:\,8\,:\,4 & .843 & .775 & .902 & .633 & .790\\
1\,:\,11\,:\,5.5 & .821 & .747 & .886 & .603 & .745\\
\midrule
\multicolumn{6}{l}{\emph{students, \minit{}-L in place of \minit{}-B}}\\
1\,:\,1.5\,:\,1.5 & .867 & .784 & .944 & .730 & .815\\
1\,:\,11\,:\,5.5 & .820 & .784 & .875 & .565 & .755\\
\bottomrule
\end{tabular}
\end{table}

A judge lifts the statistics that covary with its reward (Supp.~\ref{supp:transfer}), so it should lift the categories its teacher is good at. Table~\ref{tab:transfer} tests this over the push ratios.

\paragraph{\sd{} transfers little.} \sd{} is the weakest teacher in most categories. As the only judge, at 3 or 11 times the prior's push, it leaves the student's prompt following near the prior alone's (.798 and .816 against .797).

\paragraph{\minit{}-B transfers attribute binding and colors.} Attribute binding is \minit{}-B's strength (.810 against \iris{}'s .710). Any share for \minit{}-B lifts the student's attribute binding from .670--.695 with \sd{} alone to .705--.803, and its colors from .856 to .886--.926.

\paragraph{Not every strength transfers.} \minit{}-B also places objects well (.802 against \iris{}'s .613), yet the student's position score falls as the \minit{}-B push grows, from .738 at 2\,:\,1\,:\,1 to .603 at 1\,:\,11\,:\,5.5. Supp.~\ref{supp:transfer} suggests why: a judge can select a mode of the prior, not lift every statistic.

\begin{figure*}[p]
\centering
\input{fig/fig_judges_supp}
\caption{\textbf{Judges of two sizes.} One prompt and seed per row, the first being the teaser's: the prior on its own (dashed) and four students that differ only in their judges, \sd{} or SD3.5-L with \minit{}-B or \minit{}-L (push 1\,:\,1.5\,:\,1.5, four steps). Under each name: HPSv3 / \geneval{} (Table~\ref{tab:main_full}). Framed: the student of the main paper.}
\label{fig:judges_supp}
\end{figure*}
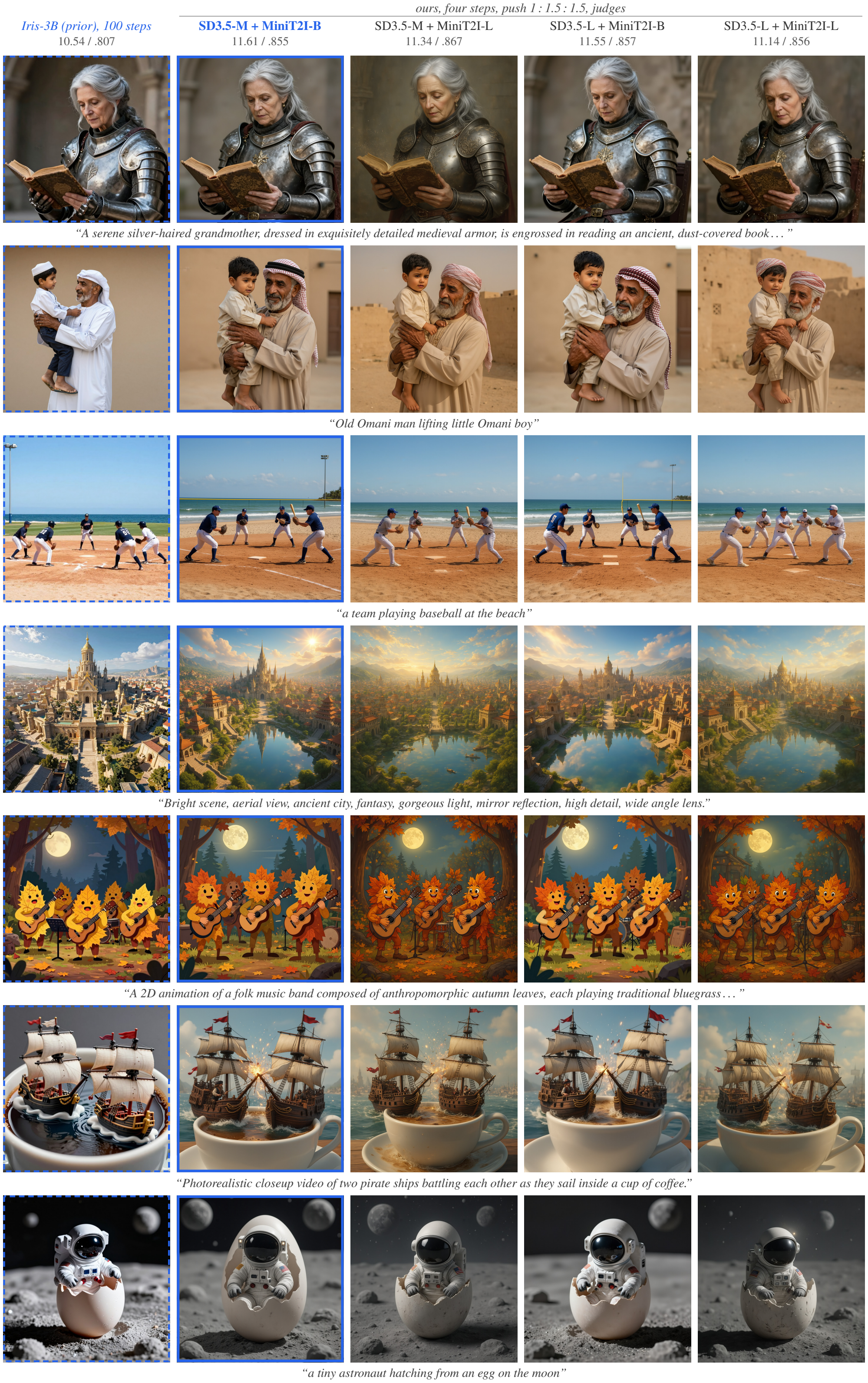

\paragraph{A larger judge transfers more of its strengths.} With \minit{}-L in place of \minit{}-B at 1\,:\,1.5\,:\,1.5, the largest gains are in position (.730 against .678) and counting (.784 against .759), the two categories where \minit{}-L leads \minit{}-B most as a teacher (.825 and .803 against .802 and .756), and \geneval{} reaches .867. At unit weights, where the judges' push is 16.5 times the prior's, the larger judge brings no gain (.820 against .821). Fig.~\ref{fig:judges_supp} shows the four students with \sd{} or SD3.5-L and \minit{}-B or \minit{}-L as judges: they share each prompt's composition and differ in rendering, which is darker and more muted with \minit{}-L.

\subsection{Teachers as judges or explicit rewards}\label{supp:rewards}

Our judges act as rewards taken from teachers. A natural alternative uses explicit reward models instead. We follow the reward set and loss of ReNO~\cite{eyring2024reno}, $5\,(1-\text{HPSv2.1}) + 0.05\,(30-\text{PickScore}) + (2-\text{ImageReward})$~\cite{wu2023hpsv2,kirstain2023pickapic,xu2023imagereward}, but optimize the student's weights rather than the initial noise, with the gradient taken through the last sampling step. We use two reward sets. The first, HPSv2.1 and PickScore, keeps HPSv3 and ImageReward held out for evaluation. The second adds ImageReward with ReNO's weight and HPSv3, weighted so that its gradient on the image matches that of HPSv2.1. Each set is used in two ways. \emph{Rewards only} fine-tunes the prior-only DMD student for up to 2k further steps. \emph{Prior + rewards} follows our recipe but with the rewards in place of the judges, trained from scratch for 6k steps with the rewards' push set to the judges' total strength, which we have kept at three times the prior's.

\begin{table}[!tb]
\centering\scriptsize\setlength{\tabcolsep}{3pt}
\caption{\textbf{Explicit rewards against teacher judges.} \iris{} students at $1024^2$, four steps, one run each. HPSv3, ImageReward (IR) and MUSIQ on DrawBench (200 prompts $\times$ 4 seeds), official \geneval{}, and diversity (div.), the mean DINOv2 distance between the images of one \geneval{} prompt. $^\dagger$: a training target of that row.}
\label{tab:rewards}
\begin{tabular}{@{}lccccc@{}}
\toprule
 & HPSv3$\uparrow$ & IR$\uparrow$ & MUSIQ$\uparrow$ & \geneval{}$\uparrow$ & div.$\uparrow$\\
\midrule
DMD, prior only & 10.50 & 1.128 & 73.7 & .797 & .091\\
\midrule
\multicolumn{6}{@{}l}{\emph{rewards: HPSv2.1 + PickScore}}\\
rewards only, +0.5k & 13.96 & 1.277 & 62.5 & .766 & .099\\
rewards only, +1k & 13.77 & 1.333 & 63.0 & .740 & .107\\
rewards only, +2k & 13.58 & 1.414 & 60.3 & .754 & .100\\
prior + rewards & 10.90 & 1.131 & 74.2 & .795 & .110\\
\midrule
\multicolumn{6}{@{}l}{\emph{rewards: HPSv2.1 + PickScore + ImageReward + HPSv3}}\\
rewards only, +0.5k & 14.04$^\dagger$ & 1.308$^\dagger$ & 69.1 & .769 & .121\\
rewards only, +1k & 14.75$^\dagger$ & 1.393$^\dagger$ & 62.9 & .769 & .115\\
rewards only, +2k & 15.02$^\dagger$ & 1.475$^\dagger$ & 60.4 & .774 & .101\\
prior + rewards & 10.58$^\dagger$ & 1.167$^\dagger$ & 73.9 & .796 & .111\\
\midrule
prior + judges (ours) & 11.61 & 1.291 & \textbf{75.6} & \textbf{.855} & .061\\
\bottomrule
\end{tabular}
\end{table}

\paragraph{Rewards alone raise their scores but degrade the image.} Fine-tuned on rewards alone, the student overtakes ours in preference scores, including the held-out ones: with two rewards, HPSv3 13.58 and IR 1.414 against our 11.61 and 1.291 (Table~\ref{tab:rewards}). Image quality and composition fall instead. MUSIQ drops by up to 13 points below the prior's, and \geneval{} ends .08 to .12 below ours. Fig.~\ref{fig:rewards} shows why: whatever the prompt, the rewards add a warm glow, bokeh and extra props, enlarge eyes and smooth skin, and over-sharpen texture. Adding ImageReward and HPSv3 to the rewards raises those two scores further (15.02 and 1.475) and leaves the other metrics where they were.

\paragraph{Next to the prior, rewards barely move the student.} Used exactly as our judges are, at the same strength, rewards leave the student close to the prior alone (\geneval{} .795 and .796 against .797, HPSv3 10.90 and 10.58 against 10.50), whereas teacher judges reach .855 and 11.61. A teacher's conditional direction carries what the prompt asks for at every noise level and at full resolution, whereas the reward models score a downsampled image along a few directions of preference, which the prior's push outweighs. Reward judges also keep the prior's diversity (.110 and .111 against .091), while teacher judges narrow it (.061).

\subsection{A teacher in another latent space}\label{supp:zimage}

In the main recipe, the only latent teacher is \sd{}. We ask whether a teacher in a different latent space works as a judge when nothing changes except that it sees the student through its own encoder (Supp.~\ref{supp:handoff}). Z-Image~\cite{zimage2025} (6B) works in the latent space of the Flux autoencoder (16 channels, $8\times$ downsampling), not in that of \sd{}. We use it as the \sd{} judge is used: frozen, CA term only, through its own encoder, and, like every teacher in the paper, at its own noise-level density (its scheduler's shift of 6) and guidance (4 on its model card, $w{=}5$ in our notation). Everything else follows the main recipe: \iris{} is the prior, the student generates in four steps, we use 6k training steps, batch size 4, and a total judge push strength three times the prior's. Z-Image takes the place of either judge, joins both, or is the only judge (Table~\ref{tab:zimage}, Fig.~\ref{fig:zimage}).

\begin{table}[!tb]
\centering\scriptsize\setlength{\tabcolsep}{3pt}
\caption{\textbf{A teacher in another latent space.} \iris{} students at $1024^2$, four generation steps, 6k training steps, one run each. We name students by their judges and give push ratios prior\,:\,judges. Metrics are as in Table~\ref{tab:rewards}.}
\label{tab:zimage}
\begin{tabular}{@{}lccccc@{}}
\toprule
 & HPSv3$\uparrow$ & IR$\uparrow$ & MUSIQ$\uparrow$ & \geneval{}$\uparrow$ & div.$\uparrow$\\
\midrule
\multicolumn{6}{@{}l}{\emph{teachers}}\\
Z-Image, 50 steps & 9.76 & 0.886 & 72.5 & .748 & .327\\
\sd{}, 28 steps & 8.85 & 0.841 & 71.5 & .662 & .359\\
\midrule
\multicolumn{6}{@{}l}{\emph{no judge (DMD)}}\\
prior only & 10.50 & 1.128 & 73.7 & .797 & .091\\
\midrule
\multicolumn{6}{@{}l}{\emph{one judge, 1\,:\,3}}\\
Z-Image & 10.55 & 1.180 & 73.6 & .807 & .109\\
\sd{} & 11.41 & 1.205 & 75.9 & .798 & .095\\
\minit{}-B & 11.47 & 1.298 & 74.2 & .841 & .063\\
\midrule
\multicolumn{6}{@{}l}{\emph{two judges, 1\,:\,1.5\,:\,1.5}}\\
\sd{} + \minit{}-B & 11.61 & 1.291 & 75.6 & .855 & .061\\
Z-Image + \minit{}-B & 11.48 & 1.265 & 73.8 & .837 & .065\\
\sd{} + Z-Image & 10.78 & 1.185 & 75.3 & .813 & .100\\
\midrule
\multicolumn{6}{@{}l}{\emph{three judges, 1\,:\,1\,:\,1\,:\,1}}\\
\sd{} + Z-Image + \minit{}-B & 11.52 & 1.301 & 75.7 & .830 & .081\\
\bottomrule
\end{tabular}
\end{table}

\paragraph{Z-Image can replace \sd{}.} With Z-Image and \minit{}-B as judges, the student is at the level of the main recipe: HPSv3 11.48 against 11.61, IR 1.265 against 1.291 and \geneval{} .837 against .855 (Table~\ref{tab:zimage}). From the same noise, all students draw images close to one another and far from the Z-Image teacher's own look (Fig.~\ref{fig:zimage}). Every student also scores above this teacher on all four metrics despite generating in four steps compared to 50.

\paragraph{A third judge neither helps nor hurts.} With all three judges at 1\,:\,1\,:\,1\,:\,1, the student reaches HPSv3 11.52, IR 1.301, MUSIQ 75.7 and \geneval{} .830, level with the two pairs that include \minit{}-B.

\paragraph{Composition comes with the \minit{}-B judge.} Every student with the \minit{}-B judge reaches \geneval{} .830 to .855. Without it, \geneval{} stays near .81: .813 with \sd{} and Z-Image, .807 with Z-Image alone and .798 with \sd{} alone. Z-Image alone still improves on the prior (\geneval{} .807 against .797, IR 1.180 against 1.128).

\paragraph{Diversity follows the \minit{}-B judge.} With it, within-prompt diversity is .061 to .081; without it, .095 to .109.

\begin{figure*}[p]
\centering
\includegraphics[width=\linewidth]{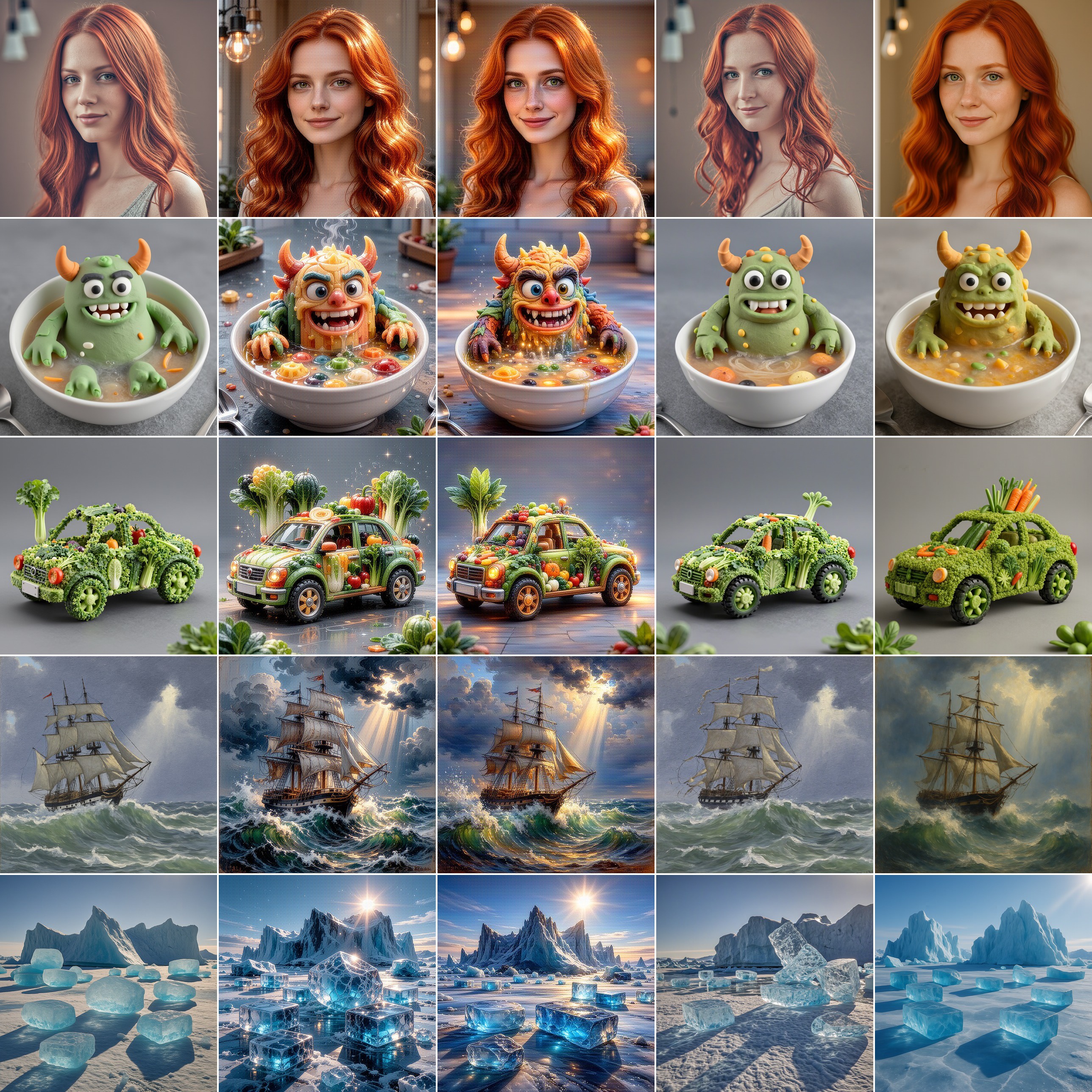}\\[2pt]
{\footnotesize\setlength{\tabcolsep}{0pt}%
\begin{tabular}{*{5}{>{\centering\arraybackslash}p{0.2\linewidth}}}
DMD, prior only & Rewards only & Rewards only & Prior + rewards & Prior + judges (ours)\\
& (HPSv2.1 + PickScore, +2k) & (all four, +2k) & (all four) & \\
\end{tabular}}
\caption{\textbf{Explicit rewards against teacher judges.} Rewards alone pull every image towards the same look, whatever the prompt: a warm HDR glow, light rays and bokeh, extra props, larger eyes and smoother skin, and over-sharpened texture. Next to the prior, the same rewards barely change the image. Teacher judges keep the prior's layout and add color and detail. Same prompt and seed per row.}
\label{fig:rewards}
\end{figure*}

\begin{figure*}[p]
\centering
\includegraphics[width=\linewidth]{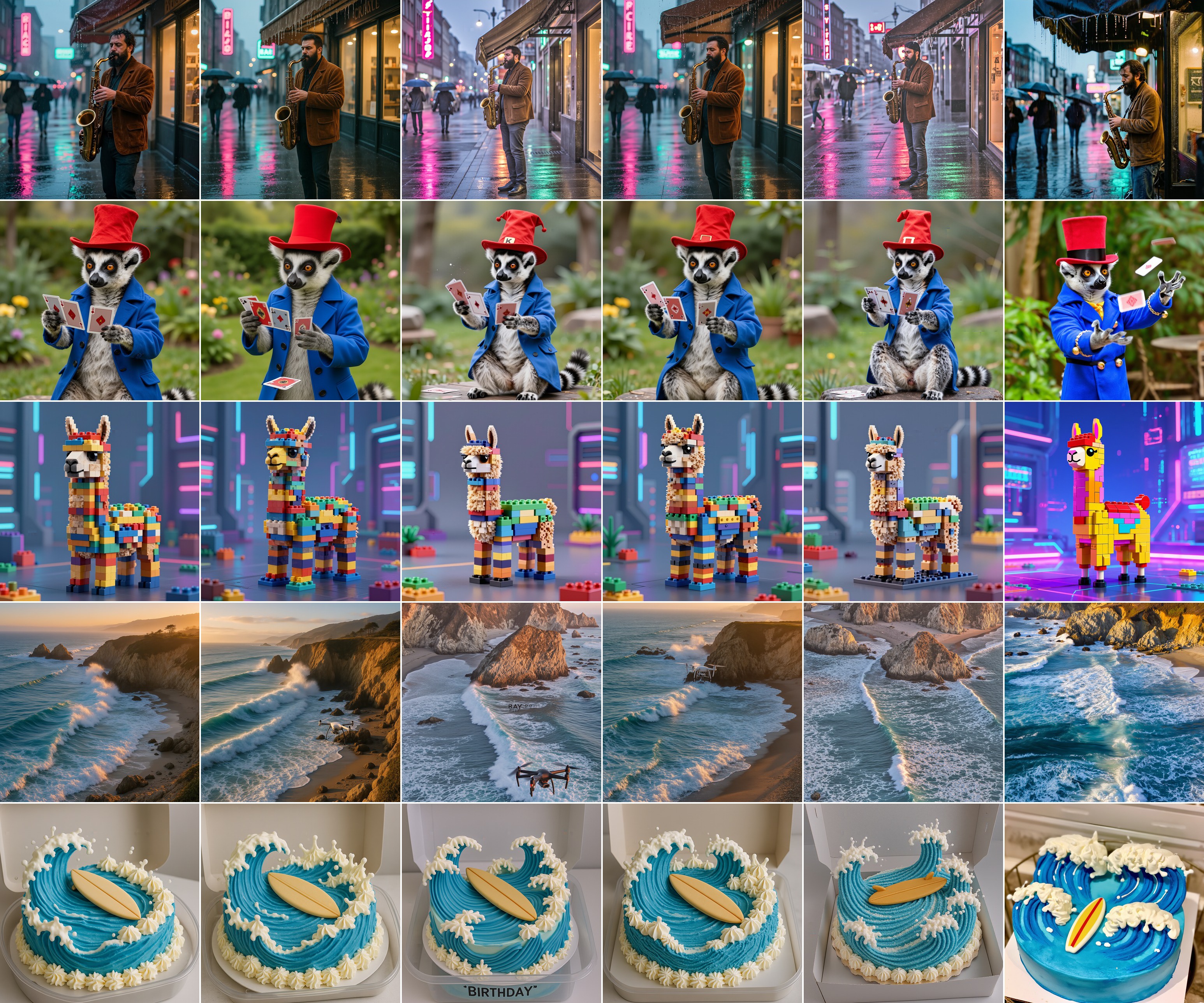}\\[2pt]
{\footnotesize\setlength{\tabcolsep}{0pt}%
\begin{tabular}{*{6}{>{\centering\arraybackslash}p{0.1667\linewidth}}}
\sd{} + \minit{}-B & Z-Image + \minit{}-B & \sd{} + Z-Image & all three & Z-Image alone & Z-Image teacher\\
\end{tabular}}
\caption{\textbf{A teacher in another latent space.} Z-Image, whose latent space differs from that of \sd{}, works as a judge: every student that uses it renders the prompts as cleanly as ours. Same prompt and seed per row.}
\label{fig:zimage}
\end{figure*}

\section{Extended discussion}\label{supp:discussion}

\begin{figure*}[t]
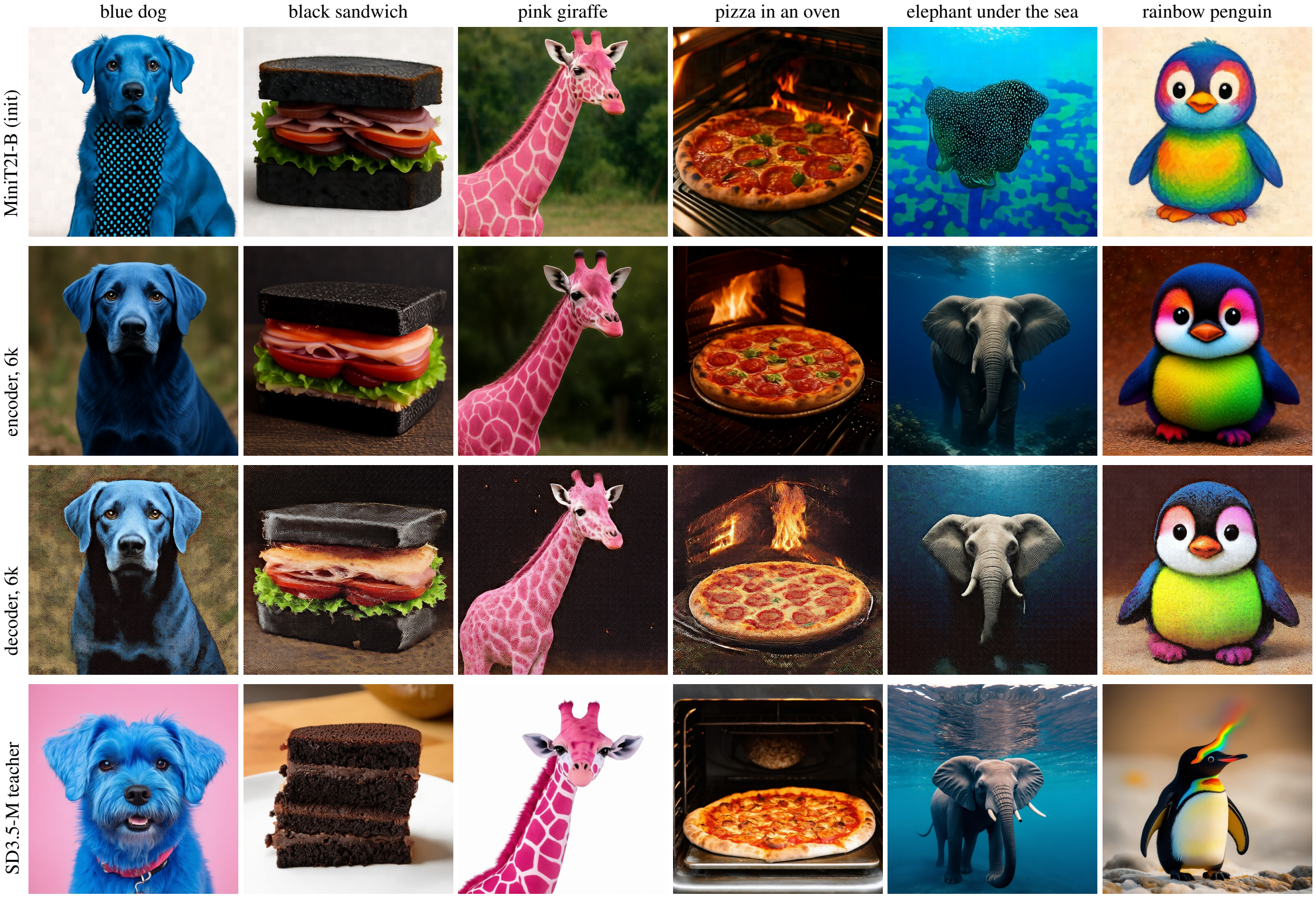

\centering
\setlength{\tabcolsep}{1pt}
\newcommand{\encdecimg}[2]{\includegraphics[width=0.153\linewidth]{fig/encdec/#1_#2.jpg}}
\begin{tabular}{@{}c@{\hspace{3pt}}cccccc@{}}
 & \scriptsize blue dog & \scriptsize black sandwich & \scriptsize pink giraffe & \scriptsize pizza in an oven & \scriptsize elephant under the sea & \scriptsize rainbow penguin\\
\rotatebox{90}{\scriptsize\quad\minit{}-B (init)} & \encdecimg{init}{005} & \encdecimg{init}{010} & \encdecimg{init}{012} & \encdecimg{init}{026} & \encdecimg{init}{032} & \encdecimg{init}{033}\\
\rotatebox{90}{\scriptsize\quad encoder, 6k} & \encdecimg{enc}{005} & \encdecimg{enc}{010} & \encdecimg{enc}{012} & \encdecimg{enc}{026} & \encdecimg{enc}{032} & \encdecimg{enc}{033}\\
\rotatebox{90}{\scriptsize\quad decoder, 6k} & \encdecimg{dec}{005} & \encdecimg{dec}{010} & \encdecimg{dec}{012} & \encdecimg{dec}{026} & \encdecimg{dec}{032} & \encdecimg{dec}{033}\\
\rotatebox{90}{\scriptsize\quad \sd{} teacher} & \encdecimg{sd35}{005} & \encdecimg{sd35}{010} & \encdecimg{sd35}{012} & \encdecimg{sd35}{026} & \encdecimg{sd35}{032} & \encdecimg{sd35}{033}\\
\end{tabular}
\caption{\textbf{Encoder vs decoder route at 6k steps.} From the same noise, both routes draw the same layout, but the decoder route covers backgrounds and subjects with a grainy, oil-paint-like texture, while the encoder route stays clean.}
\label{fig:encdec}
\end{figure*}

\subsection{Products of experts and composition}\label{supp:poe}

Summing DM terms targets a weighted geometric mean of the teachers (Eq.~\eqref{eq:multi_target}), a product of tempered experts~\cite{hinton2002training}. In a product of experts, the experts are trained jointly so that their product fits the data, and each may waste probability where the others do not. However, teachers trained separately to model the whole data distribution are not built to be multiplied. Where they barely overlap, a product has little mass to give and composition fails~\cite{du2023reduce}, and the geometric mean falls between the teachers (Fig.~\ref{fig:toydm}).

A product is benign when all of its factors but one are likelihood ratios. Classifier-free guidance is such a product of two experts, a density and an implicit classifier~\cite{du2023reduce}, and Composable Diffusion composes concepts as one density of a model times several of its implicit classifiers~\cite{liu2022compositional}. One prior with many judges has the same structure, with the implicit classifiers taken from different teachers in different spaces. Composing separately trained diffusion models at sampling time has had limited success~\cite{liu2022compositional}, and summing noised scores does not give the score of the noised product~\cite{du2023reduce}. Distillation does not sample with the summed scores: it instead fits the student's clean distribution to the summed objective, whose minimizer is characterized in Supp.~\ref{supp:proofs}.

\subsection{Why a pixel student}\label{supp:pixel}

\begin{table*}[t]
\centering\footnotesize\setlength{\tabcolsep}{4pt}
\caption{\textbf{What a latent student would gain and pay.} A VAE round trip barely changes our student's scores, even at 32\,dB. A latent student instead pays for its decoder at every sample, and for a decoder and an encoder whenever it reaches a teacher in another space.}
\label{tab:pixel}
\begin{tabular}{lcccrrrccc c}
\toprule
 & latent & PSNR$\uparrow$ & & \multicolumn{3}{c}{$\Delta$ after round trip} & decoder$\downarrow$ & share of our time$\downarrow$ & \multicolumn{2}{c}{reaching a teacher, s / GB$\downarrow$}\\
\cmidrule(lr){5-7}\cmidrule(lr){10-11}
student space & (down, ch) & (dB) & SSIM$\uparrow$ & HPSv3$\uparrow$ & IR$\uparrow$ & MUSIQ$\uparrow$ & (ms) & 1 / 2 / 4 steps & pixel & latent\\
\midrule
pixels (ours) & -- & -- & -- & -- & -- & -- & -- & -- & free & 2.2 / 33\\
\midrule
\multicolumn{11}{l}{\emph{latents of}}\\
Qwen-Image & 16$\times$, 64 & 40.0 & .970 & $+$0.03 & $-$.002 & $-$0.1 & 144 & $+$93 / $+$50 / $+$26\,\% & OOM & OOM\\
Flux & 8$\times$, 16 & 37.9 & .970 & $-$0.02 & $-$.004 & $-$0.1 & 108 & $+$69 / $+$37 / $+$20\,\% & 4.5 / 58 & 6.7 / 58\\
SD3.5 & 8$\times$, 16 & 36.4 & .955 & $-$0.05 & $-$.006 & $-$0.2 & 108 & $+$69 / $+$37 / $+$20\,\% & 4.5 / 58 & 6.7 / 58\\
SD2.1 & 8$\times$, 4 & 33.1 & .896 & $-$0.10 & $-$.001 & $-$0.4 & 108 & $+$69 / $+$38 / $+$20\,\% & 4.5 / 58 & 6.7 / 58\\
SDXL & 8$\times$, 4 & 33.1 & .901 & $-$0.11 & $-$.003 & $-$1.2 & 108 & $+$69 / $+$38 / $+$20\,\% & 4.5 / 58 & 6.7 / 58\\
SANA DC-AE & 32$\times$, 32 & 32.0 & .868 & $-$0.12 & $-$.001 & $-$0.5 & 65 & $+$42 / $+$23 / $+$12\,\% & OOM & OOM\\
SD1.5 & 8$\times$, 4 & 31.6 & .886 & $+$0.05 & $+$.006 & $-$0.3 & 108 & $+$69 / $+$38 / $+$20\,\% & 4.5 / 58 & 6.7 / 58\\
\bottomrule
\end{tabular}
\end{table*}

Our student generates pixels because every teacher is one fixed encoder away from pixels (Sec.~\ref{sec:recipe}). The obvious alternative is a latent student, in the space of one of the latent teachers. Table~\ref{tab:pixel} measures, with the VAEs of seven latent generators, what such a student would gain and what costs it would pay.

\paragraph{Does a latent space cost quality?} Barely. A round trip through any of the seven VAEs, from 31.6 to 40.0\,dB, changes our student's HPSv3 by at most 0.12, its IR by at most .006 and its MUSIQ by at most 1.2. The case for pixels rests on cost and generality.

\paragraph{What does the decoder cost at inference?} A latent student decodes every image it generates. One $1024^2$ decode takes 65 to 144\,ms, which would add 42\,\% to 93\,\% to our one-step time and 12\,\% to 26\,\% at four steps. Our student outputs pixels directly.

\paragraph{What does converting spaces cost in training?} Every teacher scores the student's sample in its own space, and its gradient comes back through the maps between the spaces. Our student reaches a pixel teacher at no cost, since its image is the teacher's input, and a latent teacher through that teacher's encoder alone (2.2\,s and 33\,GB for the backward pass at batch 4). A latent student back-propagates through its own decoder to reach a pixel teacher (4.5\,s, 58\,GB), and through its decoder and the teacher's encoder to reach a latent teacher in another space (6.7\,s, 58\,GB), 3.1 times our cost. The decoders of Qwen-Image and SANA's DC-AE do not fit in 80\,GB at all, posing an implementation limit.

\paragraph{How general is each choice?} From pixels, every teacher, pixel or latent, is at most one encoder away. A latent student needs its decoder for every pixel teacher, and its decoder and an encoder for every latent teacher in another space.

\subsection{Encoder or decoder}\label{supp:encdec}

We test an arbitrary design choice of the hand-off from teacher to student: how a latent teacher's push, computed in its latent space, becomes an update to the pixel-space student. The method (Sec.~\ref{sec:recipe}) uses the teacher's frozen encoder. However, the decoder is the obvious alternative, and the two are not equivalent mappings.

\paragraph{The two routes.} The student's $512^2$ image $x$ is encoded at its own resolution, $z=E(x)$. The teacher returns the normalized DMD difference $g=(\hat z_{\rm fake}-\hat z_{\rm real})/\lVert z-\hat z_{\rm real}\rVert_1$ at a noised copy of $z$. This $g$ points from the teacher's prediction towards the fake network's, opposite to the velocity gap $g$ of the main text, so the student descends it instead. Both routes use exactly this $g$: the same real and fake predictions on the same noisy latent. They differ only in the map that carries $g$ to the pixels.
\begin{itemize}
\item \emph{Encoder route} (our default): back-propagation through the frozen encoder, $J_E\T g$. It is the map under which the teacher sees the student's image, and it costs one backward pass through the encoder.
\item \emph{Decoder route}: move along $g$ in the latent space and then decode, \ie a finite difference of the decoder at the student's own clean latent, $d=\big(D(z+hg)-D(z)\big)/h$, with $h$ chosen so that $hg$ has RMS $0.02$ in the (unit-scaled) latent. The $512^2$ result is the pixel push. The decoder only ever sees clean latents (up to the small step). Both decodes run in fp32 with TF32 off, since TF32 rounding is comparable to a 2\,\% step.
\end{itemize}
The routes push differently: on the same noise, $d$ and $J_E\T g$ have cosine $.072$, nearly orthogonal.

\paragraph{Setup.} The encoder route is the cell of Table~\ref{tab:gridL} with \sd{} as the prior and no other teacher (\minit{}-B/16 student, 6k training steps). The decoder route uses the same code and arguments, with only the route changed. Both are evaluated as in Table~\ref{tab:gridL}.

\begin{table}[htbp]
\centering\small
\caption{\textbf{Encoder vs decoder route.} \minit{}-B/16 student at $512^2$ with \sd{} as the only prior, 6k steps; the encoder row is that cell of Table~\ref{tab:gridL}. DrawBench, 200 prompts $\times$ 4 seeds. Time per step (median) and peak memory on one H100.}
\label{tab:encdec}
\setlength{\tabcolsep}{3pt}
\begin{tabular}{lccccc}
\toprule
route & HPSv3$\uparrow$ & IR$\uparrow$ & MUSIQ$\uparrow$ & s / step$\downarrow$ & GB$\downarrow$\\
\midrule
encoder, $J_E\T g$ & \textbf{9.47} & \textbf{0.88} & \textbf{71.3} & \textbf{0.77} & 38.7\\
decoder, finite diff. & 6.00 & 0.60 & 61.3 & 1.39 & \textbf{34.3}\\
\bottomrule
\end{tabular}
\end{table}

\paragraph{Results.} The decoder route trains a markedly worse student: HPSv3 6.00 against 9.47, IR 0.60 against 0.88 and MUSIQ 61.3 against 71.3 (Table~\ref{tab:encdec}). From the same noise, both students draw the same layout, but the decoder route covers backgrounds and subjects with a grainy, oil-paint-like texture (Fig.~\ref{fig:encdec}). The encoder route moves the pixels along the gradient of what the teacher sees, $E(x)$; the decoder route moves them along a nearly orthogonal direction.

\paragraph{Choice.} The decoder route is also slower, 1.39 against 0.77\,s per step, since every step adds two fp32 decodes. Thus, we use the encoder route.

\subsection{The prior's resolution}\label{supp:negative}

A DM term can only shape what the prior sees in the student, and a prior above the student's resolution sees frequencies that the student does not have. We first trained a $512^2$ student with a $1024^2$ latent prior, reached through bicubic upsampling and the prior's encoder. The student never acquired the frequencies between its own Nyquist limit and the prior's: every head, pyramid and zoom variant we tried stayed about ten MUSIQ points below the prior.

\paragraph{The encoder sees these frequencies, but the push does not carry them.} Encoding the student's image with and without them changes the latent, so they are not lost in the encoder. They are missing from the gradient. Fine detail is visible only at low noise, and there the prior's guided velocity and the fake network's agree on these frequencies (their gap is $\approx0$ for $t\ge.4$). At higher noise levels, the noise drowns them out. With no gap, the DM term exerts no restoring force on them (Supp.~\ref{supp:spaces}). The same spectral imbalance appears outside distillation: natural images carry little power at high frequencies, so a velocity-matching loss sends them little gradient, and pixel-space flow models learn them last~\cite{degeorge2026balancing}.

\paragraph{Consequence.} The prior should work at the student's resolution. Our $1024^2$ student therefore takes a pixel model at its own resolution, \iris{}, as its prior.

\FloatBarrier

\section{Additional visualization}\label{supp:qual}

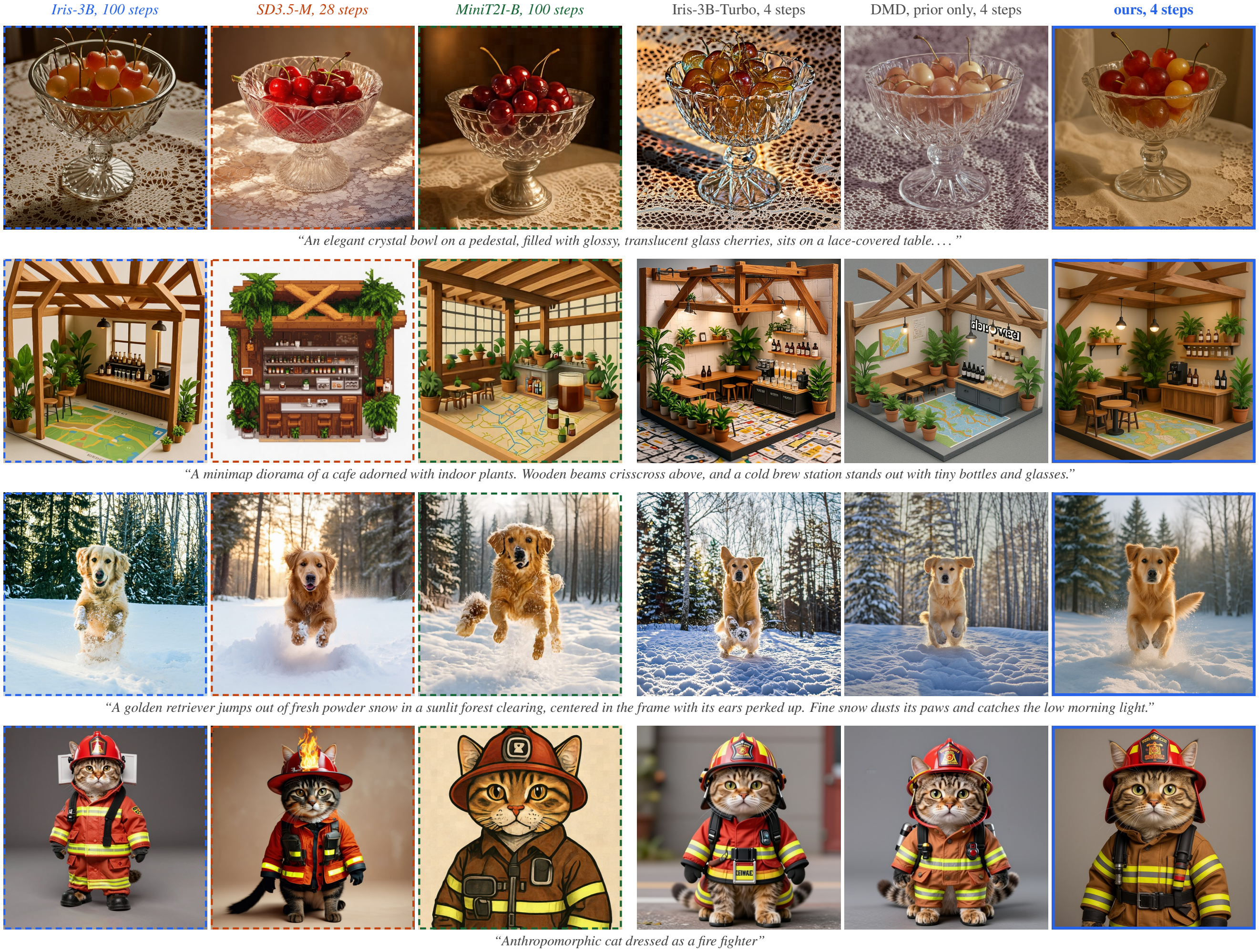
\begin{figure*}[t]
\centering
\resizebox{\linewidth}{!}{\input{fig/fig_compare_supp}}
\caption{\textbf{More of Fig.~\ref{fig:qual}.} One prompt and seed per row: the three teachers on their own (dashed), \iris{}-Turbo, the student distilled from the prior alone (plain DMD) and our student (1\,:\,1.5\,:\,1.5).}
\label{fig:qual_supp}
\end{figure*}

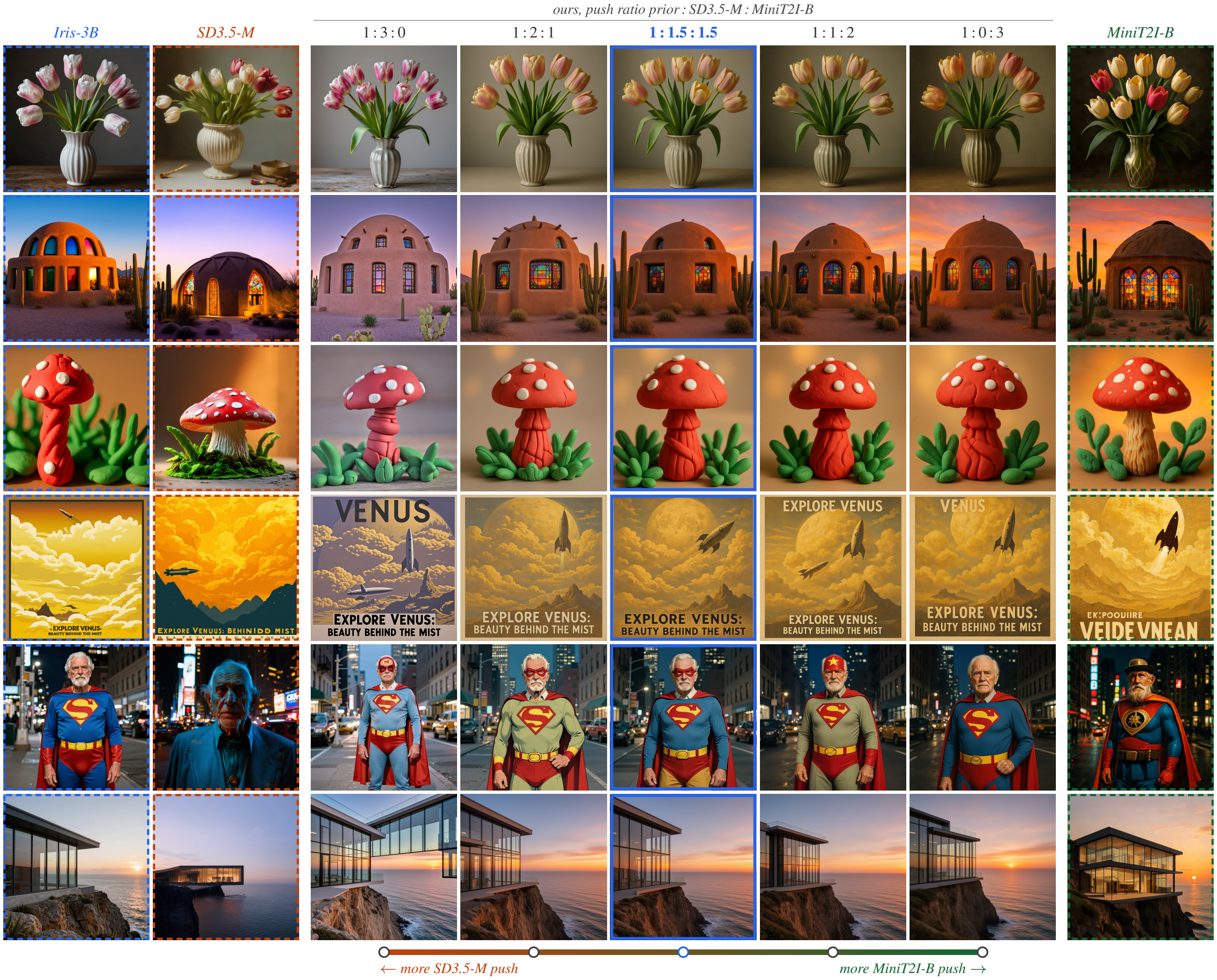
\begin{figure*}[t]
\centering
\def\ratiorows{0/m032s1, 1/m098s0, 2/m067s0, 3/m090s3, 4/m109s0, 5/m054s3}\def\ratiorowsn{6}
\resizebox{\linewidth}{!}{\input{fig/fig_ratio}}
\caption{\textbf{More of Fig.~\ref{fig:ratio}.} One prompt and seed per row: the teachers on their own (dashed) and the student at five push ratios, from all of the judges' push on \sd{} (1\,:\,3\,:\,0) to all of it on \minit{}-B (1\,:\,0\,:\,3).}
\label{fig:ratio_supp}
\end{figure*}

Fig.~\ref{fig:qual_supp} continues the comparison of Fig.~\ref{fig:qual}, and Fig.~\ref{fig:ratio_supp} the push ratios of Fig.~\ref{fig:ratio}. Fig.~\ref{fig:gallery_supp} adds 126 more prompts.

\paragraph{Against the teachers and baselines.} In Fig.~\ref{fig:qual_supp}, plain DMD keeps the composition of its prior but greys it out, most visibly in the cherries and the caf\'e. \iris{}-Turbo keeps the color but adds busy texture, such as the lace under the bowl. With the judges, our student keeps the prior's composition and renders it with the color and clean texture of the 100-step teachers.

\paragraph{Along the push ratio.} In Fig.~\ref{fig:ratio_supp}, moving the judges' push from \sd{} (1\,:\,3\,:\,0) to \minit{}-B (1\,:\,0\,:\,3) warms the palette and deepens the contrast, moving towards \minit{}-B's own look. Additionally, each row keeps its composition constant, but colors and details change: the tulips turn from pink to orange, and the glass house darkens. The poster's text stays legible at every ratio.

\newlength{\galw}
\begin{figure*}[p]
\centering\setlength{\galw}{\dimexpr(\linewidth-6pt)/6\relax}%
\includegraphics[width=\galw]{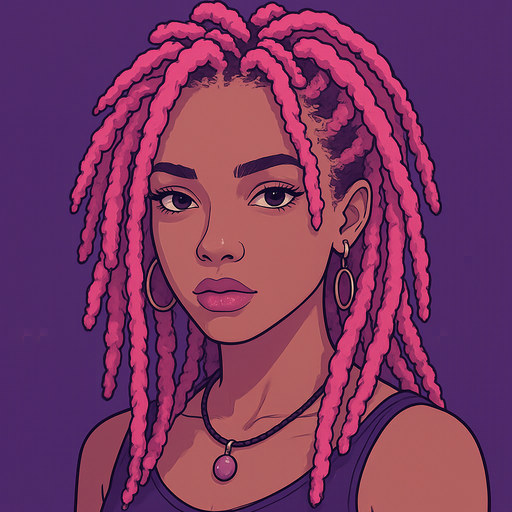}\hspace{1.2pt}\includegraphics[width=\galw]{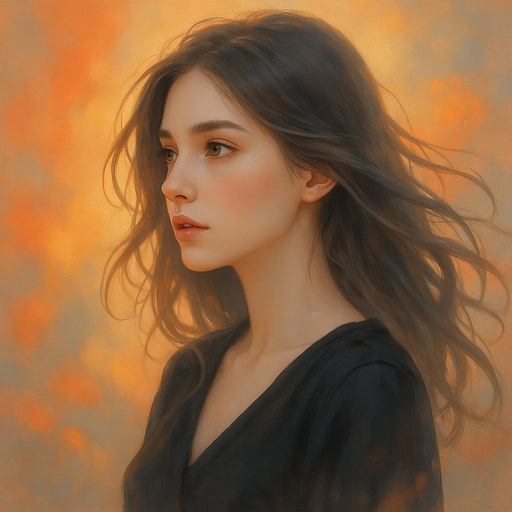}\hspace{1.2pt}\includegraphics[width=\galw]{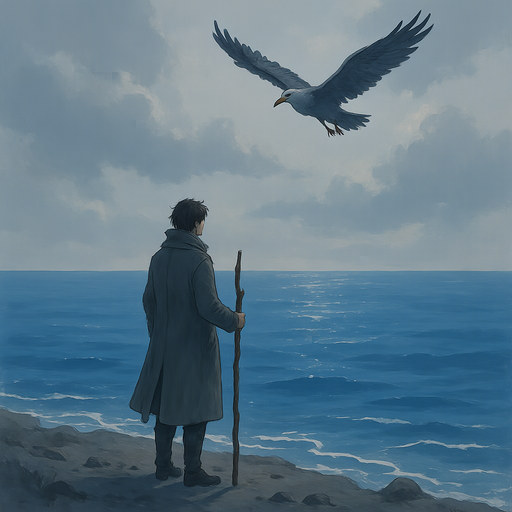}\hspace{1.2pt}\includegraphics[width=\galw]{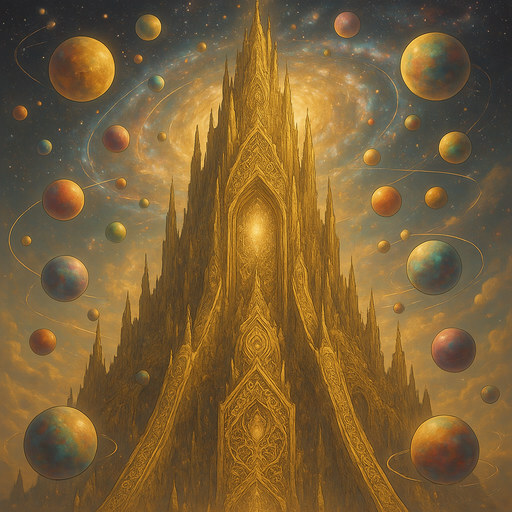}\hspace{1.2pt}\includegraphics[width=\galw]{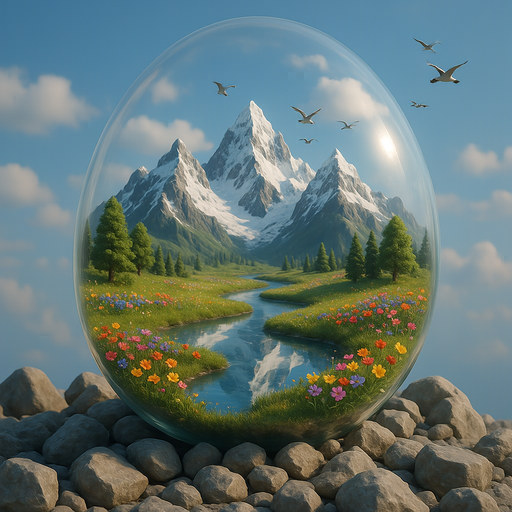}\hspace{1.2pt}\includegraphics[width=\galw]{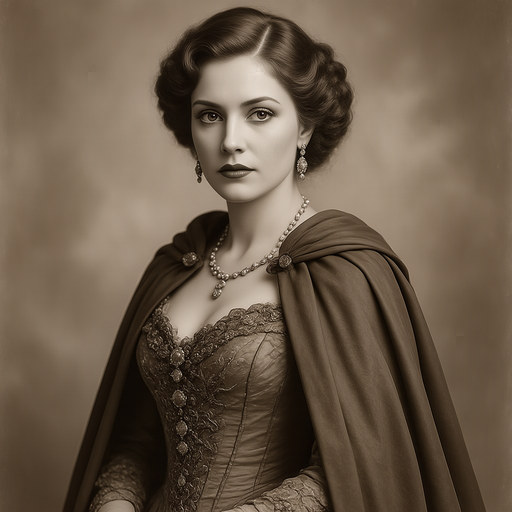}\\[1.2pt]
\includegraphics[width=\galw]{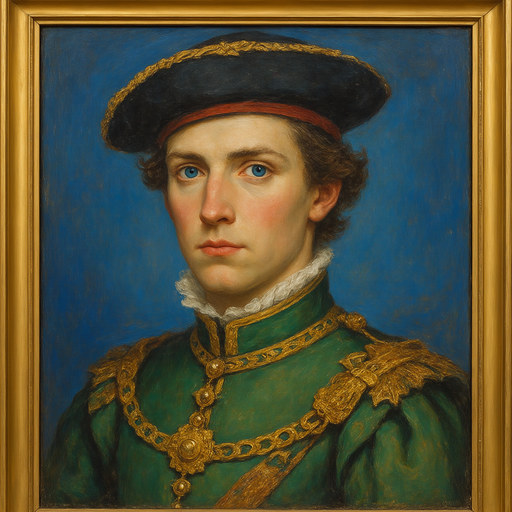}\hspace{1.2pt}\includegraphics[width=\galw]{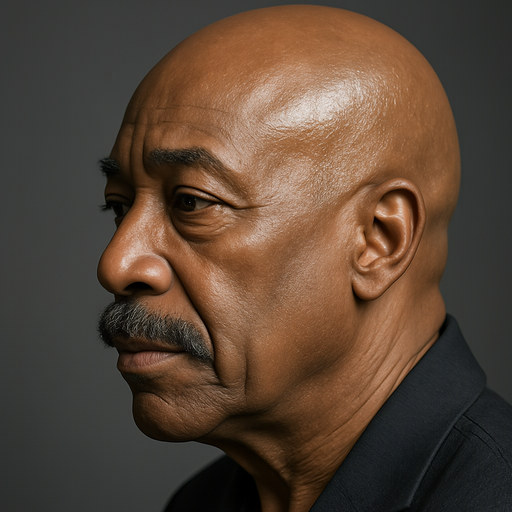}\hspace{1.2pt}\includegraphics[width=\galw]{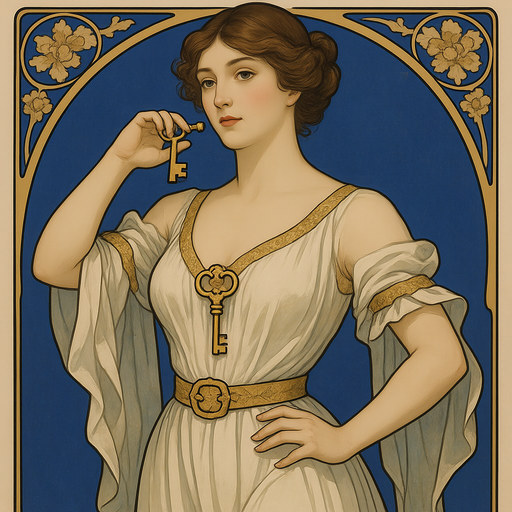}\hspace{1.2pt}\includegraphics[width=\galw]{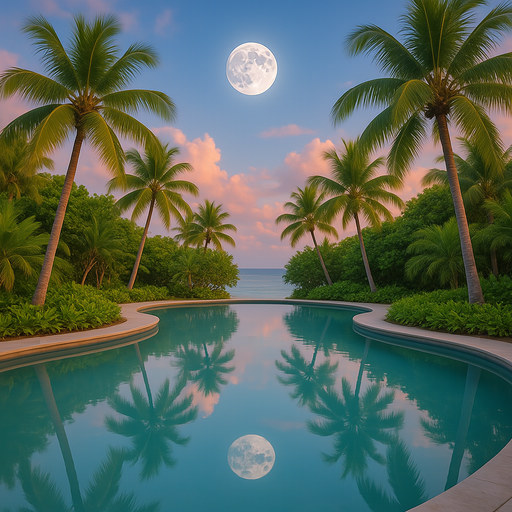}\hspace{1.2pt}\includegraphics[width=\galw]{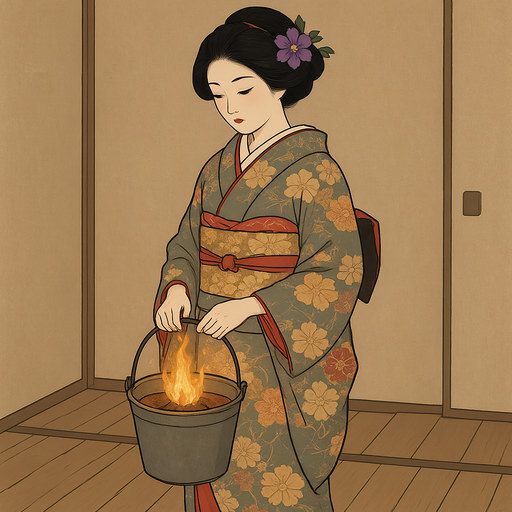}\hspace{1.2pt}\includegraphics[width=\galw]{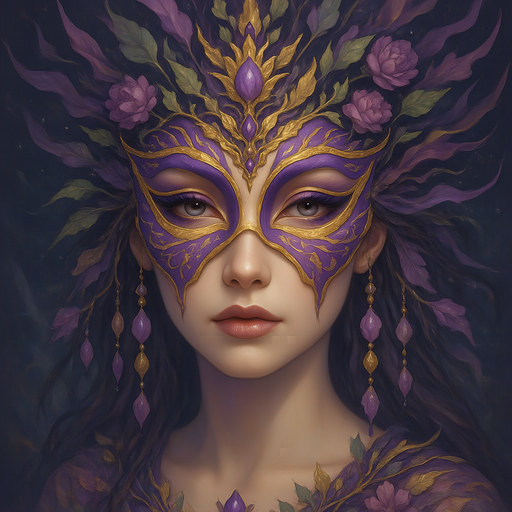}\\[1.2pt]
\includegraphics[width=\galw]{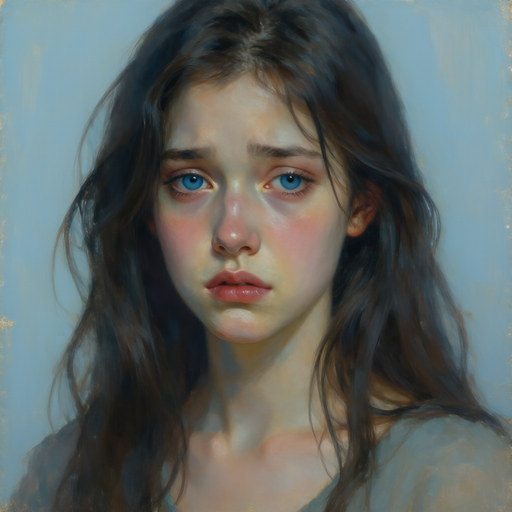}\hspace{1.2pt}\includegraphics[width=\galw]{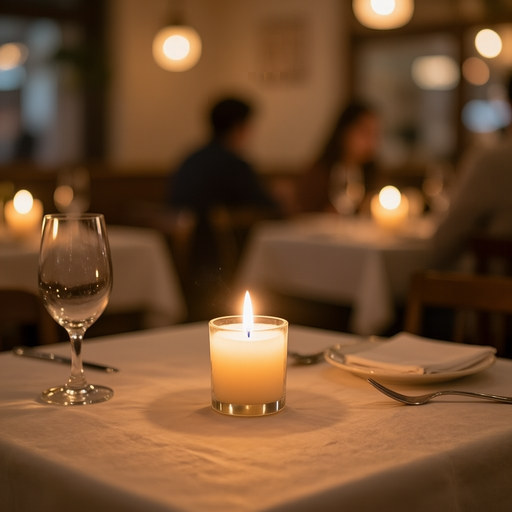}\hspace{1.2pt}\includegraphics[width=\galw]{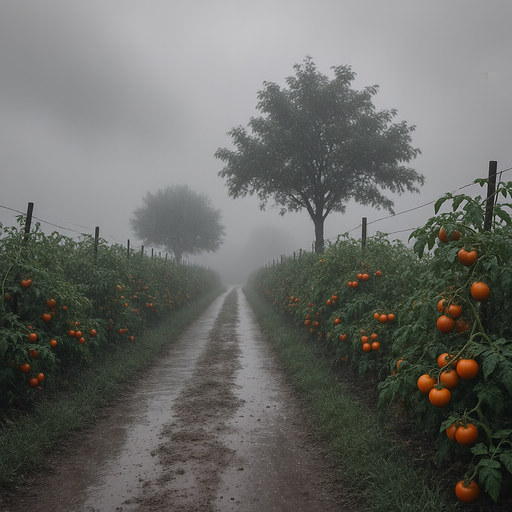}\hspace{1.2pt}\includegraphics[width=\galw]{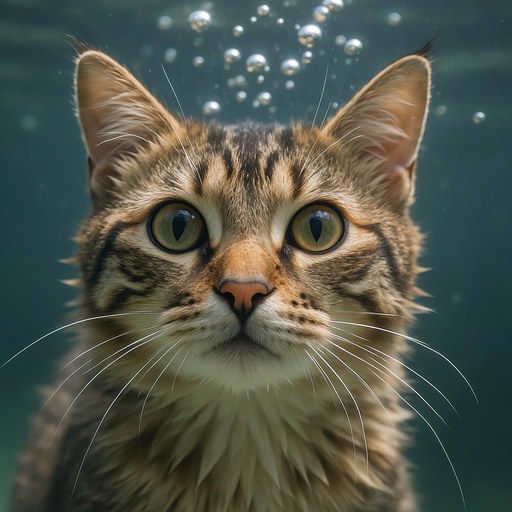}\hspace{1.2pt}\includegraphics[width=\galw]{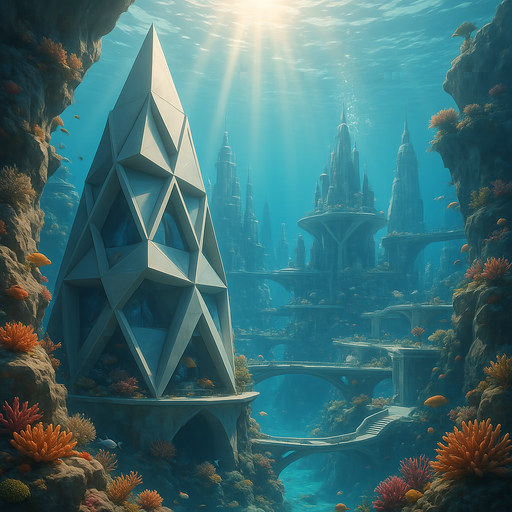}\hspace{1.2pt}\includegraphics[width=\galw]{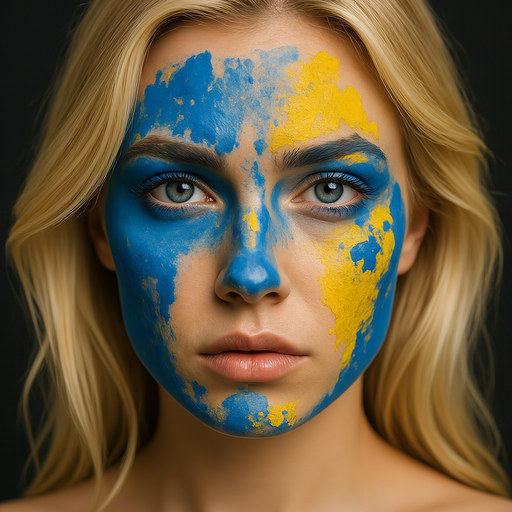}\\[1.2pt]
\includegraphics[width=\galw]{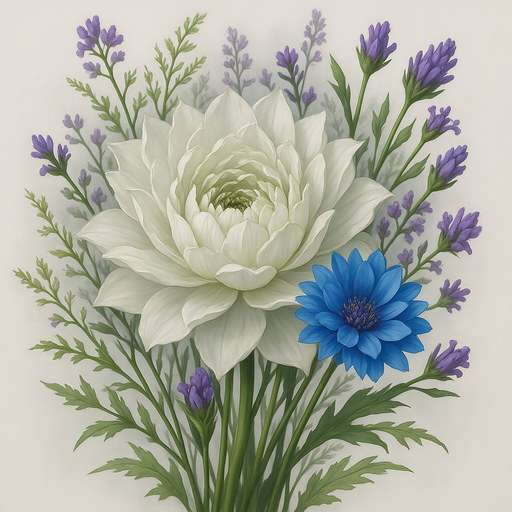}\hspace{1.2pt}\includegraphics[width=\galw]{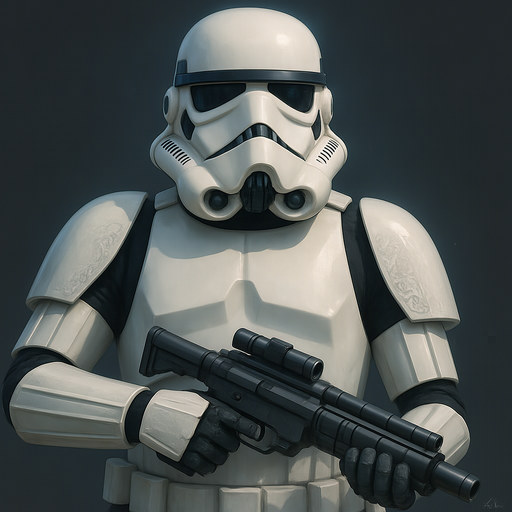}\hspace{1.2pt}\includegraphics[width=\galw]{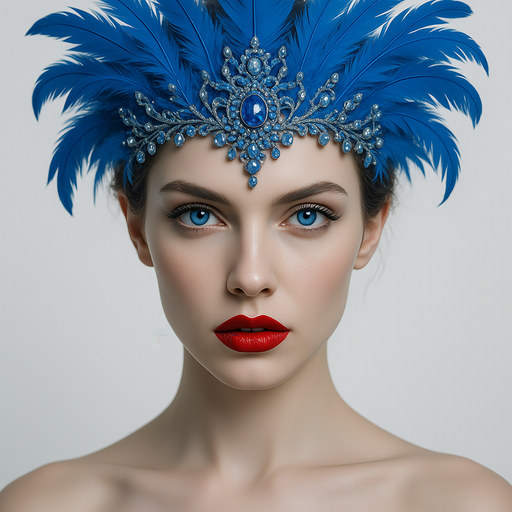}\hspace{1.2pt}\includegraphics[width=\galw]{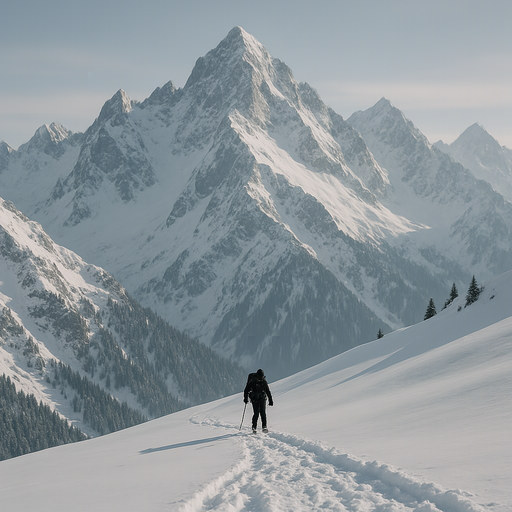}\hspace{1.2pt}\includegraphics[width=\galw]{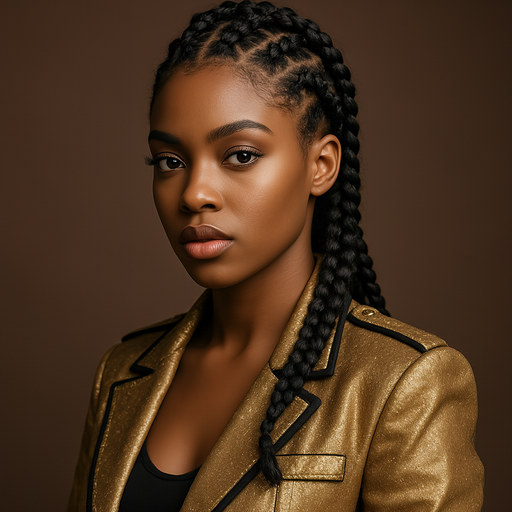}\hspace{1.2pt}\includegraphics[width=\galw]{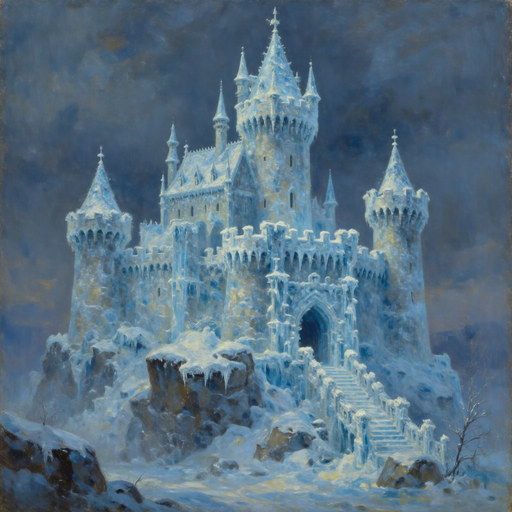}\\[1.2pt]
\includegraphics[width=\galw]{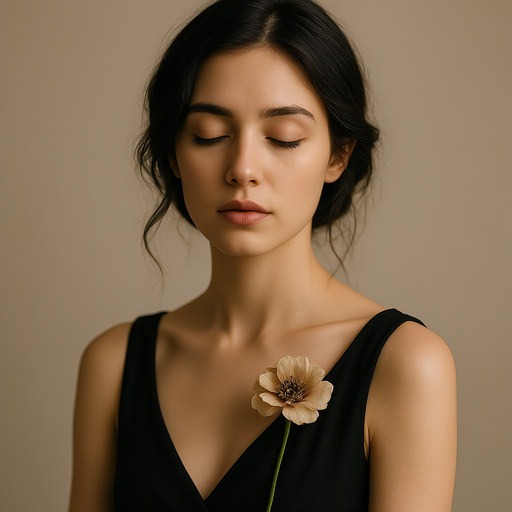}\hspace{1.2pt}\includegraphics[width=\galw]{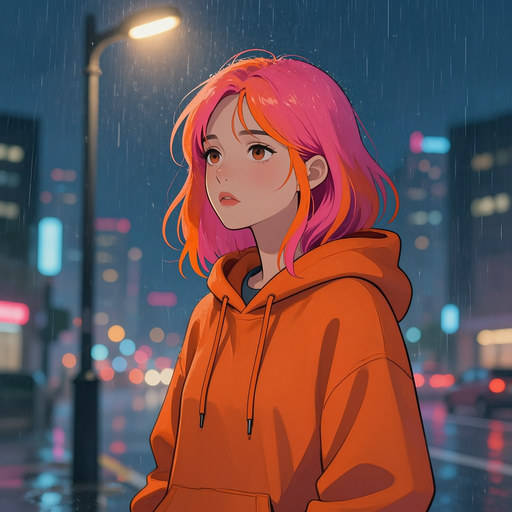}\hspace{1.2pt}\includegraphics[width=\galw]{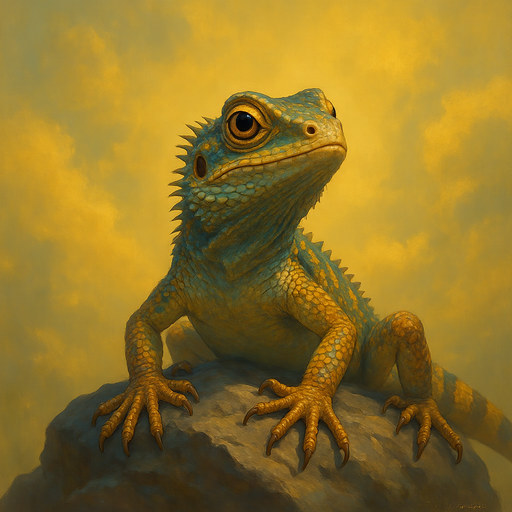}\hspace{1.2pt}\includegraphics[width=\galw]{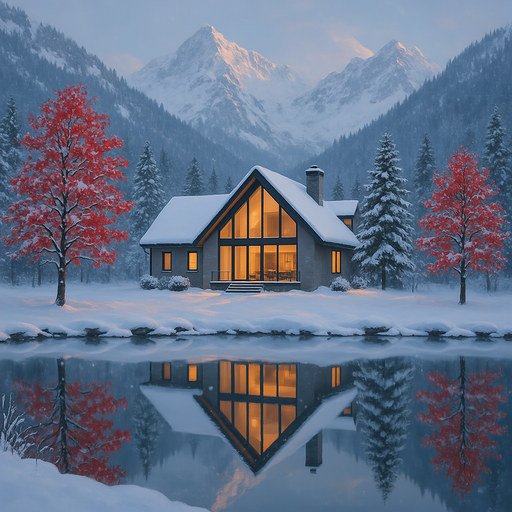}\hspace{1.2pt}\includegraphics[width=\galw]{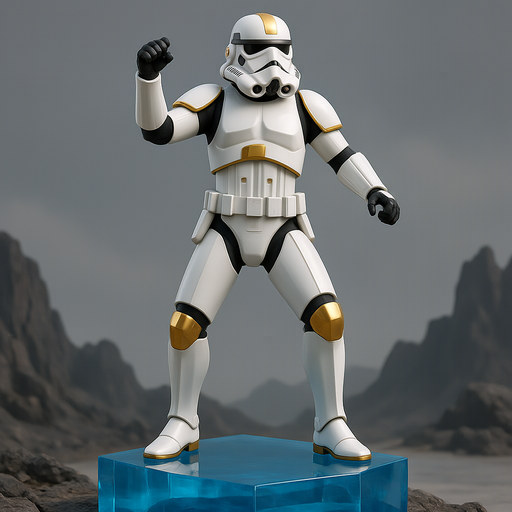}\hspace{1.2pt}\includegraphics[width=\galw]{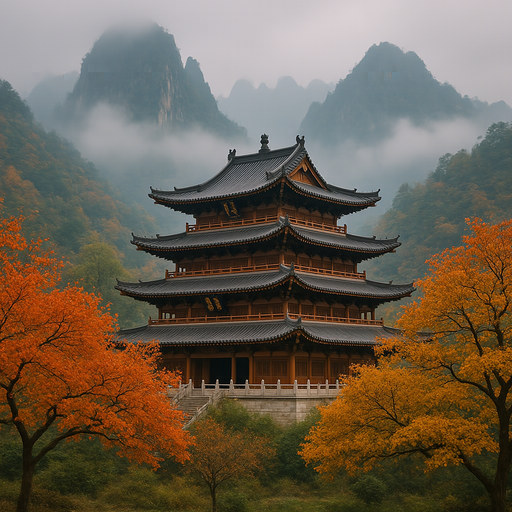}\\[1.2pt]
\includegraphics[width=\galw]{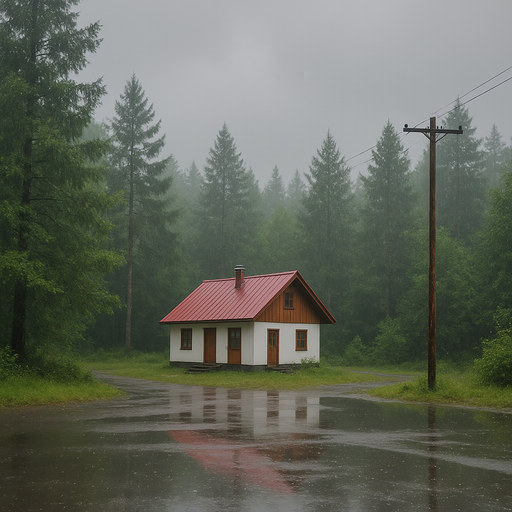}\hspace{1.2pt}\includegraphics[width=\galw]{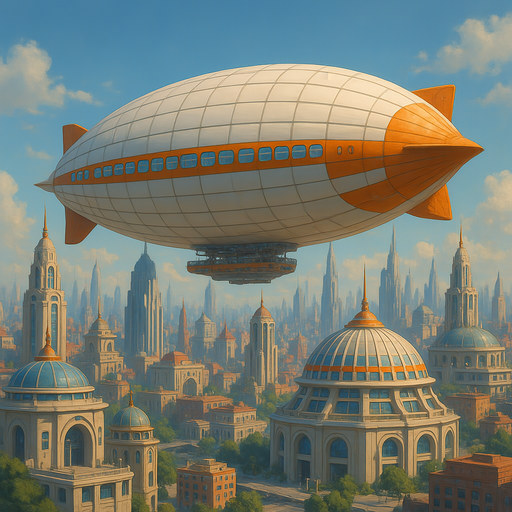}\hspace{1.2pt}\includegraphics[width=\galw]{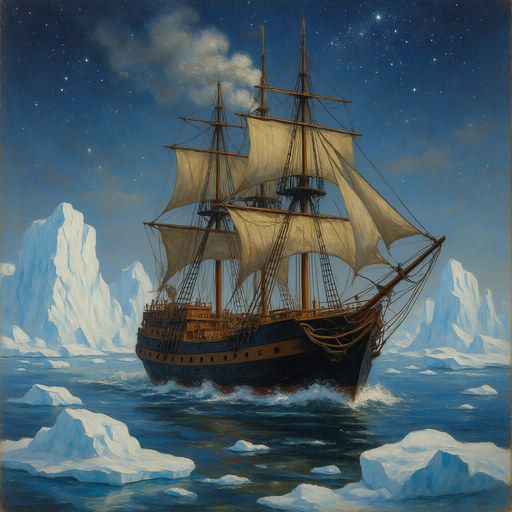}\hspace{1.2pt}\includegraphics[width=\galw]{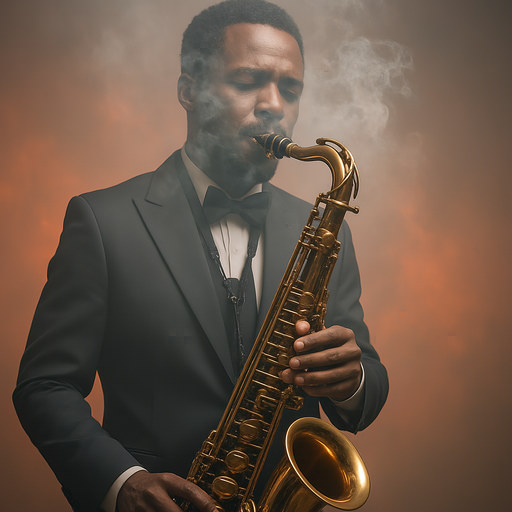}\hspace{1.2pt}\includegraphics[width=\galw]{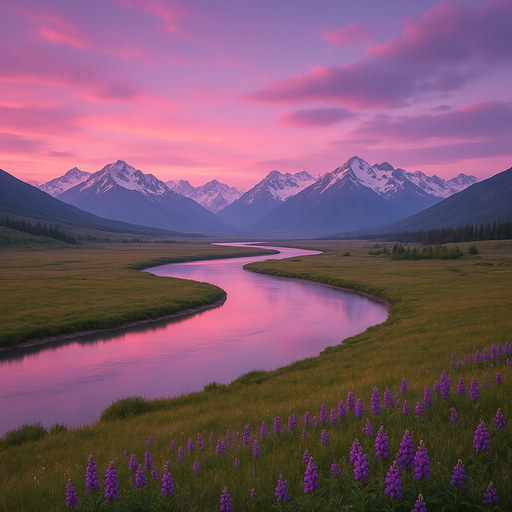}\hspace{1.2pt}\includegraphics[width=\galw]{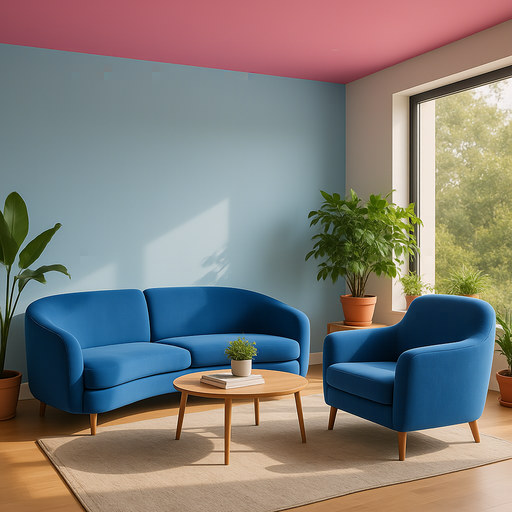}\\[1.2pt]
\includegraphics[width=\galw]{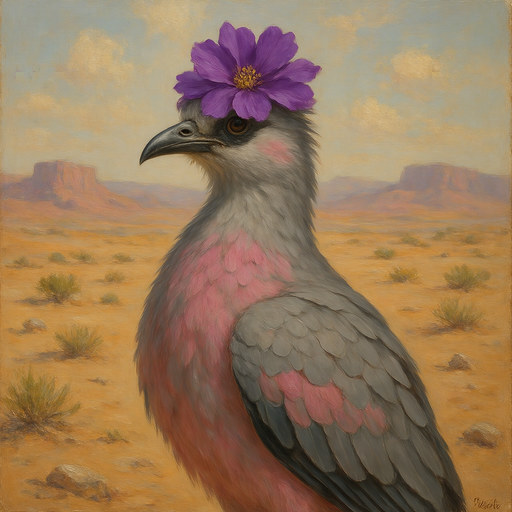}\hspace{1.2pt}\includegraphics[width=\galw]{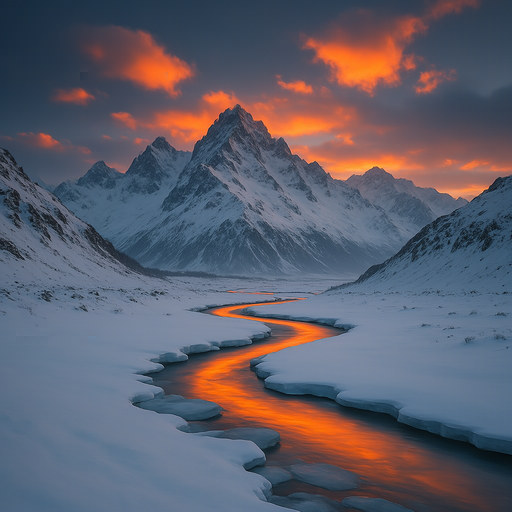}\hspace{1.2pt}\includegraphics[width=\galw]{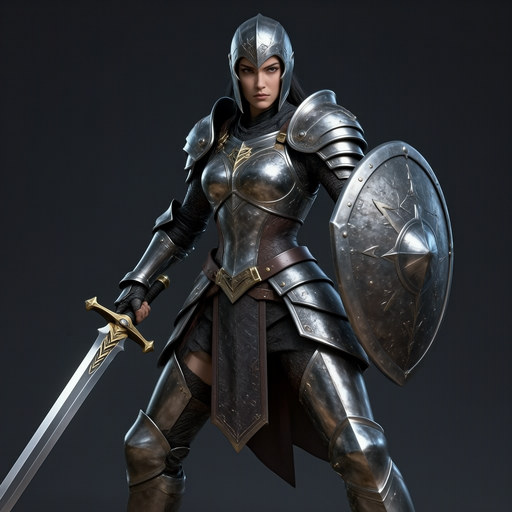}\hspace{1.2pt}\includegraphics[width=\galw]{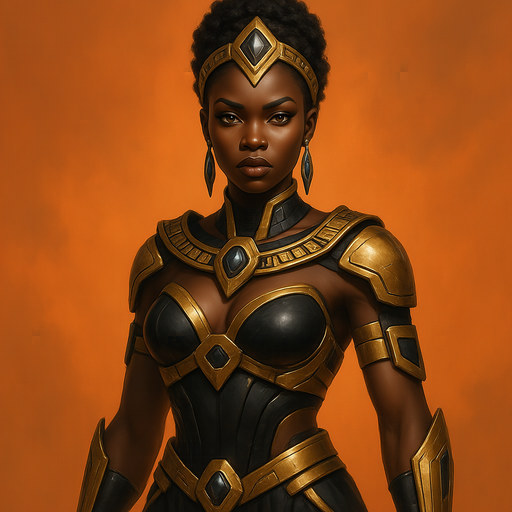}\hspace{1.2pt}\includegraphics[width=\galw]{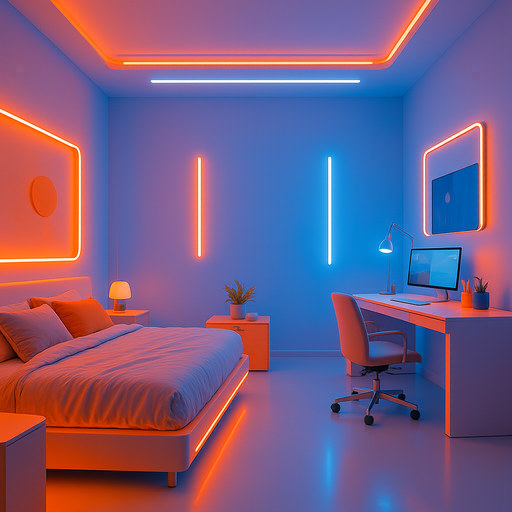}\hspace{1.2pt}\includegraphics[width=\galw]{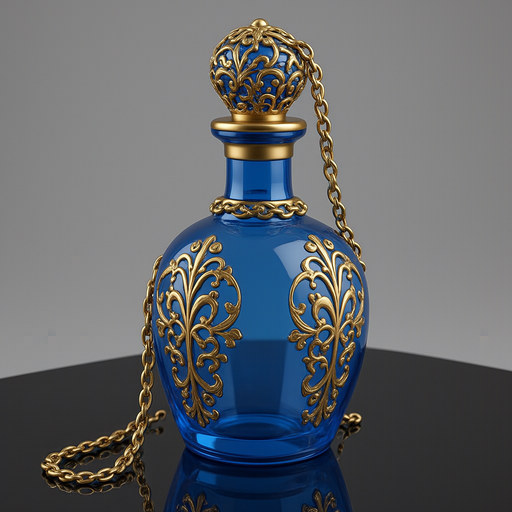}
\caption{\textbf{Ours on more prompts.} Our student (four steps, $1024^2$, one seed per prompt) on 126 prompts not shown elsewhere.}\label{fig:gallery_supp}
\end{figure*}

\begin{figure*}[p]
\ContinuedFloat
\centering\setlength{\galw}{\dimexpr(\linewidth-6pt)/6\relax}%
\includegraphics[width=\galw]{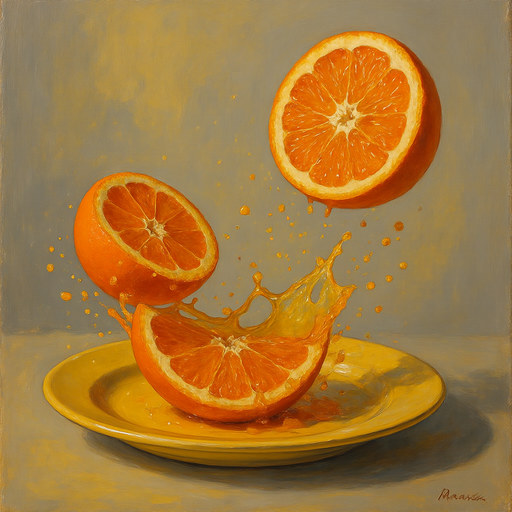}\hspace{1.2pt}\includegraphics[width=\galw]{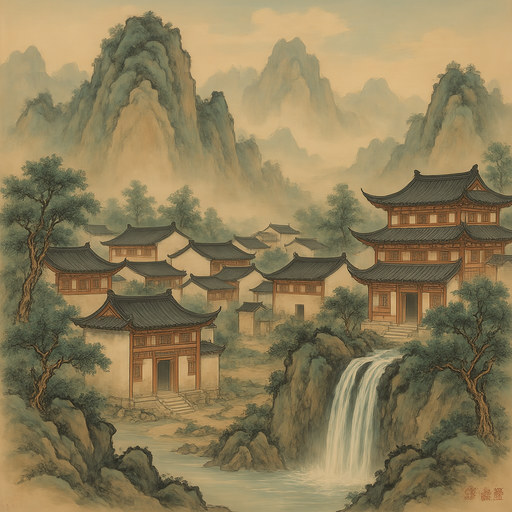}\hspace{1.2pt}\includegraphics[width=\galw]{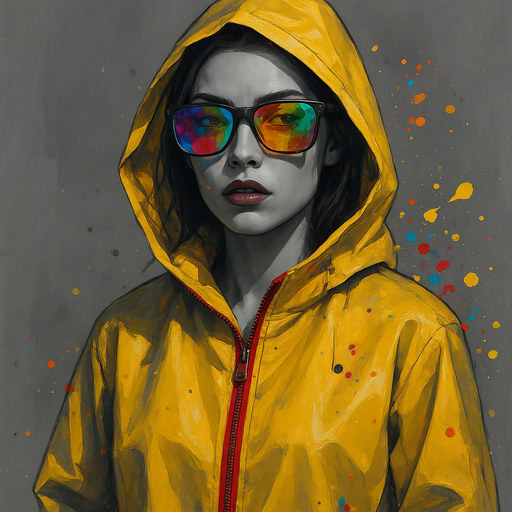}\hspace{1.2pt}\includegraphics[width=\galw]{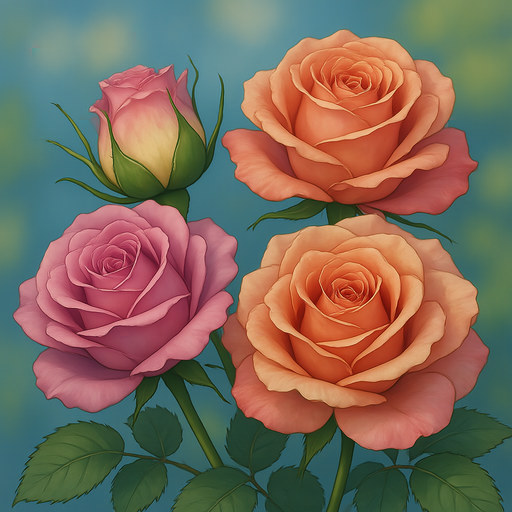}\hspace{1.2pt}\includegraphics[width=\galw]{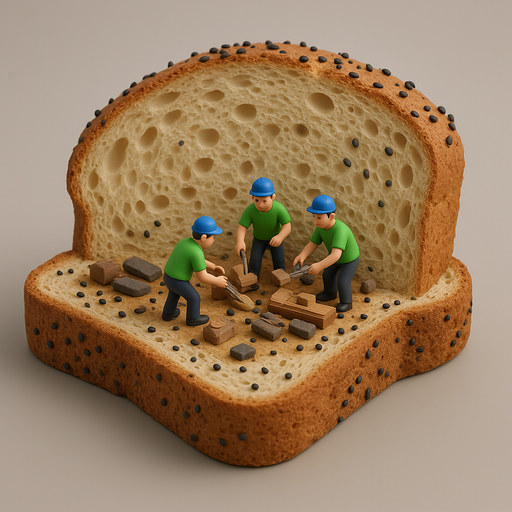}\hspace{1.2pt}\includegraphics[width=\galw]{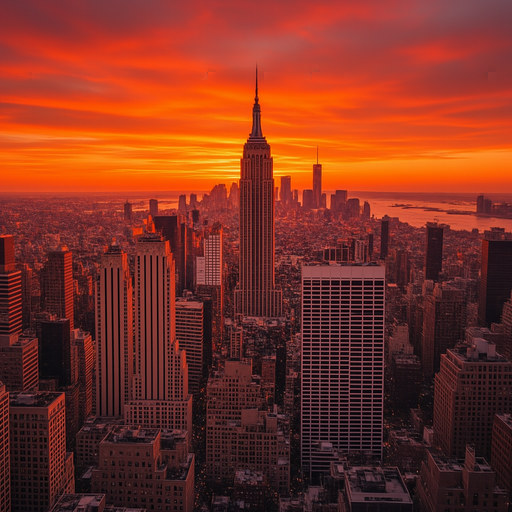}\\[1.2pt]
\includegraphics[width=\galw]{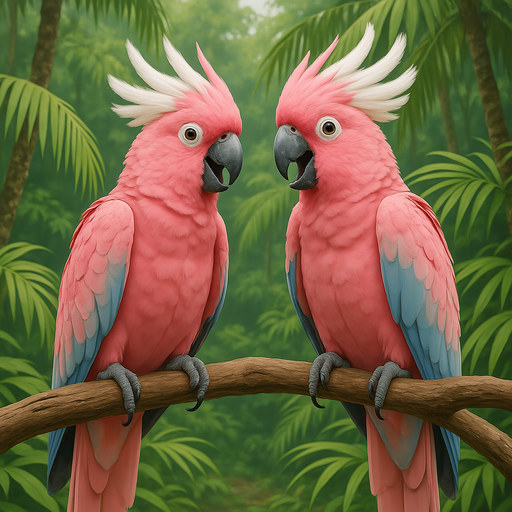}\hspace{1.2pt}\includegraphics[width=\galw]{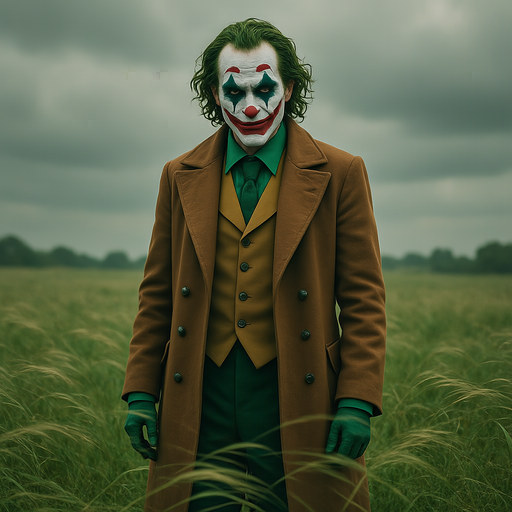}\hspace{1.2pt}\includegraphics[width=\galw]{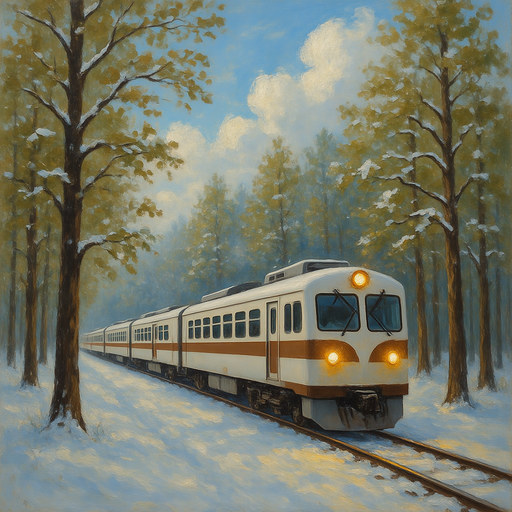}\hspace{1.2pt}\includegraphics[width=\galw]{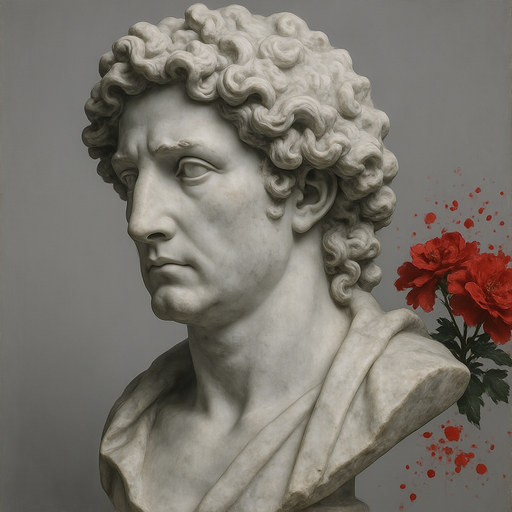}\hspace{1.2pt}\includegraphics[width=\galw]{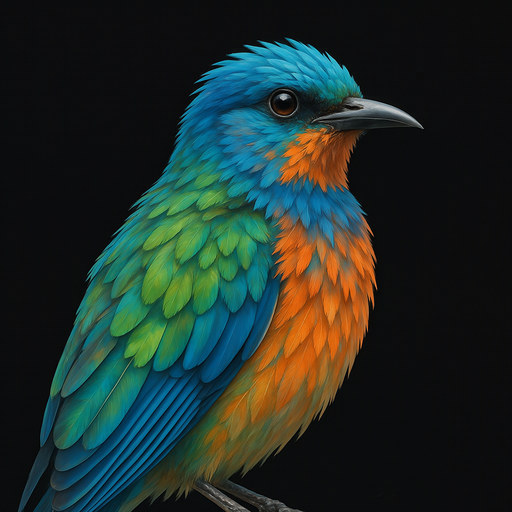}\hspace{1.2pt}\includegraphics[width=\galw]{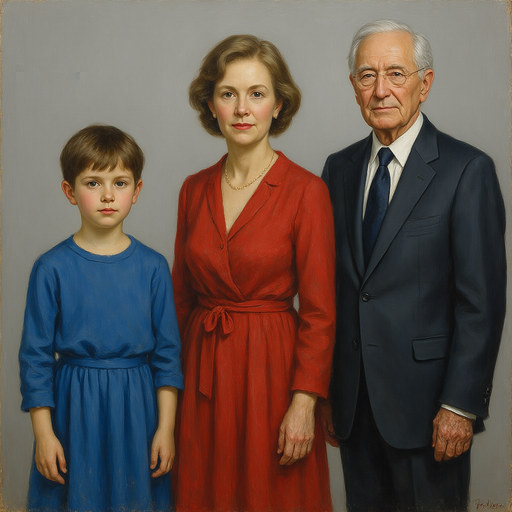}\\[1.2pt]
\includegraphics[width=\galw]{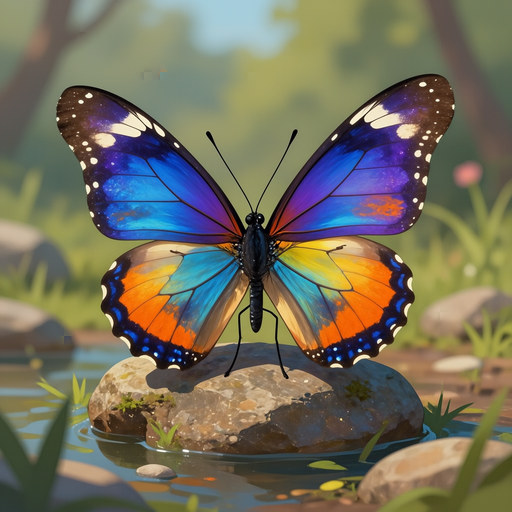}\hspace{1.2pt}\includegraphics[width=\galw]{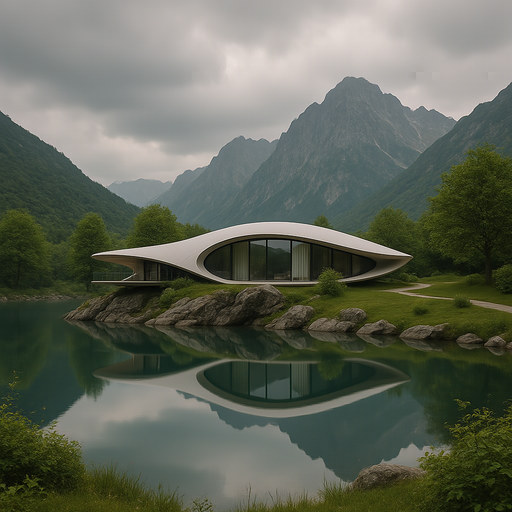}\hspace{1.2pt}\includegraphics[width=\galw]{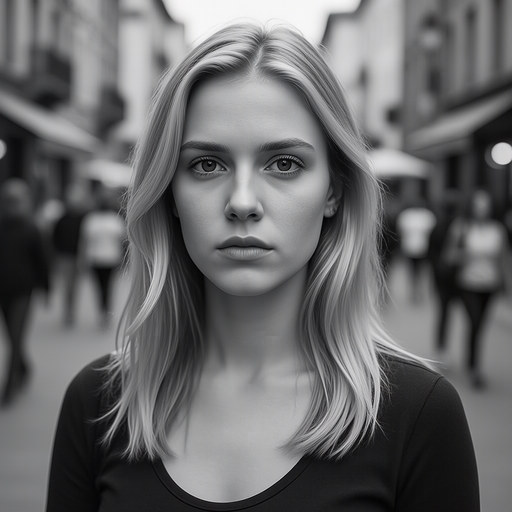}\hspace{1.2pt}\includegraphics[width=\galw]{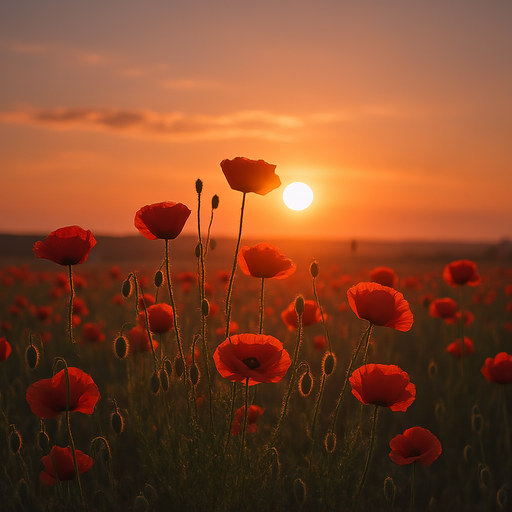}\hspace{1.2pt}\includegraphics[width=\galw]{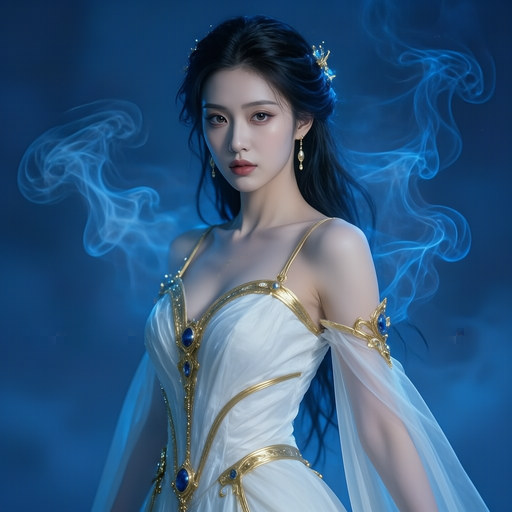}\hspace{1.2pt}\includegraphics[width=\galw]{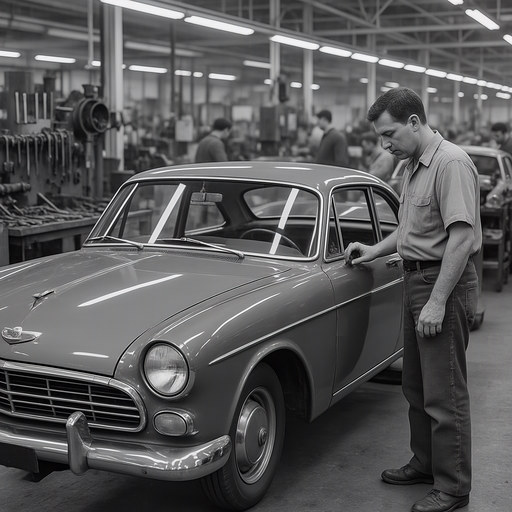}\\[1.2pt]
\includegraphics[width=\galw]{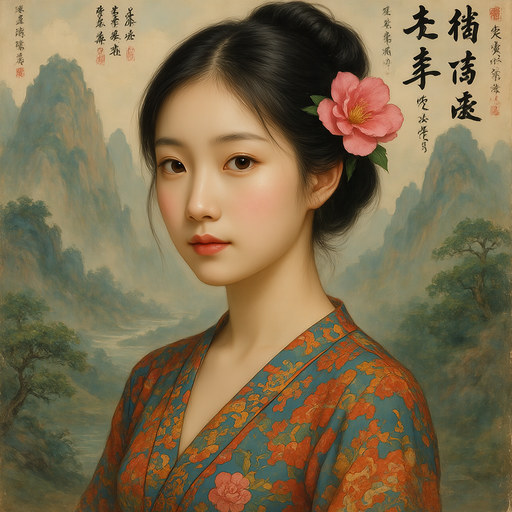}\hspace{1.2pt}\includegraphics[width=\galw]{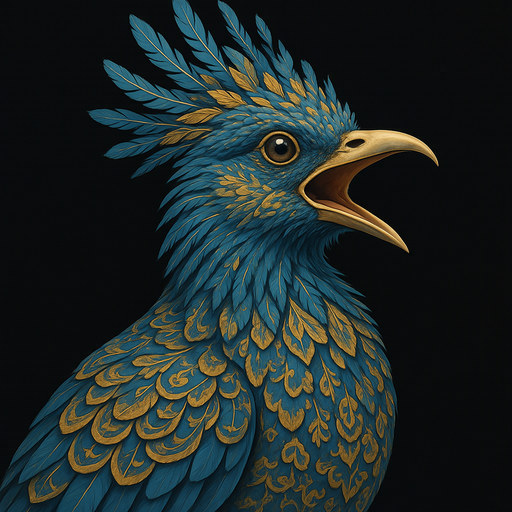}\hspace{1.2pt}\includegraphics[width=\galw]{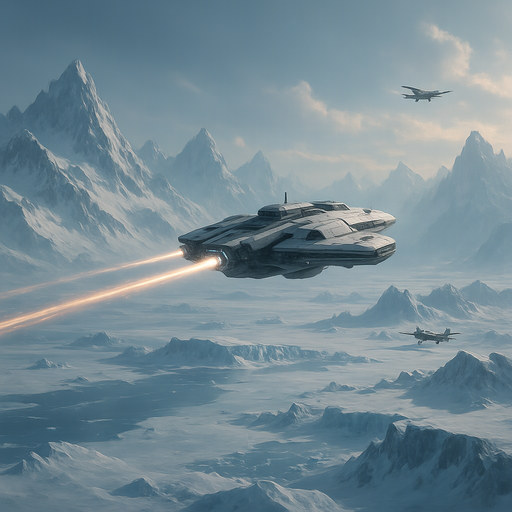}\hspace{1.2pt}\includegraphics[width=\galw]{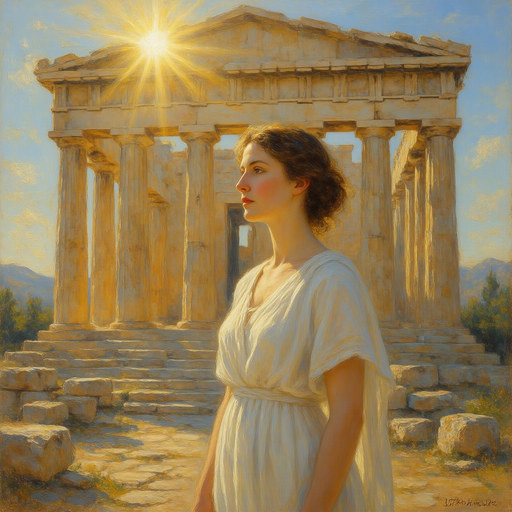}\hspace{1.2pt}\includegraphics[width=\galw]{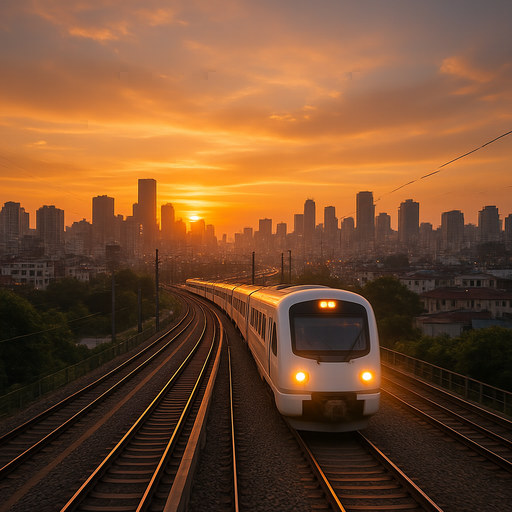}\hspace{1.2pt}\includegraphics[width=\galw]{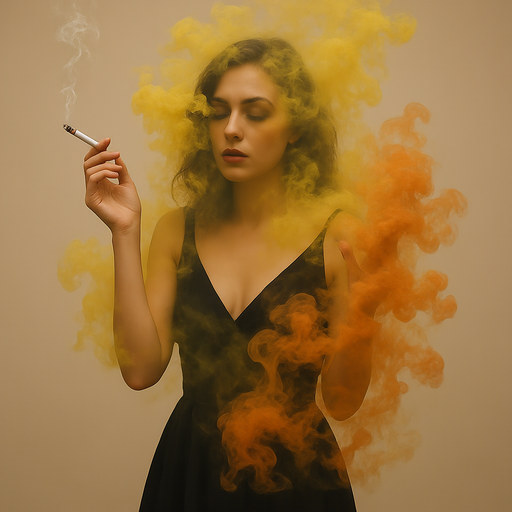}\\[1.2pt]
\includegraphics[width=\galw]{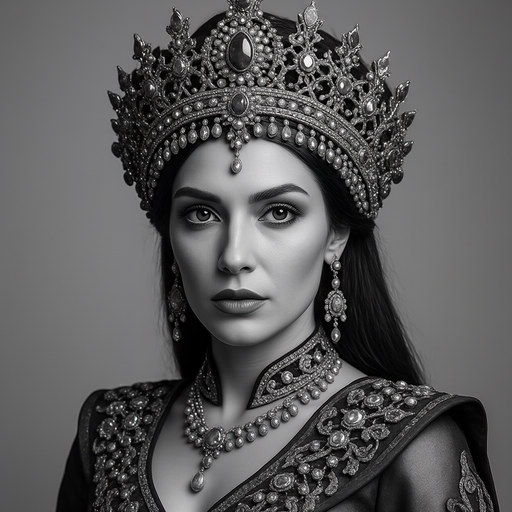}\hspace{1.2pt}\includegraphics[width=\galw]{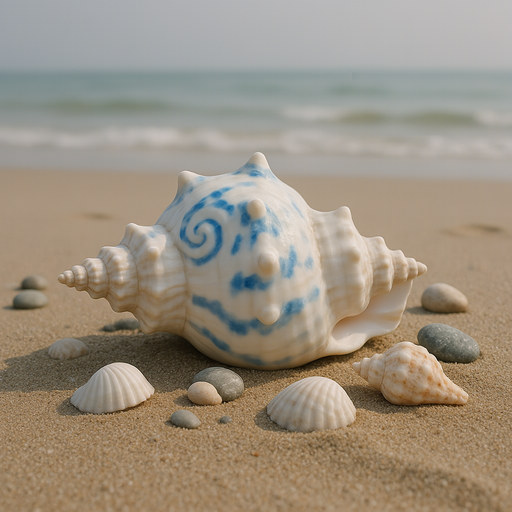}\hspace{1.2pt}\includegraphics[width=\galw]{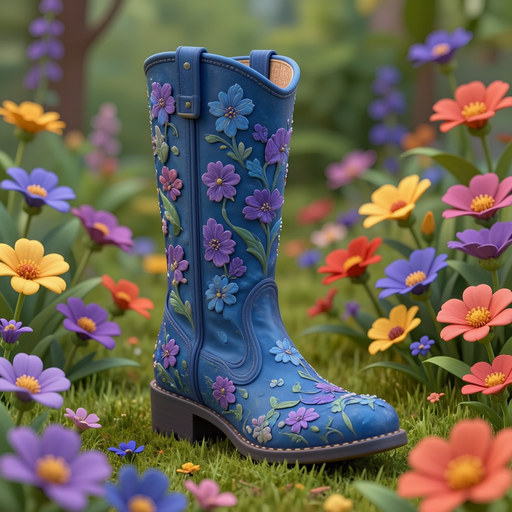}\hspace{1.2pt}\includegraphics[width=\galw]{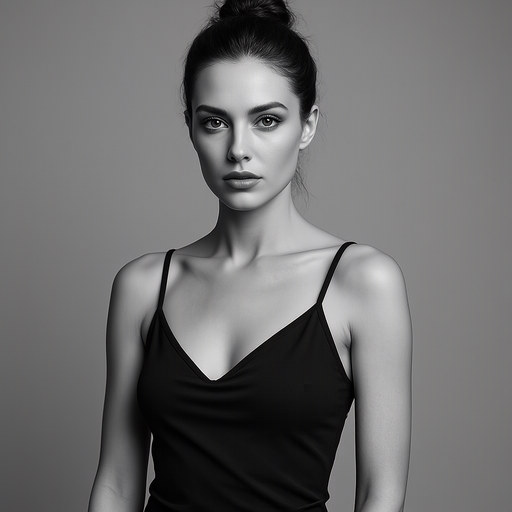}\hspace{1.2pt}\includegraphics[width=\galw]{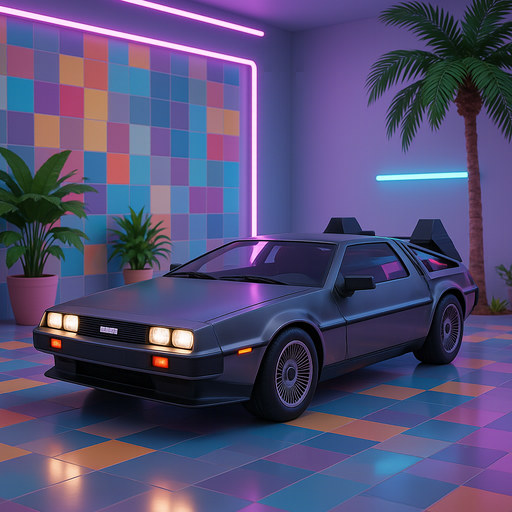}\hspace{1.2pt}\includegraphics[width=\galw]{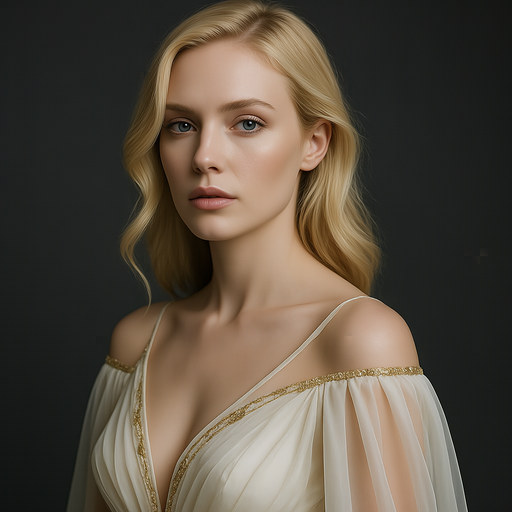}\\[1.2pt]
\includegraphics[width=\galw]{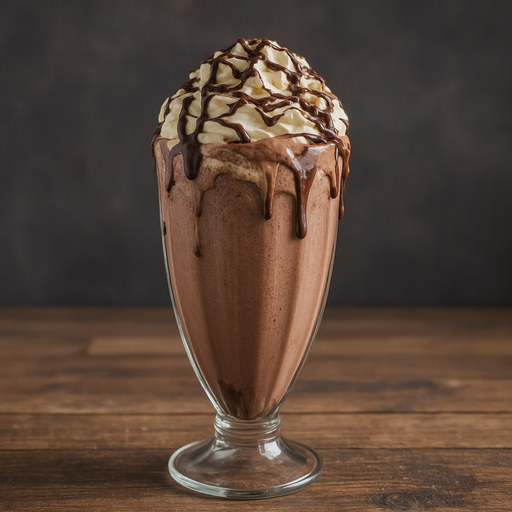}\hspace{1.2pt}\includegraphics[width=\galw]{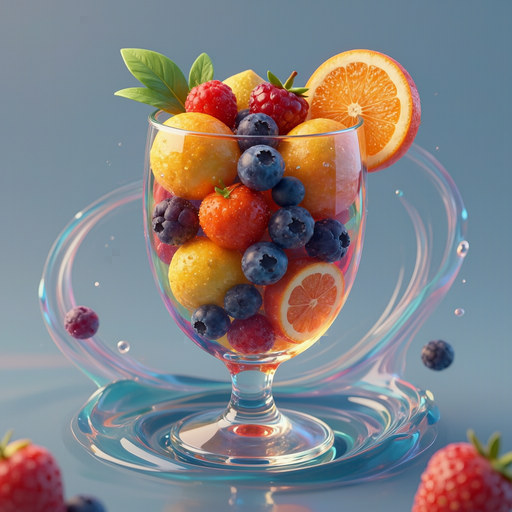}\hspace{1.2pt}\includegraphics[width=\galw]{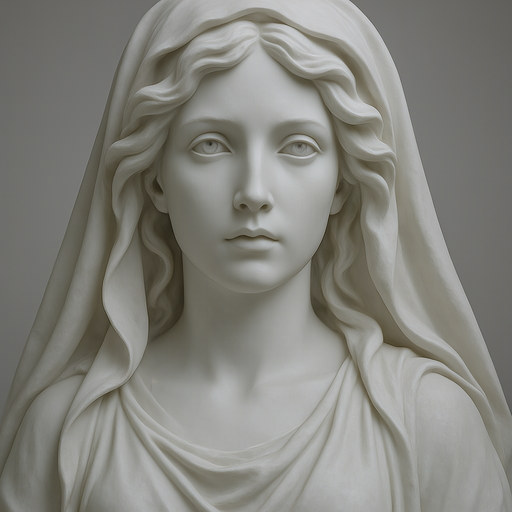}\hspace{1.2pt}\includegraphics[width=\galw]{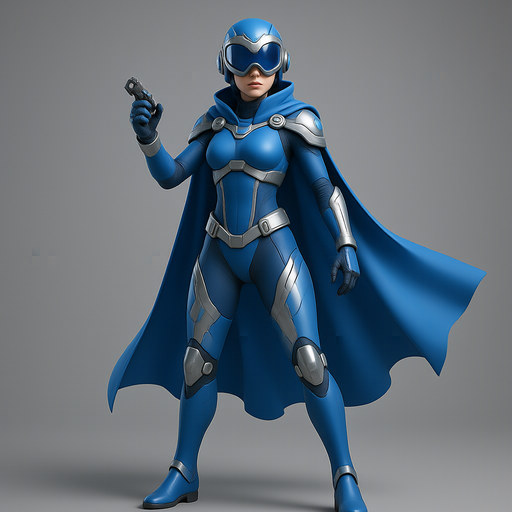}\hspace{1.2pt}\includegraphics[width=\galw]{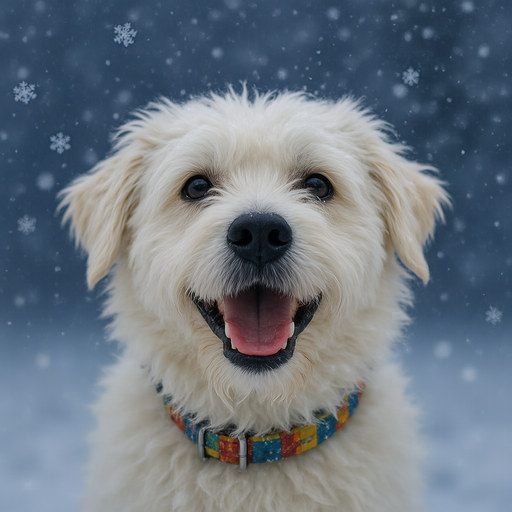}\hspace{1.2pt}\includegraphics[width=\galw]{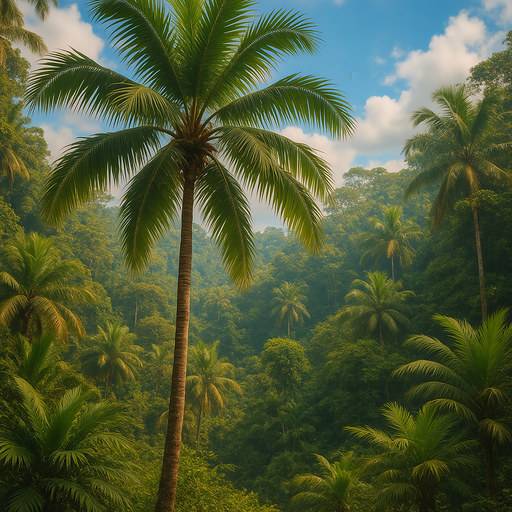}\\[1.2pt]
\includegraphics[width=\galw]{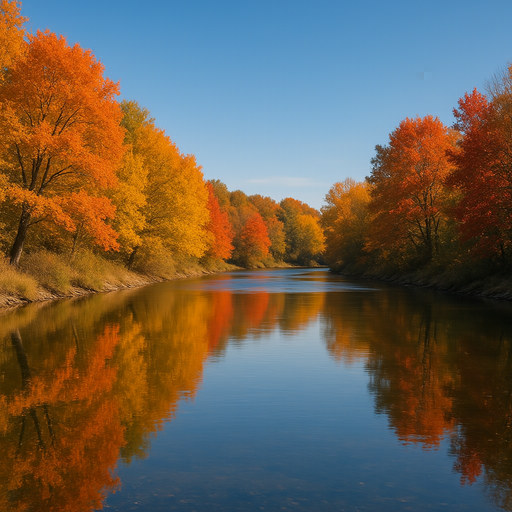}\hspace{1.2pt}\includegraphics[width=\galw]{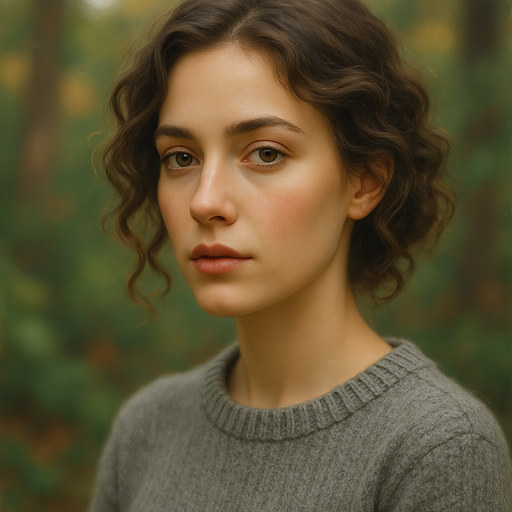}\hspace{1.2pt}\includegraphics[width=\galw]{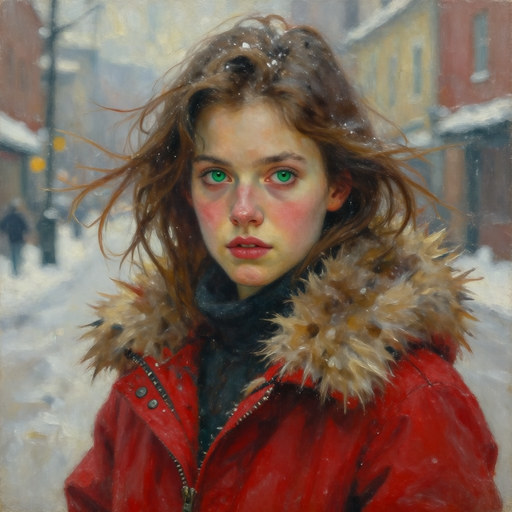}\hspace{1.2pt}\includegraphics[width=\galw]{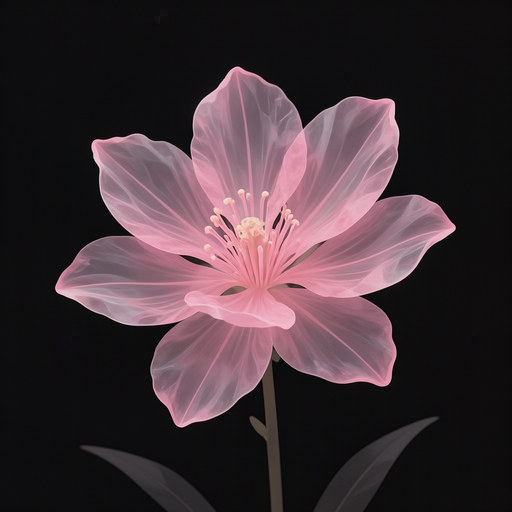}\hspace{1.2pt}\includegraphics[width=\galw]{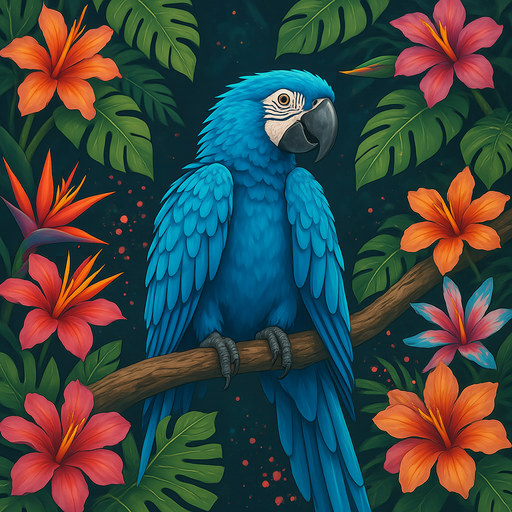}\hspace{1.2pt}\includegraphics[width=\galw]{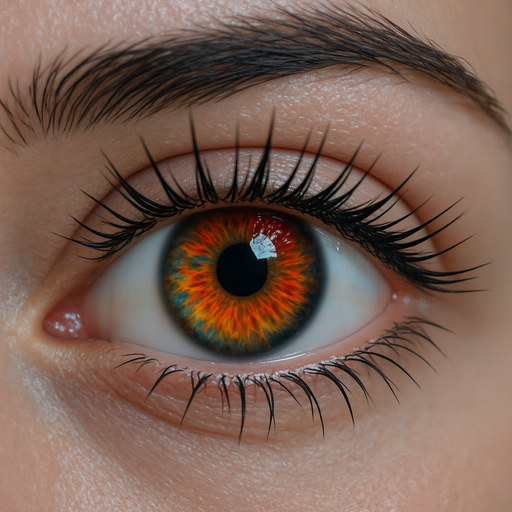}
\caption{\textbf{Ours on more prompts} (continued).}
\end{figure*}

\begin{figure*}[p]
\ContinuedFloat
\centering\setlength{\galw}{\dimexpr(\linewidth-6pt)/6\relax}%
\includegraphics[width=\galw]{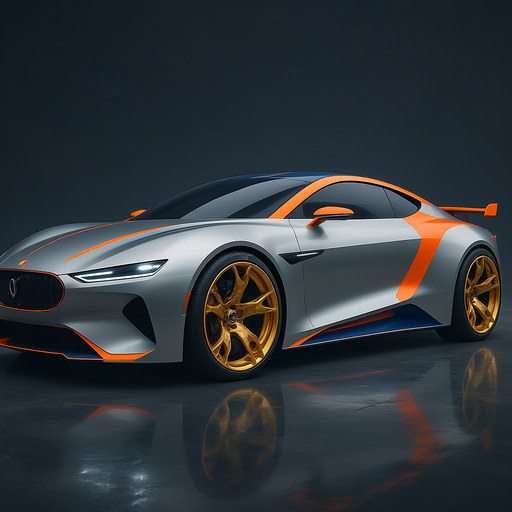}\hspace{1.2pt}\includegraphics[width=\galw]{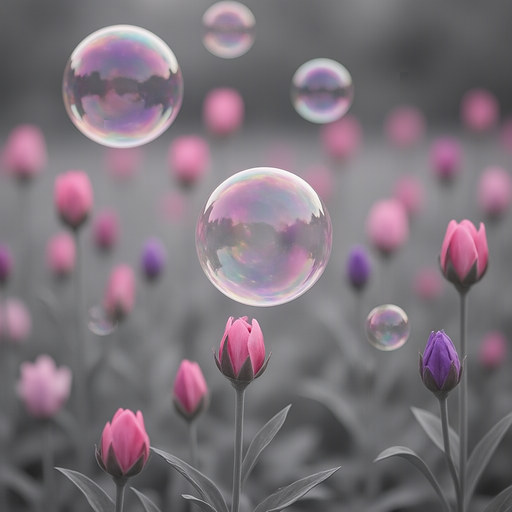}\hspace{1.2pt}\includegraphics[width=\galw]{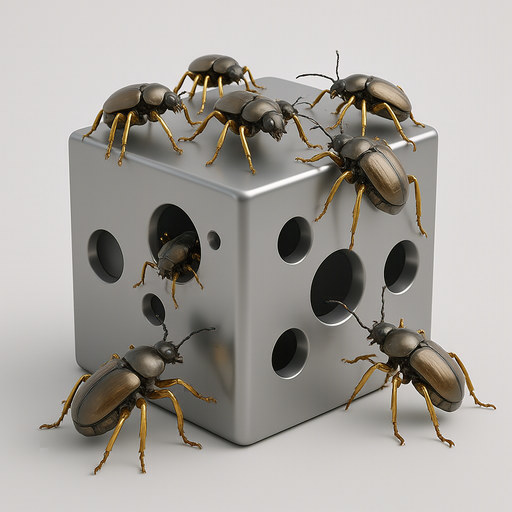}\hspace{1.2pt}\includegraphics[width=\galw]{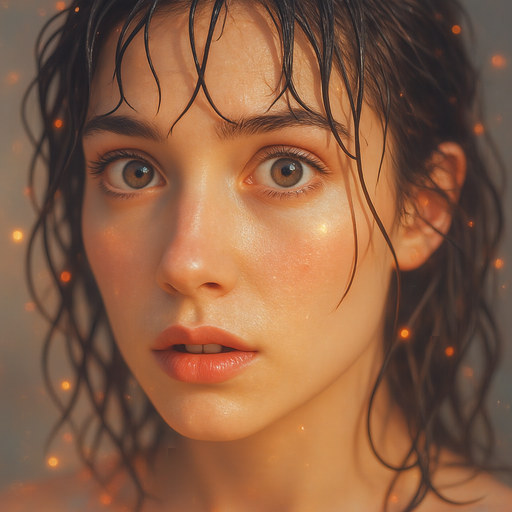}\hspace{1.2pt}\includegraphics[width=\galw]{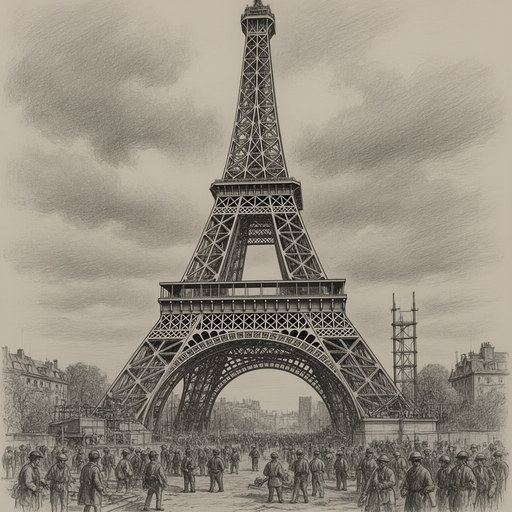}\hspace{1.2pt}\includegraphics[width=\galw]{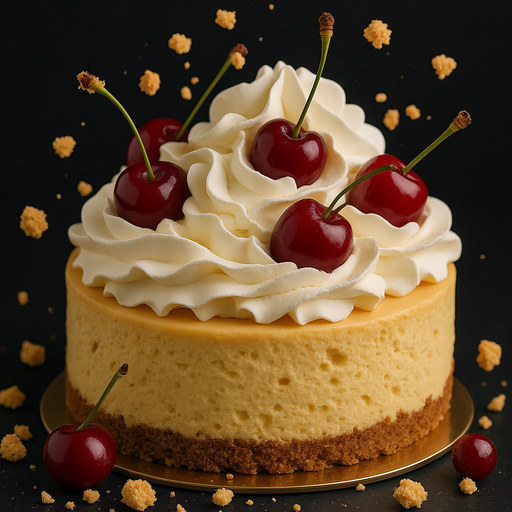}\\[1.2pt]
\includegraphics[width=\galw]{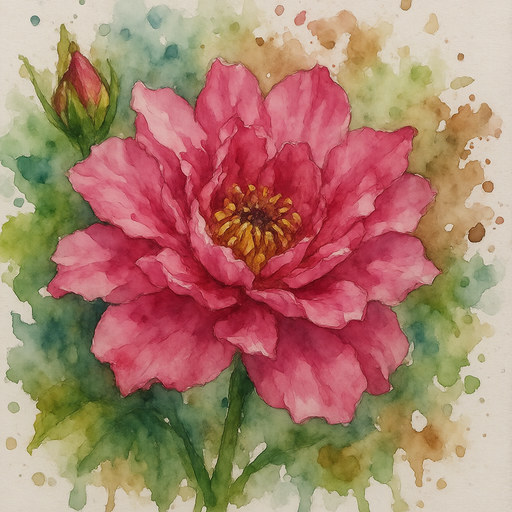}\hspace{1.2pt}\includegraphics[width=\galw]{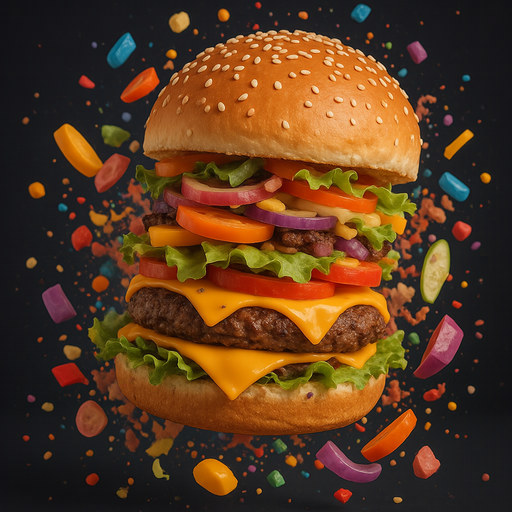}\hspace{1.2pt}\includegraphics[width=\galw]{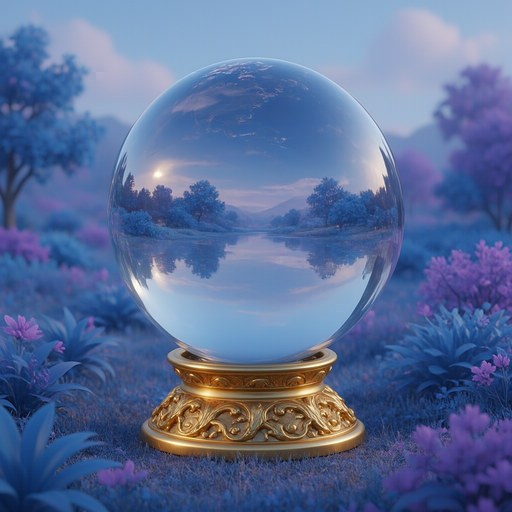}\hspace{1.2pt}\includegraphics[width=\galw]{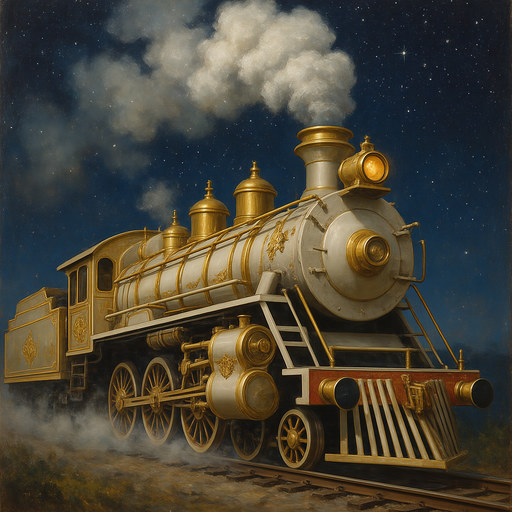}\hspace{1.2pt}\includegraphics[width=\galw]{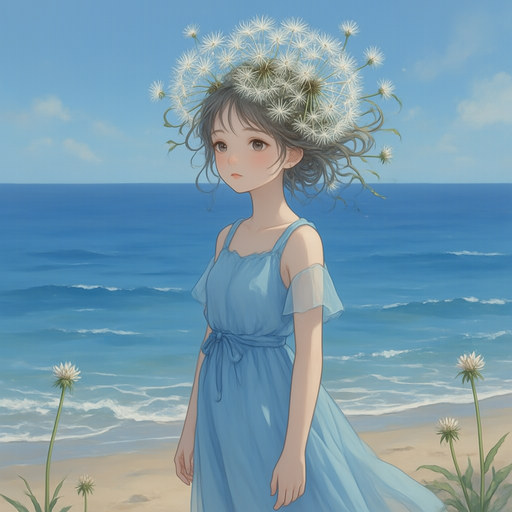}\hspace{1.2pt}\includegraphics[width=\galw]{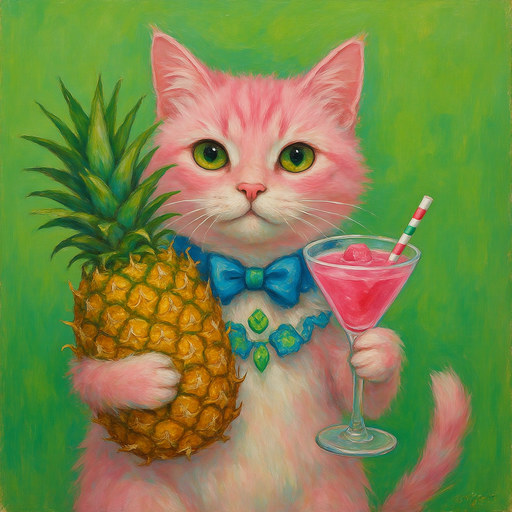}\\[1.2pt]
\includegraphics[width=\galw]{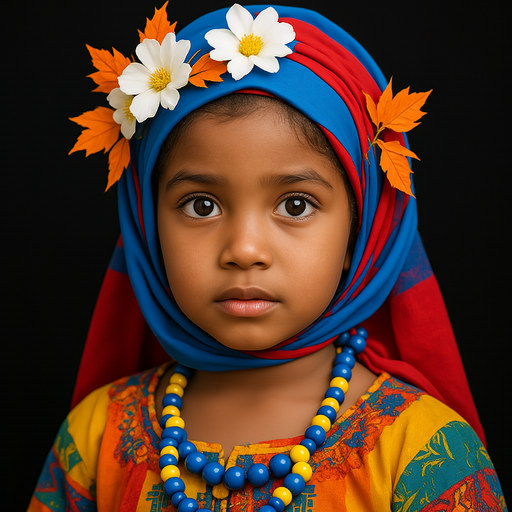}\hspace{1.2pt}\includegraphics[width=\galw]{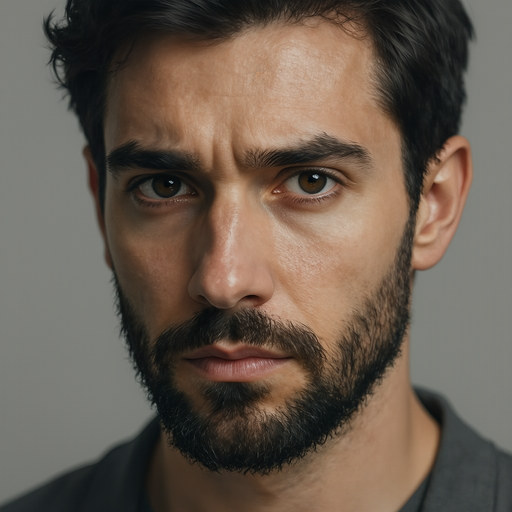}\hspace{1.2pt}\includegraphics[width=\galw]{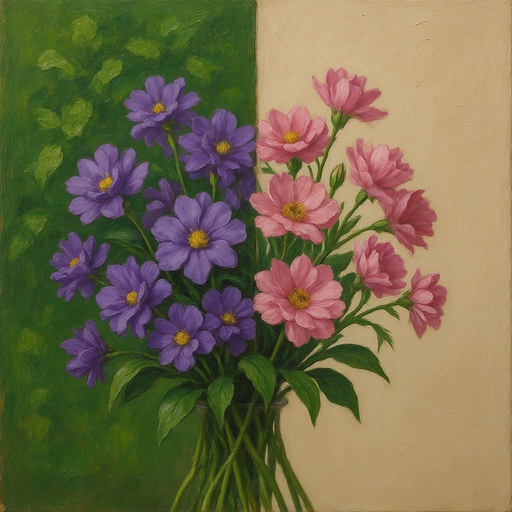}\hspace{1.2pt}\includegraphics[width=\galw]{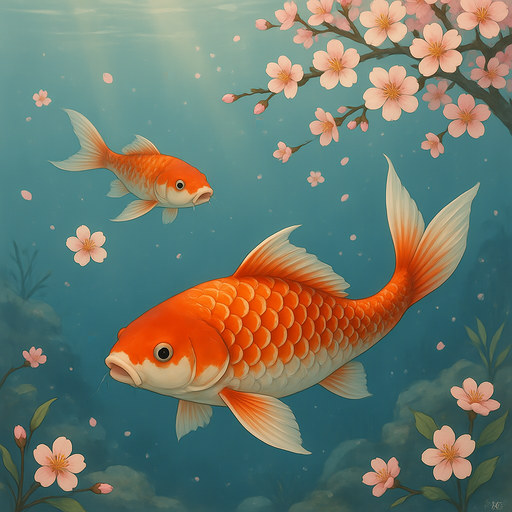}\hspace{1.2pt}\includegraphics[width=\galw]{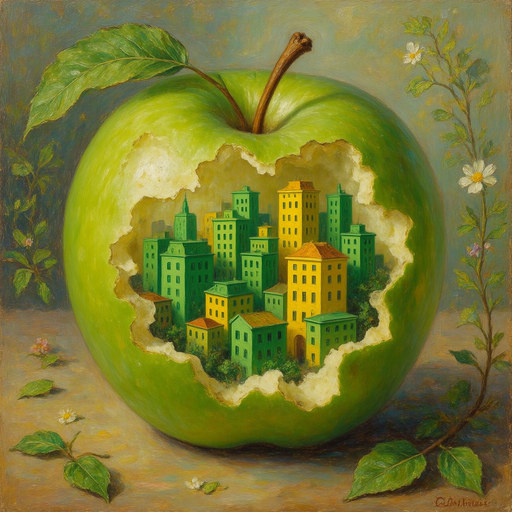}\hspace{1.2pt}\includegraphics[width=\galw]{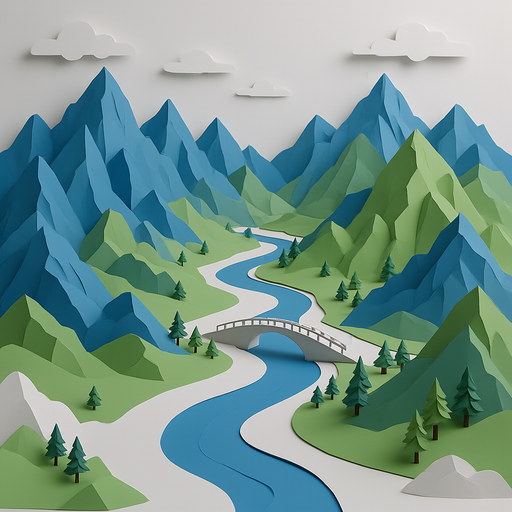}\\[1.2pt]
\includegraphics[width=\galw]{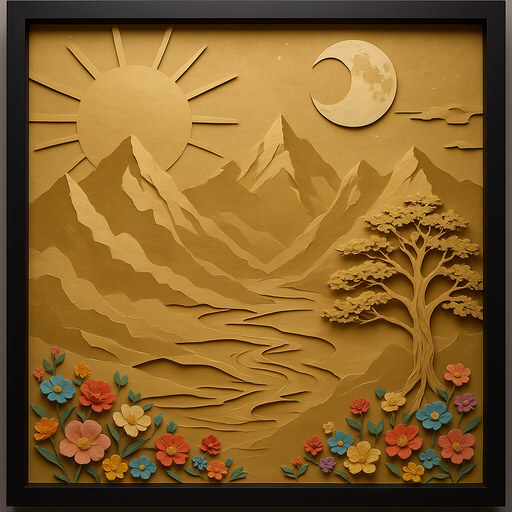}\hspace{1.2pt}\includegraphics[width=\galw]{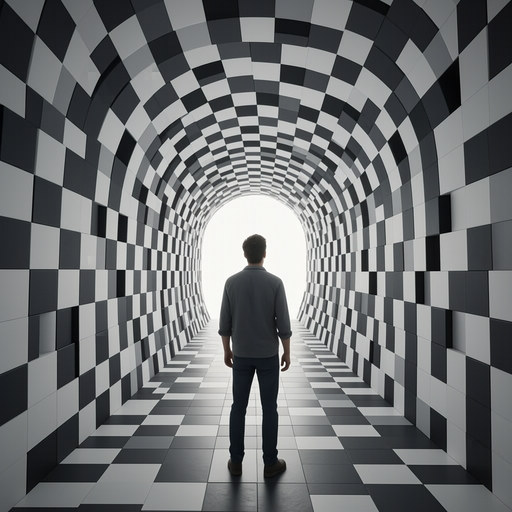}\hspace{1.2pt}\includegraphics[width=\galw]{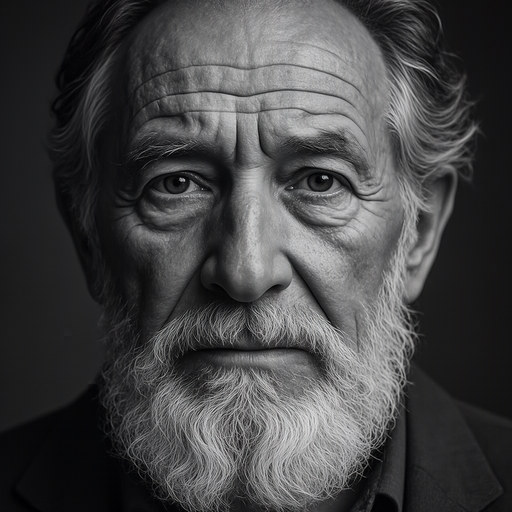}\hspace{1.2pt}\includegraphics[width=\galw]{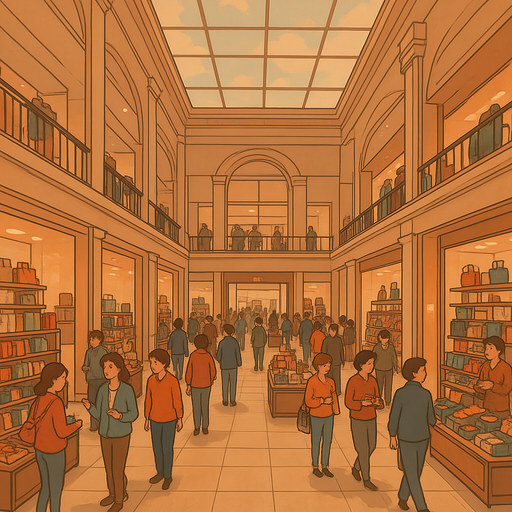}\hspace{1.2pt}\includegraphics[width=\galw]{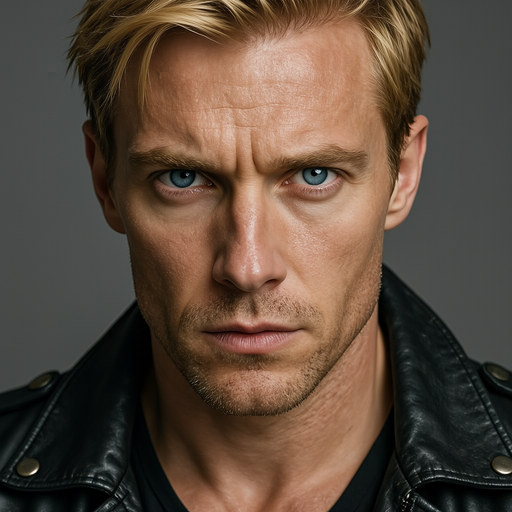}\hspace{1.2pt}\includegraphics[width=\galw]{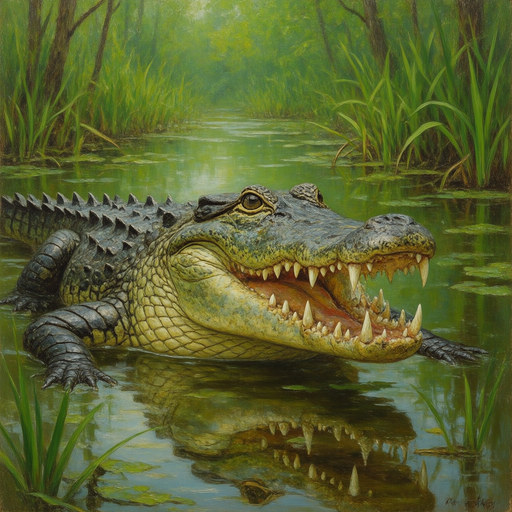}\\[1.2pt]
\includegraphics[width=\galw]{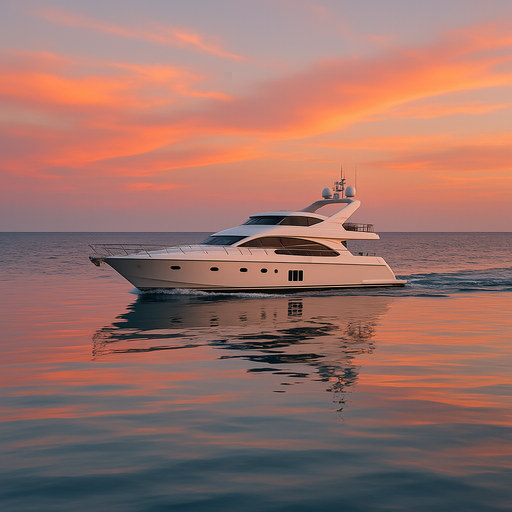}\hspace{1.2pt}\includegraphics[width=\galw]{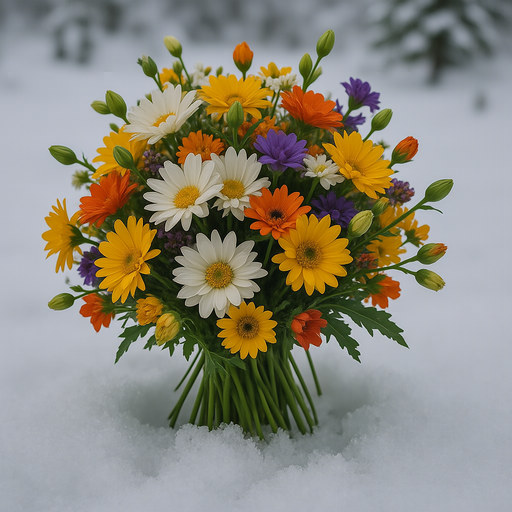}\hspace{1.2pt}\includegraphics[width=\galw]{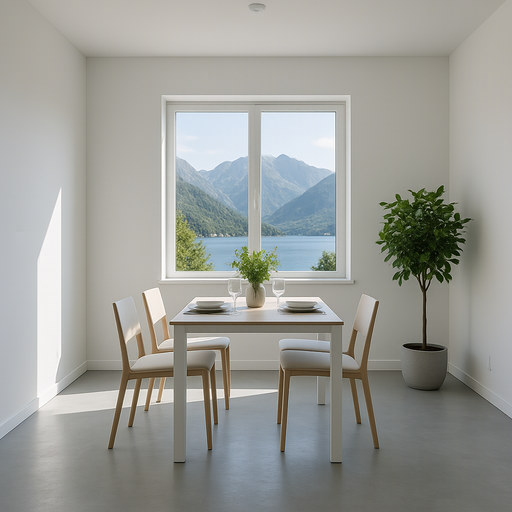}\hspace{1.2pt}\includegraphics[width=\galw]{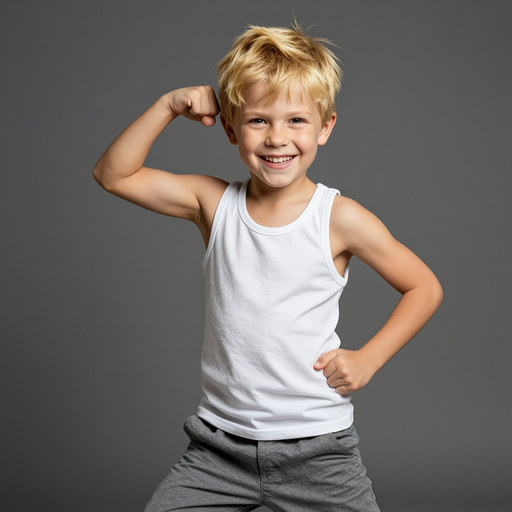}\hspace{1.2pt}\includegraphics[width=\galw]{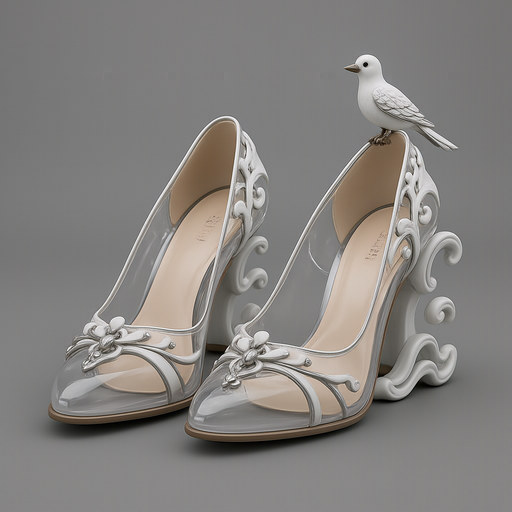}\hspace{1.2pt}\includegraphics[width=\galw]{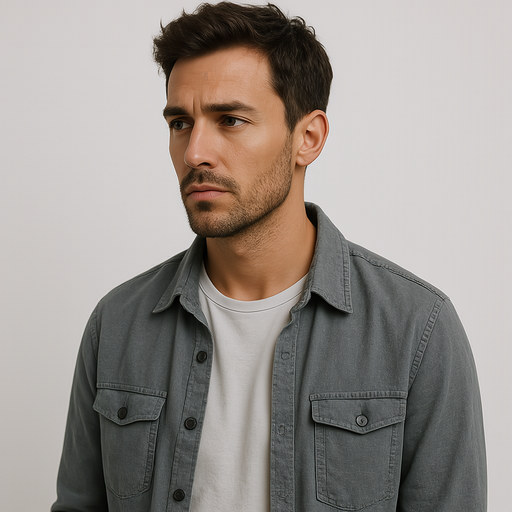}\\[1.2pt]
\includegraphics[width=\galw]{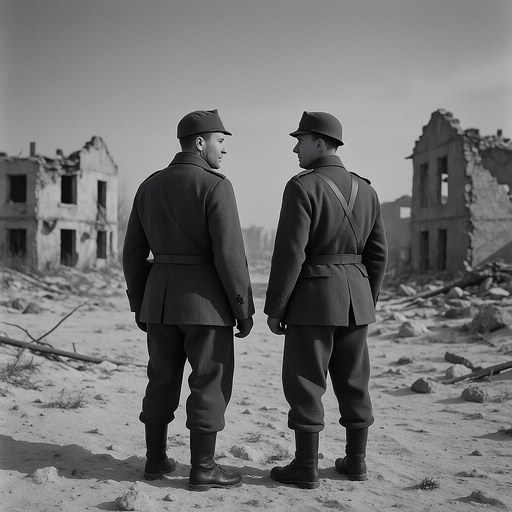}\hspace{1.2pt}\includegraphics[width=\galw]{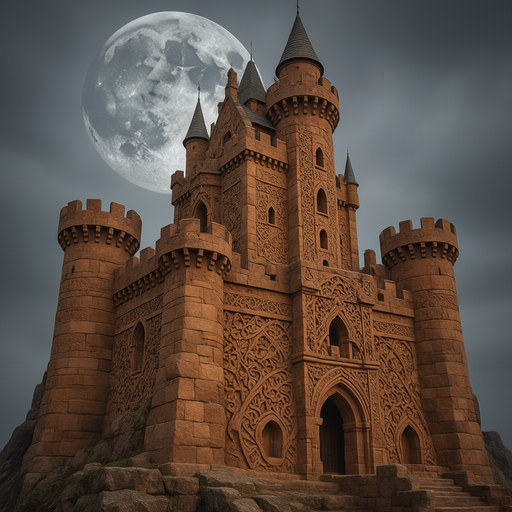}\hspace{1.2pt}\includegraphics[width=\galw]{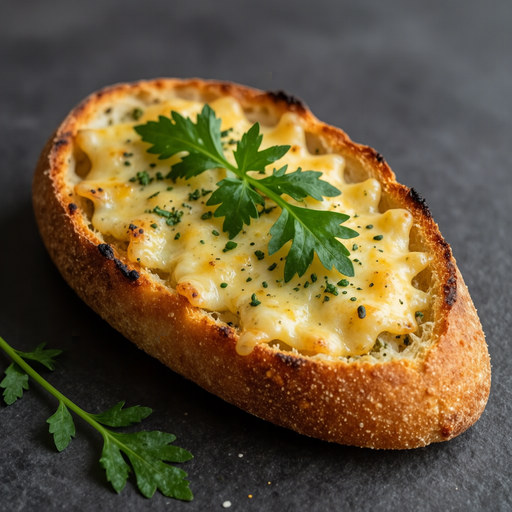}\hspace{1.2pt}\includegraphics[width=\galw]{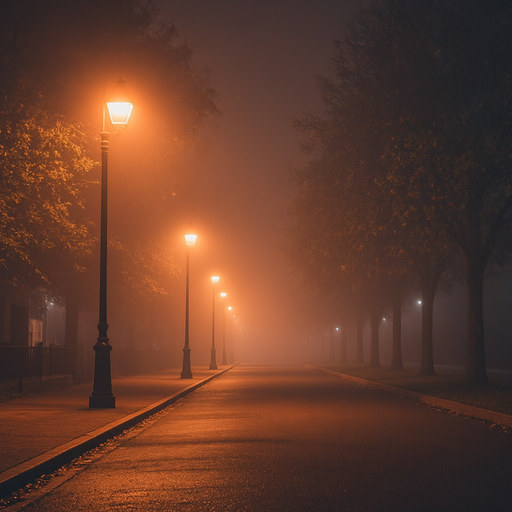}\hspace{1.2pt}\includegraphics[width=\galw]{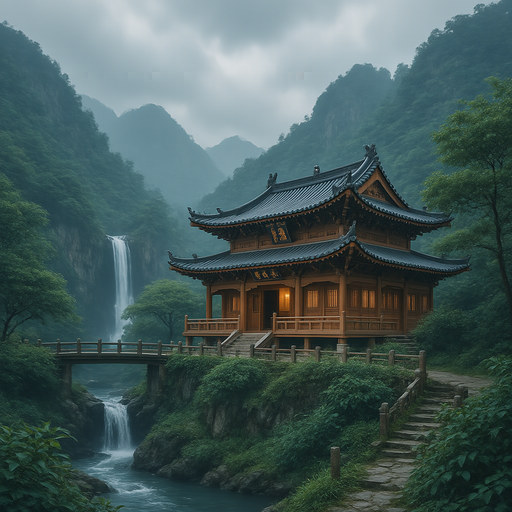}\hspace{1.2pt}\includegraphics[width=\galw]{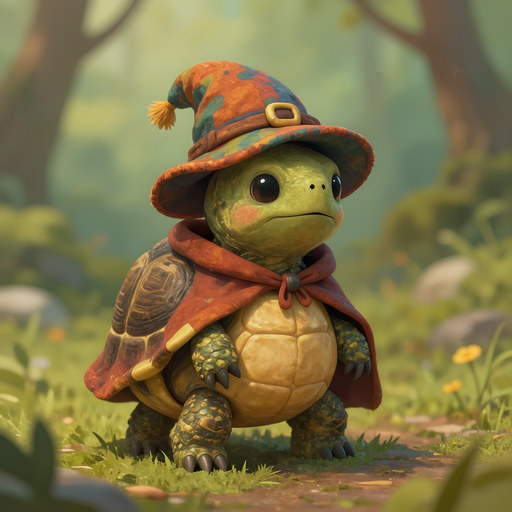}\\[1.2pt]
\includegraphics[width=\galw]{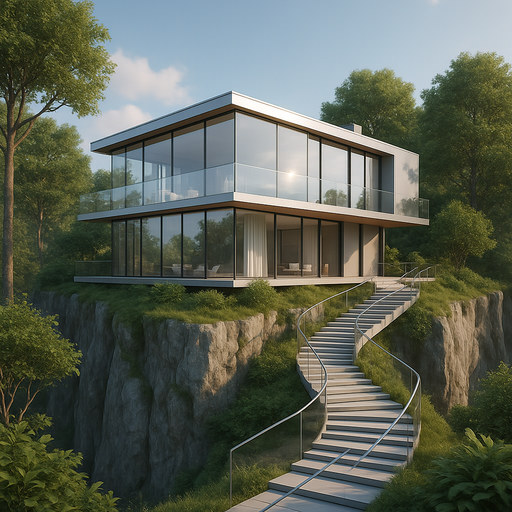}\hspace{1.2pt}\includegraphics[width=\galw]{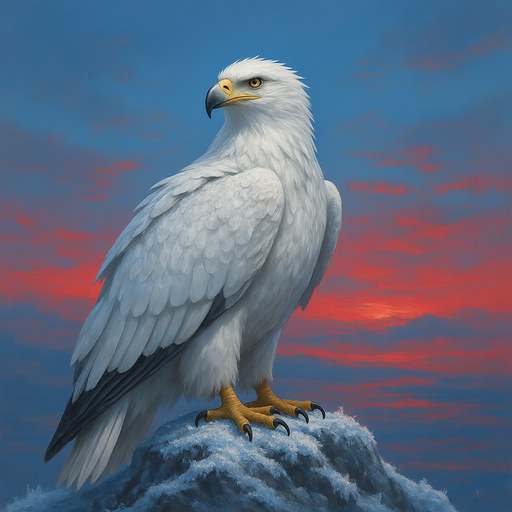}\hspace{1.2pt}\includegraphics[width=\galw]{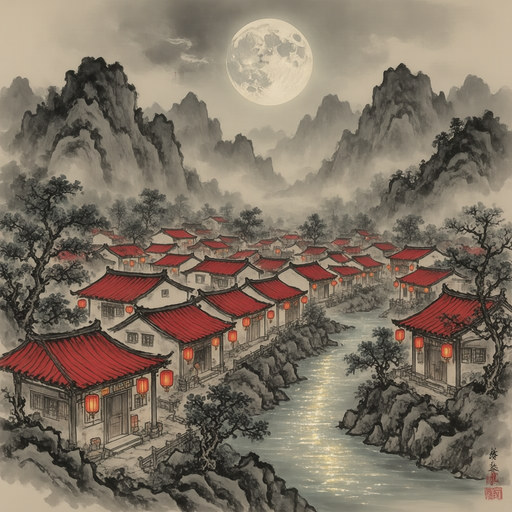}\hspace{1.2pt}\includegraphics[width=\galw]{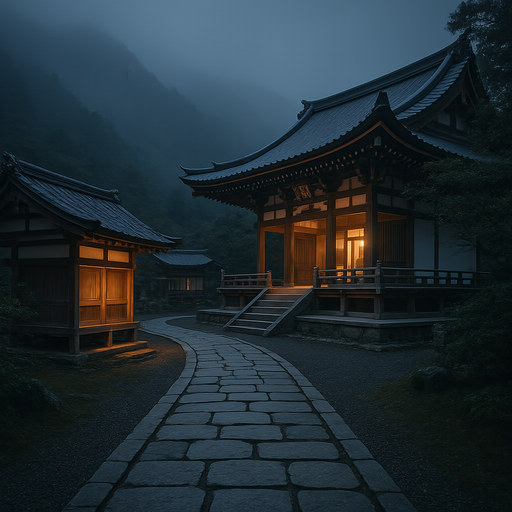}\hspace{1.2pt}\includegraphics[width=\galw]{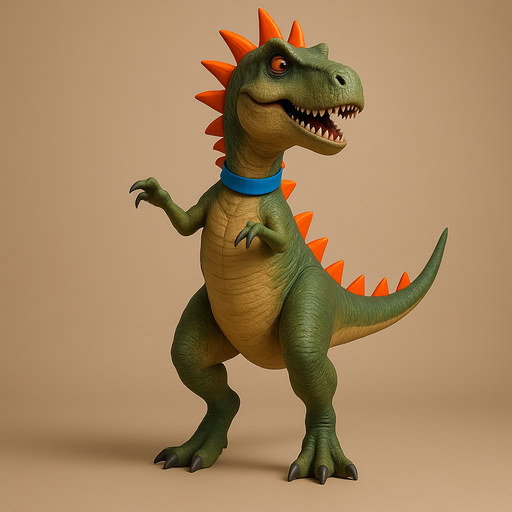}\hspace{1.2pt}\includegraphics[width=\galw]{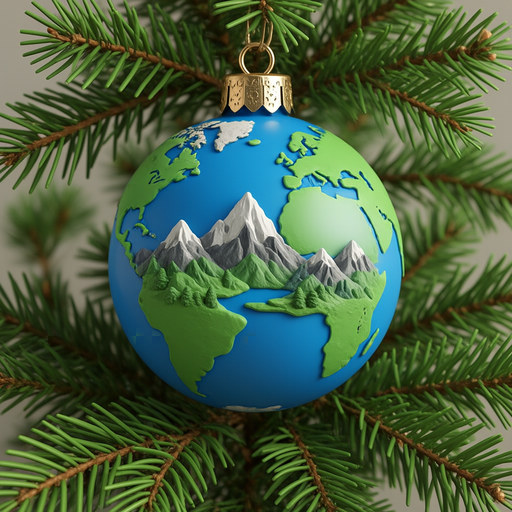}
\caption{\textbf{Ours on more prompts} (continued).}
\end{figure*}
\FloatBarrier

%% file: fig/fig_judges_supp.tex
\begin{tikzpicture}[x=1bp, y=-1bp, every node/.style={inner sep=0pt, outer sep=0pt}]
\def\T{72}
\def\colhead#1#2#3#4#5{%
  \node[anchor=base, font=\fontsize{5.6}{6.6}\selectfont#5, text=#4] at (#1+36, 11.0) {#2};
  \node[anchor=base, font=\fontsize{5.2}{6.2}\selectfont, text=black!65] at (#1+36, 17.4) {#3};}
\node[anchor=base, font=\fontsize{5.6}{6.6}\selectfont\itshape, text=black!70] at (223.5, 3.2) {ours, four steps, push 1\,:\,1.5\,:\,1.5, judges};
\draw[black!35, line width=0.4bp] (76, 5.0) -- (371, 5.0);
\colhead{0}{\iris{} (prior), 100 steps}{10.54 / .807}{cprior}{\itshape}
\colhead{75}{\sd{} + \minit{}-B}{11.61 / .855}{cprior}{\bfseries}
\colhead{150}{\sd{} + \minit{}-L}{11.34 / .867}{black!80}{}
\colhead{225}{SD3.5-L + \minit{}-B}{11.55 / .857}{black!80}{}
\colhead{300}{SD3.5-L + \minit{}-L}{11.14 / .856}{black!80}{}
\foreach \r/\id/\prompt in {
  0/show281s0/{A serene silver-haired grandmother, dressed in exquisitely detailed medieval armor, is engrossed in reading an ancient, dust-covered book\,\ldots},
  1/show163s1/{Old Omani man lifting little Omani boy},
  2/show2078s2/{a team playing baseball at the beach},
  3/show2121s2/{Bright scene, aerial view, ancient city, fantasy, gorgeous light, mirror reflection, high detail, wide angle lens.},
  4/show2002s1/{A 2D animation of a folk music band composed of anthropomorphic autumn leaves, each playing traditional bluegrass\,\ldots},
  5/show2154s0/{Photorealistic closeup video of two pirate ships battling each other as they sail inside a cup of coffee.},
  6/show2079s1/{a tiny astronaut hatching from an egg on the moon}} {
  \pgfmathsetmacro{\y}{22+\r*(\T+10)}
  \foreach \dx/\k in {0/iris, 75/bb, 150/bl, 225/lb, 300/ll}
    \node[anchor=north west] at (\dx,\y) {\includegraphics[width=\T bp, height=\T bp]{fig/judges/\id_\k.jpg}};
  \draw[cprior, line width=0.8bp, dash pattern=on 2.4bp off 1.6bp] (0.4,\y+0.4) rectangle (\T-0.4,\y+\T-0.4);
  \draw[cprior, line width=1.1bp] (75.55,\y+0.55) rectangle (75+\T-0.55,\y+\T-0.55);
  \node[anchor=base, font=\fontsize{5.4}{6.4}\selectfont\itshape, text=black!75] at (186, \y+\T+6.4) {``\prompt''};
}
\end{tikzpicture}

%% file: fig/fig_compare_supp.tex
\begin{tikzpicture}[x=1bp, y=-1bp, every node/.style={inner sep=0pt, outer sep=0pt}]
\def\T{80.5}
\foreach \x/\lab/\col/\sty in {0/{\iris{}, 100 steps}/cprior/\itshape, 82/{\sd{}, 28 steps}/cjudge/\itshape, 164/{\minit{}-B, 100 steps}/cmini/\itshape,
    250.5/{\iris{}-Turbo, 4 steps}/black!70/{}, 332.5/{DMD, prior only, 4 steps}/black!70/{}, 414.5/{ours, 4 steps}/cprior/\bfseries}
  \node[anchor=base, font=\fontsize{6}{7}\selectfont\sty, text=\col] at (\x+40.25, 9.5) {\lab};
\foreach \r/\id/\prompt in {
  0/show2103s2/{An elegant crystal bowl on a pedestal, filled with glossy, translucent glass cherries, sits on a lace-covered table.\,\ldots},
  1/show2052s0/{A minimap diorama of a cafe adorned with indoor plants. Wooden beams crisscross above, and a cold brew station stands out with tiny bottles and glasses.},
  2/pjit001s1/{A golden retriever jumps out of fresh powder snow in a sunlit forest clearing, centered in the frame with its ears perked up. Fine snow dusts its paws and catches the low morning light.},
  3/show2113s1/{Anthropomorphic cat dressed as a fire fighter}} {
  \pgfmathsetmacro{\y}{14+\r*92.3}
  \foreach \dx/\k in {0/iris, 82/sd, 164/mini, 250.5/turbo, 332.5/dmd, 414.5/ours}
    \node[anchor=north west] at (\dx,\y) {\includegraphics[width=\T bp, height=\T bp]{fig/compare/\id_\k.jpg}};
  \foreach \dx/\c in {0/cprior, 82/cjudge, 164/cmini}
    \draw[\c, line width=0.8bp, dash pattern=on 2.4bp off 1.6bp] (\dx+0.4,\y+0.4) rectangle (\dx+\T-0.4,\y+\T-0.4);
  \draw[cprior, line width=1.1bp] (414.5+0.55,\y+0.55) rectangle (414.5+\T-0.55,\y+\T-0.55);
  \node[anchor=base, font=\fontsize{5.6}{6.6}\selectfont\itshape, text=black!75] at (247.5, \y+\T+6.2) {``\prompt''};
}
\end{tikzpicture}

%% file: fig/fig_ratio.tex
\providecommand{\ratiorows}{0/m144s2, 1/m064s2}\providecommand{\ratiorowsn}{2}
\begin{tikzpicture}[x=1bp, y=-1bp, every node/.style={inner sep=0pt, outer sep=0pt}]
\def\T{59.68}
\def\cA{0}\def\cB{61.18}\def\cC{125.86}\def\cD{187.04}\def\cE{248.22}\def\cF{309.4}\def\cG{370.58}\def\cH{435.26}
\def\yT{18}
\node[anchor=base, font=\fontsize{6}{7}\selectfont\itshape, text=black!70] at (\cE+29.84, 5) {ours, push ratio prior\,:\,\sd{}\,:\,\minit{}-B};
\draw[black!35, line width=0.4bp] (\cC+1, 7.6) -- (\cG+\T-1, 7.6);
\foreach \x/\lab/\col/\sty in {\cA/{\iris{}}/cprior/\itshape, \cB/{\sd{}}/cjudge/\itshape, \cC/{1\,:\,3\,:\,0}/black!80/{}, \cD/{1\,:\,2\,:\,1}/black!80/{}, \cE/{1\,:\,1.5\,:\,1.5}/cprior/\bfseries, \cF/{1\,:\,1\,:\,2}/black!80/{}, \cG/{1\,:\,0\,:\,3}/black!80/{}, \cH/{\minit{}-B}/cmini/\itshape}
  \node[anchor=base, font=\fontsize{6.5}{7.8}\selectfont\sty, text=\col] at (\x+29.84, 14.6) {\lab};
\foreach \r/\id in \ratiorows {
  \pgfmathsetmacro{\y}{\yT+\r*(\T+1.5)}
  \foreach \x/\k in {\cA/iris, \cB/sd, \cC/r130, \cD/r121, \cE/r1515, \cF/r112, \cG/r103, \cH/mini}
    \node[anchor=north west] at (\x,\y) {\includegraphics[width=\T bp, height=\T bp]{fig/ratio/\id_\k.jpg}};
  \draw[cprior, line width=0.9bp, dash pattern=on 2.4bp off 1.6bp] (\cA+0.45,\y+0.45) rectangle (\cA+\T-0.45,\y+\T-0.45);
  \draw[cjudge, line width=0.9bp, dash pattern=on 2.4bp off 1.6bp] (\cB+0.45,\y+0.45) rectangle (\cB+\T-0.45,\y+\T-0.45);
  \draw[cmini, line width=0.9bp, dash pattern=on 2.4bp off 1.6bp] (\cH+0.45,\y+0.45) rectangle (\cH+\T-0.45,\y+\T-0.45);
  \draw[cprior, line width=1.2bp] (\cE+0.6,\y+0.6) rectangle (\cE+\T-0.6,\y+\T-0.6);
}
\pgfmathsetmacro{\yb}{\yT+\ratiorowsn*\T+(\ratiorowsn-1)*1.5+4}
\shade[left color=cjudge, middle color=black!12, right color=cmini] (\cC+29.84,\yb) rectangle (\cG+29.84,\yb+2);
\foreach \x/\c in {\cC/black!75, \cD/black!75, \cE/cprior, \cF/black!75, \cG/black!75}
  \filldraw[fill=white, draw=\c, line width=0.7bp] (\x+29.84,\yb+1) circle (2bp);
\node[anchor=base west, font=\fontsize{6}{7}\selectfont\itshape, text=cjudge] at (\cC+29.84-2, \yb+9.5) {$\leftarrow$ more \sd{} push};
\node[anchor=base east, font=\fontsize{6}{7}\selectfont\itshape, text=cmini] at (\cG+29.84+2, \yb+9.5) {more \minit{}-B push $\rightarrow$};
\end{tikzpicture}